%% file: arxiv_main.tex
\PassOptionsToPackage{dvipsnames,table}{xcolor}
\documentclass[twoside]{article}

\usepackage[preprint]{aistats2027}

\usepackage[numbers,sort&compress]{natbib}
\renewcommand{\bibname}{References}
\renewcommand{\bibsection}{\subsubsection*{\bibname}}

\usepackage{gav_style}

\usepackage{hyperref}
\usepackage{url}
\usepackage{tikz}
\usetikzlibrary{positioning,arrows.meta,fit,backgrounds}
\usepackage[capitalise, noabbrev, nameinlink]{cleveref}
\crefname{prop}{Proposition}{Propositions}
\crefname{assumption}{Assumption}{Assumption}
\usepackage[acronym]{glossaries}
\glsdisablehyper

\newacronym{bed}{BED}{Bayesian experimental design}
\newacronym{dgp}{DGP}{data generating process}
\newacronym{eig}{EIG}{expected information gain}
\newacronym{eur}{EUR}{expected uncertainty reduction}

\newcommand{\actionbed}{ActionBED\xspace}

\newcommand{\lossfunc}{{\sf L}}
\newcommand{\history}{h_T}

\newcommand{\eig}{\II}
\newcommand{\kl}{{\sf KL}}
\newcommand{\random}{\textsc{Random} \,}
\newcommand{\MeanSD}[2]{\ensuremath{#1 {\pm \scriptstyle #2}}}
\newcommand{\gibbseig}{\eig^G}
\newcommand{\sibsonmi}{\eig_\alpha^S}

\newcommand{\ourmethod}{\textsc{ARED}\xspace}

\usepackage{placeins}

\begin{document}

\twocolumn[

\aistatstitle{Robust Experimental Design Should Target Actions, Not Uncertainty}

\aistatsauthor{Gavin Kerrigan \And Zhuoyue Huang \And Tom Rainforth}

\aistatsaddress{ University of Oxford  \And University of Oxford \And University of Oxford  } ]

{\renewcommand{\thefootnote}{}%
 \footnotetext{Correspondence to: \texttt{kerrigan@stats.ox.ac.uk}}}

\begin{abstract}

      Model-based experimental design provides a principled foundation for adaptive data acquisition, but when the assumed model is misspecified, the resulting designs can be poor or even actively misleading. To address this, we take a decision-theoretic approach to learning robust design policies. Rather than targeting reductions in uncertainty, which can lose their meaning when the model is wrong, we optimise data-acquisition and action policies against an adversary that selects from a set of candidate models, so that the policies simultaneously perform well under every candidate model. Regularising the corresponding minimax criterion allows us to solve the inner maximisation problem in closed-form, yielding a practical methodology we call \ourmethod (Action Robust Experimental Design). Our approach is agnostic to the adversary class, and we propose RKHS-based adversaries to model realistic forms of misspecification. Across several challenging benchmarks, our approach consistently produces significantly more robust designs than existing robust methods.
\end{abstract}

\section{Introduction}
\label{sect:intro}

Optimal experimental design (OED) \citep{lindley1956measure, chaloner1995bayesian, ryan2016review, huan2024optimal, rainforth2024modern} is a principled framework for reasoning about how to optimally and adaptively gather data. In domains where data is slow or expensive to obtain, ranging from genomics \citep{lyle2023discobax, jones2024optimizing} and drug design \citep{masood2024deep, wang2026advanced} to quantum physics \citep{youssry2026bayesian} and climate science \citep{reichelt2026calibration}, experimental design can offer significant gains in efficiency.

However, applying OED requires a domain expert to specify a probabilistic model capturing the relationship between experimental outcomes, designs, and the underlying quantities of interest. In many applications, the true relationship between these is complex or poorly understood, and the model is at best a simplified approximation of reality.
While we can try to improve models and reduce this misspecification, assuming our best model is well-specified is typically not reasonable.
Under such misspecification, traditional OED methods, including Bayesian experimental design (BED) \citep{rainforth2024modern, huan2024optimal}, can produce designs that are uninformative, or worse, that %
fail to expose the misspecification \citep{forster2025improving}. While misspecification is a long-standing concern in statistics and machine learning \citep{kleijn2012bernstein, kleijn2006misspecification, walker2013bayesian, grunwald2017inconsistency}, %
it is especially damaging in OED, where the model also decides which data to collect; OED steers designs away from regions where it is confident about the outcomes, and so rarely gathers the data that would expose its own errors.

Recent work has looked to address this by developing \emph{robust} BED approaches that aim to still produce good performance and/or guarantees when the model is misspecified \citep{go2022robust, abdulsamad2026maximin, barlas2025robust, tang2025representative, forster2025improving, overstall2022bayesian, overstall2026gibbs, waite2022minimax}.
Often this is done by trying to minimise uncertainties not in the standard posterior, but in a 
generalised, robust posterior instead \citep{bissiri2016general, knoblauch2022optimization, barlas2025robust, overstall2026gibbs}, or relatedly, replacing the standard information-based objectives with generalised variants based on the worst-case uncertainty reduction~\citep{abdulsamad2026maximin}.
However, the empirical success of such uncertainty-based robust methods has to date been relatively limited, with our own experimental results showing that they typically offer little improvement over standard BED approaches in practice. 

Our key insight is that using uncertainty as the basis for evaluating the utility of data has fundamental limitations when trying to construct robust approaches.
Specifically, we show such methods can be seen as adversarial \textit{min-max-min} games, in which a final decision maker acts \textit{after} the adversary has selected a worst-case model and with full knowledge of this choice.
That is, it implicitly assumes that we will suddenly have access to the true model for final decisions, even though it is only the data itself that we will observe in reality.

This has two particularly problematic consequences. First, designs are chosen so that downstream actions perform well under the worst-case model alone, 
but might yield arbitrarily bad performance under 
the true  \gls{dgp}, even when it lies in the class of models considered. %
Second, as the downstream decision maker has been tacitly assumed to know which model it is acting under, there is no incentive to gather data that discriminates \emph{between} candidate models. Yet crucially, this is precisely what robust data should do: it should allow the experimenter to identify, or at least better approximate, the true \gls{dgp}. 

\looseness=-1
To address these problems, we propose a framework for robust experimental design
which is directly based on decision-theoretic foundations and holistically considers the full decision-making process, building on recent progress in loss-driven BED~\citep{rossa2026action,huang2026loss, huang2024amortized, neiswanger2022generalizing}. %
Specifically, avoiding uncertainties, we instead measure the utility of data through the negative loss achieved by a downstream decision maker who is given the data but \emph{not} made aware of which process generated it.

\looseness=-1
We then propose to jointly learn amortised experimental design and downstream action policies \citep{rossa2026action} by setting up a \textit{min-min-max} game, wherein our policies minimise the expected downstream loss when an adversary who is aware of our choice of policies subsequently chooses the corresponding worst-case \gls{dgp}. As \emph{both} policies are fixed \textit{before} the adversary chooses a distribution, they must perform well across all possible \gls{dgp}s within the chosen set of admissible adversaries. 
Critically, this then directly encourages our design policy to seek out data that can discriminate between models, as identifying the best possible model from the data is crucial to the success of the downstream action policy.
The choice of admissible adversaries determines which kinds of misspecifications we guard against. When the true \gls{dgp} lies in this set, the expected loss our policies achieve under the true \gls{dgp} is guaranteed to at most our objective, thereby providing the key robustness certification that existing robust BED methods lack.

We parametrise both policies with neural networks. A naive implementation would repeatedly solve the inner maximisation over the adversary, which is expensive and prone to poor local optima \citep{daskalakis2017training, jin2020local, letcher2019differentiable, mazumdar2020gradient}. We avoid this by placing a reference distribution over likelihoods and penalising the adversary's deviation from it in KL divergence. %
This gives the inner maximisation a closed form \citep{donsker1975asymptotic, dupuis1997weak, kuhn2025distributinoally}, which we estimate as a log-sum-exp over samples from the reference distribution. %
We further propose a flexible class of adversaries based on reproducing kernel Hilbert spaces (RKHSs), which allows for perturbations to the functional form of the model. Across several benchmarks, our approach consistently learns policies that are significantly more robust than existing robust approaches. Interestingly, we find that existing robust BED approaches rarely provide noticeable benefit compared with standard BED, presumably due to our highlighted pitfalls of targeting uncertainties with misspecified models.

\section{Background and Notation}
\label{sect:background}

We begin by briefly reviewing BED in the well-specified setting. We use $\theta \in \Theta$ to represent an unknown quantity of interest, $x \in \XX$ a design, and $y \in \YY$ an observation. We write $\PP(A)$ for the space of probability distributions over a set $A$ and $\PP(B \mid A) = \{p: A \to \PP(B) \}$ to denote the space of conditional distributions (Markov kernels) over a set $B$ indexed by the set $A$.

\looseness=-1
\paragraph{Policy-Based BED.} \gls{bed} is a model-based framework for designing experiments that are
maximally informative about $\theta$. We require a prior $p(\theta)$ and a likelihood $p(y \mid \theta, x)$, which together encode our beliefs about the
true \gls{dgp}. We refer to this choice as the \textit{nominal} model. We conduct a sequence of $T$ experiments, where at each step $t \in \{1, \dots, T\}$ we select a design $x_t \in \XX$ and observe data $y_t \in \YY$. The history up to step $t$ is $h_t = \{ (x_s, y_s) \}_{s=1}^t$, with $h_0 := \varnothing$. Designs are
selected by a (possibly stochastic)  policy $\pi_\XX \in \Pi_\XX \subseteq \PP(\XX \mid \mathcal{H})$, where $\mathcal{H}$ denotes the space of histories, so that the trajectory likelihood is $p(\history \mid \theta, \pi_\XX) := \prod_{t=1}^T p(y_t \mid \theta, x_t) \pi_\XX(x_t \mid h_{t-1})$. %
For simplicity, we assume all likelihoods are memoryless, i.e., $p(y \mid \theta, x, h_t) = p(y \mid \theta, x)$. %

While traditional approaches used implicit policies, estimating a posterior at each step, many modern approaches
\citep{foster2021deep, ivanova2021implicit, blau2022optimizing, shen2023bayesian, hedman2025step, 
huang2025aline, shen2025variational, bracher2025jadai} instead amortise this process by learning the design policy $\pi_\XX$ up-front, parametrised by a neural network. Once trained, the policy produces each design near-instantaneously with a single forward pass of the network, often outperforming traditional methods by allowing for non-myopic planning and side-stepping explicit inference
\citep{foster2021deep, shen2023bayesian}.

\paragraph{Expected Uncertainty Reduction.} \gls{bed} selects designs to maximise the expected reduction in uncertainty
about $\theta$ from prior to posterior \citep{lindley1956measure, degroot1962uncertainty, bernardo1979expected, chaloner1995bayesian, rainforth2024modern, huan2024optimal}. Given an
uncertainty measure $\UU : \PP(\Theta) \to \R$, the \gls{eur} of $\pi_\XX$ is 
\begin{equation} \label{eqn:eur}
    \mathrm{EUR}_{\UU}(\pi_\XX) = \UU \left[ p(\theta) \right] - \E_{p(\history \mid \pi_\XX)}\left[ \UU\left[ p(\theta \mid \history) \right] \right].
\end{equation}
Taking $\UU$ to be the Shannon entropy $\UU[q] = \E_{q}\left[ -\log q(\theta) \right]$ recovers the
total \gls{eig}, the mutual information between $\theta$ and $\history$ \citep{lindley1956measure},
which is by far the most common choice in practice. Other choices of $\UU$ include the posterior variance and, more generally, the decision-theoretic entropies discussed below
\citep{degroot1962uncertainty, dawid2007geometry,
neiswanger2022generalizing, smith2024rethinking}. Except in special cases, \cref{eqn:eur} is doubly intractable, as $\UU$ is a nonlinear functional of an intractable posterior nested inside an outer expectation over histories
\citep{rainforth2018nesting, rainforth2024modern}. A large literature addresses this for the \gls{eig}, often through variational bounds that replace the posterior or marginal with approximations
\citep{barber2003information, foster2019variational, foster2020unified, kleinegesse2020bayesian, ivanova2021implicit}.

\paragraph{Loss-driven BED.}
Bayesian decision theory offers a second perspective, where the value of an experiment is measured by the quality of the decisions it enables \citep{degroot1962uncertainty, lindley1972bayesian, dawid1998coherent}. After observing $\history$, a
decision maker selects an action $a \in \AA$ and incurs a loss
$\ell(a, \theta)$. Under the nominal model, the Bayes-optimal action is
$a^*(\history) \in \argmin_{a \in \AA} \E_{p(\theta \mid \history)}\left[ \ell(a, \theta) \right]$.
Assuming the decision maker takes this action, a Bayes-optimal design policy
minimises the expected future loss \citep{lindley1972bayesian, huang2024amortized, rossa2026action}
\begin{equation} \label{eqn:efl}
    \mathrm{EFL}_\ell(\pi_\XX) = \E_{p(\history \mid \pi_\XX)}\left[ \inf_{a \in \AA} \E_{p(\theta \mid \history)}\left[ \ell(a, \theta) \right] \right].
\end{equation}

These loss-based and uncertainty-based perspectives coincide. For any loss $\ell$, the generalised entropy
\begin{equation} \label{eqn:gen_entropy}
    {\sf H}_\ell\left[ q \right] = \inf_{a \in \AA} \E_{q(\theta)}\left[ \ell(a, \theta) \right]
\end{equation}
is the smallest expected loss achievable when acting under the belief $q(\theta)$. 
The second term of \cref{eqn:eur} with $\UU = {\sf H}_\ell$ is \cref{eqn:efl}, and the first does not depend on $\pi_\XX$, so maximising $\mathrm{EUR}_{{\sf H}_\ell}$ is equivalent to minimising $\mathrm{EFL}_\ell$. Conversely, every concave uncertainty measure can be understood as an EFL under a proper scoring rule \citep{gneiting2007strictly, dawid2007geometry, rossa2026action}, where $\AA = \PP(\Theta)$ and the Bayes-optimal action is the posterior.

In particular, all BED objectives share the same nested structure: the action is chosen separately for each history against the nominal posterior $p(\theta \mid \history)$. Whether phrased as an uncertainty or a loss, \gls{bed} therefore assumes that once the data is collected, the decision maker acts Bayes-optimally with respect to the nominal model. %
We show in \cref{sect:our_method} that this assumption is at odds with robustness to misspecification.

\section{Related Work}
\label{sect:related_work}

Several recent works on robust experimental design have %
proposed the use of robust notions of uncertainty reduction \citep{callahan2026misinformation, abdulsamad2026maximin, barlas2025robust}, leading to generalisations of the \gls{eig}.  
\citet{abdulsamad2026maximin} propose selecting a stochastic design policy $\pi_\XX$ by optimising the expected Sibson's $\alpha$-mutual information \citep{renyi1961measures, sibson1969information, verdu2015alpha, esposito2022sibson}
\begin{equation} \label{eqn:sibson_mi_main}
    \sibsonmi(x) = \frac{\alpha}{\alpha - 1} \log \E_{p(y \mid x)} \left[ \left( \E_{p(\theta)} \left(\frac{p(y \mid \theta, x)}{p(y \mid x)}\right)^\alpha \right)^{1/\alpha} \right]
\end{equation}
where $\alpha \in (0, 1)$ is a hyperparameter controlling the degree of robustness. This approach is closely related to \citet{go2022robust}, who only study prior misspecification. Both approaches are limited to non-adaptive designs.

A second line of work \citep{overstall2026gibbs, barlas2025robust} replaces the posterior with a Gibbs (or generalised Bayes) posterior \citep{ghosh2016robust, bissiri2016general, jewson2018principles, knoblauch2022optimization}. \citet{barlas2025robust} propose to optimise the Gibbs \gls{eig},
\begin{equation}
    \gibbseig_\varphi(x) = \int p_\varphi(y \mid x) \kl[p_\varphi(\theta \mid y, x) \mid\mid p(\theta)] \d y
\end{equation}
where $\varphi(\theta, y, x)$ is an inferential loss that determines how beliefs are updated (and is distinct from the decision loss $\ell)$, replacing both the posterior and the marginal in the \gls{eig} with their
Gibbs counterparts. The pseudo-marginal $p_\varphi(y \mid x)$ is generally
unnormalised and fixed by the loss, so robustness enters only through the
update. \citet{overstall2026gibbs} instead evaluate a Gibbs-posterior utility
under a user-specified distribution over responses.

We discuss in \cref{subsect:oop} how both $\sibsonmi$ and $\gibbseig_\varphi$ can be seen as \textit{min-max-min} games, where the decision maker takes Bayes-optimal actions under a worst-case model selected by nature. In our approach, we will instead choose the design and action policies \textit{before} nature acts, so that our actions are robust against all considered models, not just the worst case model. %
To our knowledge, ours is the first robust policy-based approach to experimental design.

\paragraph{Additional Related Work.}
\citet{tang2025representative} propose heuristic re-weightings of the \gls{eig} to reduce distribution shifts between the designs and test-time inputs. %
Other approaches rely on a second user-specified approximation to the true DGP for the outer expectation on observations \citep{catanach2023metrics, overstall2022bayesian, overstall2026gibbs}. %
Similarly, others \citep{feng2015optimal, forster2025improving, ouyang2016practical, borth1975total} target \gls{eig} in a more general class of models. %
\citet{grunwald2004game} study a duality between generalised entropy and minimax games and \citet{watson2016approximate} study minimax robust Bayesian decision making, but neither consider the setting where the decision maker has control over the observation process.

\section{Minimax Robust Experimental Design}
\label{sect:our_method}

\subsection{On the Order of Play}
\label{subsect:oop}

Due to the correspondence between uncertainty measures and Bayes actions (\cref{sect:background}), any experimental design method based on a worst-case uncertainty measure \citep{abdulsamad2026maximin, barlas2025robust, callahan2026misinformation} implicitly corresponds to a two-player game. In this game, a decision maker chooses designs and actions to minimise their expected loss against an adversary who chooses the model.

Formally, the adversary selects a model $q(\theta, h_T \mid \pi_\XX)$ from an \textit{ambiguity set} $Q$ \citep{kuhn2025distributinoally, wiesemann2014distributionally, rahimian2022frameworks} of alternative models. As we now consider multiple  models, the loss $\ell(a, \theta, q)$ can itself possibly depend on $q$. Robust experimental design methods which target a worst-case uncertainty measure then select a design policy against the worst-case model in $Q$, i.e., the design policy is obtained by solving the minimax problem
\begin{align} \label{eqn:worst_case_efl}
    \pi_\XX^* &= \argmin_{\pi_\XX \in \Pi_\XX}\, \sup_{q \in Q} \, \E_{q(\history \mid \pi_\XX)} \left[ {\sf H}_\ell\left[ q(\theta \mid h_T) \right] \right] \\
    &= \argmin_{\pi_\XX \in \Pi_\XX} \, \sup_{q \in Q} \, \E_{q(\history \mid \pi_\XX)}\left[ \inf_{a \in \AA} \E_{q(\theta \mid \history)}\left[ \ell(a, \theta, q) \right] \right]. \notag
\end{align}

Several existing robust methods have explicitly targeted uncertainties, and can be seen as special cases of \cref{eqn:worst_case_efl}, where $\AA = \PP(\Theta)$ and actions are scored via the log loss relative to the nominal prior, $\ell(a, \theta, q) = \log p(\theta) - \log a(\theta)$.\footnote{Because nature controls the marginal $q(\theta \mid x)$, the reference term $\log p(\theta)$ does not drop out, and so this loss does not formally give an \gls{eur} in the sense of \cref{eqn:eur}. This issue is secondary to the order of play.} \citet{abdulsamad2026maximin} take $Q$ to be a KL ball of joint laws
around the nominal model \citep{kuhn2025distributinoally}. The Bayes-optimal action is then nature's posterior ${q(\theta \mid y, x)}$, which allows the inner supremum to be solved in closed form, giving Sibson's $\alpha$-mutual information \citep{verdu2015alpha, sibson1969information, esposito2025sibson, esposito2022sibson, renyi1961measures} in~\cref{eqn:sibson_mi_main}. Similarly, although not originally posed in this way, the Gibbs \gls{eig} \citep{barlas2025robust} arises for a different
ambiguity set, defined over unnormalised models (see \cref{prop:gboed_game_formal}).

\looseness=-1
The second equality in \cref{eqn:worst_case_efl} reveals that any uncertainty-based robust BED method is \textit{implicitly a min--max--min game}, in which the action is chosen \textit{after} nature selects the model $q$. Crucially, the inner infimum over actions is taken against a single worst-case model's posterior, and consequently the decision maker acts using full knowledge of which model generated the data.

This has critical implications for the resulting design policy: nothing in \cref{eqn:worst_case_efl} rewards data that learns about the true data generating process. This yields data that does not attempt to distinguish between candidate models, as a design is scored only by how well it performs under a single worst-case model. %
Further, data which is informative under this worst-case model need not be informative under the true data generating process, as the worst-case model may bear little resemblance to the DGP we wish to act under.

Robust experimental design instead requires us to gather data that allows us to act under \textit{any} $q \in Q$, not just the worst-case model. To do so, 
downstream actions must depend on the model only through the observed data. This requires us to commit to an action policy before nature adversarially selects a model. %
That is, we must change the order of play. However, directly working with uncertainty measures precludes this, as uncertainty measures are implicitly fixing the order of play and thus hide this dependency on actions.

\subsection{Robust Experimental Design through a Min-Min-Max Game}
\label{subsect:min_min_max_game}

In \cref{eqn:worst_case_efl}, the action is chosen inside the expectation and separately for each history, so there is nothing to reorder. \actionbed \citep{rossa2026action} provides the missing step towards changing the order of play: under mild conditions (\cref{lemma:lifting}), the pointwise Bayes-optimal action can be lifted to an optimisation over (possibly stochastic) action policies $\pi_\AA \in \Pi_\AA$, so for any $q \in Q$
\begin{align} \label{eqn:lifting}
    \E_{q(\history \mid \pi_\XX)}\!\left[ \inf_{a \in \AA} \E_{q(\theta \mid \history)}\left[ \ell(a, \theta, q) \right] \right] \!=\!\!\inf_{\pi_\AA \in \Pi_\AA} \!\lossfunc(q, \pi_\XX, \pi_\AA)
\end{align}
where $\lossfunc(q, \pi_\XX, \pi_\AA) = \E_{q(\theta, \history \mid \pi_\XX) \pi_\AA(a \mid \history)}\left[ \ell(a, \theta, q) \right]$
is the expected loss of the policies when $(\theta, \history)$ is generated by
the model $q$ under the design policy $\pi_\XX$. Substituting
\cref{eqn:lifting} into \cref{eqn:worst_case_efl} makes the order of play
explicit: existing methods solve
$\inf_{\pi_\XX} \sup_{q \in Q} \inf_{\pi_\AA} \lossfunc(q, \pi_\XX, \pi_\AA)$,
in which a separate action policy is chosen for each model $q$.

In turn, it is now clear that we should not allow the action policy (implicit) access to the true model if we want to be robust. We therefore switch the order of play by instead solving the min--min--max game
\begin{equation} \label{eqn:main_minimax_problem}
    \pi_\XX^\star, \pi_\AA^\star \; = \argmin_{\pi_\XX \in \Pi_\XX, \, \pi_\AA \in \Pi_\AA} \; \sup_{q \in Q} \; \lossfunc(q, \pi_\XX, \pi_\AA).
\end{equation}
The policies are now fixed before nature selects a model, and the action policy can depend on the model only through the observed data. Crucially, we are therefore no longer taking Bayes actions under a worst-case model, as a single action policy must perform well under every model in $Q$. In turn, the design policy is rewarded for gathering data that lets it do so, either by discriminating between models when this changes the best action, or by being informative in the same way under every model; we make this precise in \cref{subsect:theory}. Further, \Cref{eqn:main_minimax_problem} robustifies the
action policy as well as the design policy, and the learned $\pi_\AA^\star$ is itself a robust decision rule that can be deployed directly.

\looseness=-1
\paragraph{Choosing a Loss.}
In standard Bayesian decision theory, the loss is a consequence of the decision maker's underlying preferences \citep{vonneumann1947theory, savage1972foundations, berger1985statistical}. However, there is generally not a unique choice of loss which is compatible with this system of preferences. In particular, under a single fixed model, adding any function of $\theta$ alone leaves the Bayes-optimal actions and designs unchanged. Moreover, any dependence of the loss on the model can simply be treated as part of the definition of a loss $\ell(a, \theta)$ that does not depend on the model.

In contrast, neither of these properties holds in the minimax setting, as our policies must act without knowing which model generated the data. In general, the loss $\ell(a, \theta, q)$ may now depend on which model we are acting under, e.g., a predictive loss where test data is drawn from $q$. Further, as noted in the classical minimax literature \citep{milnor1954games, savage1972foundations}, offsets that vary across models can change minimax solutions; replacing $\ell(a, \theta, q)$ by $\ell(a, \theta, q) - b(q)$ leaves \cref{eqn:main_minimax_problem} unchanged if $b$ is constant, but generally changes its solution otherwise. %
Note that offsets $b(\theta, q)$ enter $\lossfunc(q, \pi_\XX, \pi_\AA)$ only through its expectation over $\theta$ under $q$, so it suffices to consider offsets $b(q)$ only depending on $q$.

The choice of loss, including its offset across models, is therefore part of specifying the desired behaviour of the policies. Typically, we want a loss that acts like a regret, measuring how far an action falls short of what is achievable under $q$. Otherwise, our policies may focus on models that are irreducibly hard, rather than on models where better data can make the most difference. Such a loss can be specified directly, or by centering a preferred loss (like squared error) with a baseline $b(q)$ that measures the hardness of $q$, e.g., the expected loss of an oracle that knows $\theta$. As the offset $b(q)$ can be included in the definition of $\ell(a,\theta,q)$, minimax regret is a special case of \cref{eqn:main_minimax_problem}, and all of our results apply to it unchanged. 

Whether to train with a loss or a regret depends on the guarantee we want, since our objective certifies performance under the loss used in training (\cref{subsect:theory}).  The notions of loss and regret are also complementary, as a policy pair trained under one can be certified under the other (\cref{prop:guarantee}) after training. See \cref{app_subsect:choice_of_loss} for further discussion.

\subsection{Theory and Analysis}
\label{subsect:theory}

We now make the comparison between the two games precise. In particular, we show the min-min-max objective provides guarantees on the downstream loss, whereas the min-max-min objective does not. We further characterise the difference between these two objectives in terms of a generalised mutual information between the data and the unknown model.

\paragraph{Guarantees.}
We first compare the values
\begin{align} \label{eqn:min_min_max_val}
    \lossfunc^\star &:= \inf_{\pi_\XX, \pi_\AA} \; \sup_{q \in Q} \; \lossfunc(q, \pi_\XX, \pi_\AA) \\
    {\sf J}^\star &:= \inf_{\pi_\XX} \; \sup_{q \in Q} \; \inf_{\pi_\AA} \; \lossfunc(q, \pi_\XX, \pi_\AA),
\end{align}
which differ only in whether the action policy is chosen before or after nature. Our min-min-max value directly $\lossfunc^\star$ certifies performance under the true data-generating process, provided it lies in $Q$. In fact, the worst-case loss $\lossfunc^\prime(\pi_\XX, \pi_\AA) := \sup_{q \in Q} \lossfunc(q, \pi_\XX, \pi_\AA)$ provides an upper bound on the loss under the true model for \textit{any} policy pair, regardless of how they were fit.

\begin{restatable}[]{prop}{guarantee}
\label{prop:guarantee}
    Let $(\pi_\XX, \pi_\AA) \in \Pi_\XX \times \Pi_\AA$ be any policy pair, and suppose that the true data-generating process is a model $q^\dagger \in Q$. Then,
    \begin{equation} \label{eqn:guarantee}
        \lossfunc(q^\dagger, \pi_\XX, \pi_\AA) \leq {\lossfunc^\prime}(\pi_\XX, \pi_\AA).
    \end{equation}
\end{restatable}
As $\lossfunc^*$ is the greatest lower bound of $\lossfunc^\prime$, any minimax policies attaining the optimal $\lossfunc^*$ provide the tightest version of this bound. However, as \cref{prop:guarantee} does not depend on how the policies were obtained, certifying a trained policy pair only requires evaluating ${\lossfunc'}$, i.e., a maximisation over $Q$ with the policies held fixed. Note this requires an explicit action policy. Here $q^\dagger$ is a model of the full joint law of $(\theta, \history)$. When nature selects only the likelihood, as in our experiments, \cref{eqn:guarantee} bounds the expected loss when $\theta \sim p(\theta)$ and the data are generated by the true likelihood.

\looseness=-1
On the other hand, by the max--min inequality,
$\sup_{q} \inf_{\pi_\AA} \lossfunc(q, \pi_\XX, \pi_\AA) \leq \inf_{\pi_\AA} \sup_{q} \lossfunc(q, \pi_\XX, \pi_\AA)$
for every $\pi_\XX$, so ${\sf J}^\star \leq \lossfunc^\star$: the min--max--min value is always at least as optimistic as ours, and can be strictly more so. This optimism cannot be realised, however. The inner infimum in ${\sf J}^\star$
selects a separate action policy for each likelihood, so ${\sf J}^\star$ describes a decision maker who is told which likelihood generated the data, whereas in practice they observe only the data and are not somehow separately told about the true model. 
Since the true likelihood is unknown, a value certifies a policy pair only if it upper bounds the expected
loss under \textit{every} likelihood in $Q$, as $\lossfunc^\star$ does
(\cref{prop:guarantee}).

The following shows that ${\sf J}^\star$ fails to do so whenever the order of play matters, i.e., unless the games coincide, there exists a model which does \textit{worse} than ${\sf J}^\star$. Consequently, approaches based on the min-max-min formulation fail to target performance guarantees, even when perfectly optimised.

\begin{restatable}[]{prop}{noguarantee}
\label{prop:no_guarantee}
    Suppose ${\sf J}^\star < \lossfunc^\star$. Then for every policy pair $(\pi_\XX, \pi_\AA) \in \Pi_\XX \times \Pi_\AA$, there exists $q \in Q$ with
    \begin{equation}
        {\sf J}^\star < \lossfunc(q, \pi_\XX, \pi_\AA). %
    \end{equation}
\end{restatable}

\paragraph{Characterisation as Generalised Entropy.} 
To gain further insight, we now translate both games from losses into
uncertainties, using the generalised entropy of \cref{eqn:gen_entropy} as in
\cref{sect:background}. 

We now allow nature to randomise over models, i.e., we average $\lossfunc$ over $q \sim r$ drawn from a meta-distribution $r \in \PP(Q)$. However, when nature acts last, it gains nothing by randomising (\cref{prop:max_lifting}). This step is nonetheless key to our results though, as it \textit{convexifies} the adversary set, as $\PP(Q)$ is always convex. This allows us to handle non-convex $Q$, which is crucial for realistic notions of misspecification. %
 Each $r \in \PP(Q)$ induces a hierarchical model, in which the likelihood itself is an unknown latent variable, with joint law $\mu_r(q, \theta, \history \mid \pi_\XX) := r(q) p(\theta) q(\history \mid \theta, \pi_\XX)$. 
 
 The following theorem reinterprets the two games in terms of generalised entropies \citep{grunwald2004game}. As the loss $\ell(a, \theta ,q)$ may in general depend on $q$, we extend the generalised entropy (\cref{eqn:gen_entropy}) to beliefs $\nu$ over both the model and the parameter, $\mathsf{H}_\ell[\nu] := \inf_{a \in \mathcal{A}} \mathbb{E}_{\nu(q,\theta)}[\ell(a,\theta,q)]$, which reduces to the standard case when $\ell$ does not depend on $q$. If there is no uncertainty over $q$,
i.e., $\nu = \delta_q \otimes \nu'$ for some $q \in {Q}$ and $\nu' \in \mathcal{P}(\Theta)$, then
$\mathsf{H}_\ell[\nu] = \inf_{a \in \mathcal{A}} \mathbb{E}_{\nu'(\theta)}[\ell(a, \theta, q)]$, which coincides with the generalised entropy when $q$ is fixed but the loss depends on the model $q$.

\begin{theorem}[Informal] \label{theorem:eur_versions_main}
    Under regularity assumptions, for every $\pi_\XX \in \Pi_\XX$, the min-max game is equivalent to
\begin{align}
    &\inf_{\pi_\AA \in \Pi_\AA} \; \sup_{q \in Q} \; \lossfunc(q, \pi_\XX, \pi_\AA) \label{eqn:minminmax_entropy} \\
    &\qquad = \sup_{r \in \PP(Q)} \E_{\mu_r(\history \mid \pi_\XX)}\Big[ {\sf H}_\ell\big[ \mu_r(q, \theta \mid \history, \pi_\XX) \big] \Big].\notag
\end{align}
On the other hand, the max-min game is equivalent to
\begin{align}
    &\sup_{q \in Q} \; \inf_{\pi_\AA \in \Pi_\AA} \; \lossfunc(q, \pi_\XX, \pi_\AA) \label{eqn:minmaxmin_entropy}  \\
    &\qquad = \sup_{r \in \PP(Q)} \E_{\mu_r(q, \history \mid \pi_\XX)}\Big[ {\sf H}_\ell\big[ \delta_q \otimes \mu_r(\theta \mid \history, q, \pi_\XX) \big] \Big]. \notag
\end{align}
\end{theorem}

\Cref{theorem:eur_versions_main} shows that both games score a design policy
by a worst-case expected generalised posterior entropy, where nature selects a
distribution $r$ over models in response to $\pi_\XX$, and the likelihood
is treated as an unknown latent variable in the resulting hierarchical model
$\mu_r$. The games differ only in which posterior the entropy is evaluated
on. 

In our min--min--max game (\cref{eqn:minminmax_entropy}), ${\mu_r(q, \theta \mid \history, \pi_\XX)}$, captures the uncertainty in both the identity of the true model and its parameters, so the decision maker must act without knowing which model is in play. In the min--max--min game (\cref{eqn:minmaxmin_entropy}) $\mu_r(\theta \mid \history, q, \pi_\XX)$ instead \textit{conditions} on $q$: choosing the action after nature is equivalent to drawing $q \sim r$ and then revealing it to the decision maker. Since the latter objective is linear in $r$, nature gains nothing from mixing, and the design is in effect scored under a single worst-case likelihood, as discussed in \cref{subsect:oop}.

By expanding the definition of the generalised entropy, \cref{theorem:eur_versions_main} further shows us that 
\begin{align} \label{eqn:minminmax_gen_mi}
    \lossfunc^\star \! = \! \inf_{\pi_\XX} \sup_{r \in \PP(Q)} \! \big\{ \E_{q \sim r}\big[ \inf_{\pi_\AA} \lossfunc(q, \pi_\XX, \pi_\AA) \big] \! + \! {\sf I}_\ell^r(\pi_\XX) \big\}
\end{align}
\begin{align} \label{eqn:minmaxmin_gen_mi}
   {\sf J}^\star = \inf_{\pi_\XX} \sup_{r \in \PP(Q)} \E_{q \sim r}\big[ \inf_{\pi_\AA} \lossfunc(q, \pi_\XX, \pi_\AA) \big], 
\end{align}
where ${\sf I}_\ell^r(\pi_\XX) \geq 0$ is the generalised conditional mutual information between $\theta$ and the likelihood $q \sim r$ given the data, i.e., the expected reduction in loss from being told which likelihood generated the data (see~\cref{eqn:value_of_q} and \cref{appendix_sect:theory}).
Both criteria thus score $\pi_\XX$ by its optimal risk when $q$ is known (averaged over $q \sim r$), but ours additionally includes ${\sf I}_\ell^r$. %

Hence, the min-min-max game rewards design policies that make  ${\sf I}_\ell^r$ small, which can happen in two ways. First, if the data already reveal which likelihood generated them, being told it adds nothing. Second, if the optimal downstream action is roughly the same under every likelihood that remains plausible given the data, knowing which one is correct does not change what the decision maker does. Our design policy is therefore rewarded for gathering data that either help identify the correct model, or for which the optimal downstream action is insensitive to which model is correct.

\subsection{\ourmethod: A Practical Robust Objective}
\label{subsect:practicalities}

We now discuss how we approximate the minimax problem in \cref{eqn:main_minimax_problem} in practice. In our resulting method, \ourmethod (\textbf{A}ction \textbf{R}obust \textbf{E}xperimental \textbf{D}esign), we parametrise $\pi_\XX, \pi_\AA$ using neural networks, trained end-to-end with stochastic gradient methods. 

The main practical challenge is the inner supremum over $Q$, which is typically non-convex, may be infinite-dimensional, and must in principle be re-solved after every policy update. While alternating gradient updates between the policy and adversary seems attractive at first glance, we found this to be ineffective in practice, and this scheme is not guaranteed to converge even in simple settings \citep{daskalakis2017training, jin2020local, letcher2019differentiable, mazumdar2020gradient}.

Our approach is to instead regularise the adversary, so that the inner problem may be solved in closed-form. Let $r_0 \in \PP(Q)$ be a reference distribution over likelihoods, for which the only requirement is that we may easily sample from it. 

For a scalar $\beta > 0 $ we define the regularised worst-case loss functional
\begin{equation} \label{eqn:regularised_adversary}
    \lossfunc_\beta(\pi_\XX, \pi_\AA) \! := \! \!\! \! \sup_{r \in \PP(Q)} \! \Big \{\!\E_{q \sim r} \left[ \lossfunc(q, \pi_\XX, \pi_\AA) \right] - \frac{1}{\beta} \kl \left[ r \!\mid\mid\! r_0 \right] \! \Big\}.
\end{equation}
As in \cref{subsect:theory}, $\lossfunc_\beta$ allows the adversary to randomise over likelihoods, but also penalises deviations from the reference $r_0$. We emphasise that, while our penalty is a KL divergence, $Q$ itself is not restricted to being a KL ball, unlike previous methods \citep{abdulsamad2026maximin, go2022robust, barlas2025robust}. 

The key benefit of this regularisation is that it allows the inner maximisation problem to be solved in closed form \citep{donsker1975asymptotic}, enabling a practical training methodology.
\begin{restatable}[Informal]{prop}{gibbs_adversary}
\label{prop:gibbs_adversary}
    Under regularity conditions, for any $\pi_\XX \in \Pi_\XX$ and $\pi_\AA \in \Pi_\AA$,
    \begin{equation} \label{eqn:lse_objective}
        \lossfunc_\beta(\pi_\XX, \pi_\AA) = \frac{1}{\beta} \log \E_{q \sim r_0}\Big[ \exp\big(\beta \lossfunc(q, \pi_\XX, \pi_\AA)\big) \Big],
    \end{equation}
    and the supremum in \cref{eqn:regularised_adversary} is attained by ${r^\star(q) \propto \exp\big(\beta \lossfunc(q, \pi_\XX, \pi_\AA)\big)\, r_0(q)}$. 
\end{restatable}

The adversary thus reweights the reference $r_0$ towards models where current policies perform poorly. The scalar $\beta > 0$ plays the role of an inverse temperature, interpolating between a purely sampling-based objective with $r = r_0$ $(\beta \to 0)$ and the true hard-maximum objective in~\cref{eqn:main_minimax_problem} when $r_0$ has full support in $Q$ $(\beta \to \infty)$. See~\cref{app_subsect:reg_adv}. In \ourmethod, we fix $\beta > 0$ as a hyperparameter. \cref{eqn:minminmax_entropy} and~\cref{eqn:minminmax_gen_mi} immediately carry over to $\lossfunc_\beta$, with an additional KL penalty, so the regularised objective still rewards designs that resolve the model. %

\paragraph{Estimation.} In~\cref{eqn:lse_objective}, both the expectation over $q \sim r_0$ and the loss functional $\lossfunc(q, \pi_\XX, \pi_\AA)$ must be estimated. We draw $q_1, \dots, q_K \sim r_0$ and, for each $k$, simulate $M$ rollouts %
$(\theta_{k,m}, h_{T,k,m}, a_{k,m}) \sim q_k(\history, \theta \mid  \pi_\XX) \pi_\AA(a \mid \history)$. 
We then form the inner estimates $\widehat{\lossfunc}_k := M^{-1}\sum_{m=1}^M \ell(a_{k,m}, \theta_{k,m}, q_k)$
and obtain an estimator of~\cref{eqn:lse_objective} via
\begin{equation} \label{eqn:lse_estimator}
    \widehat{\lossfunc}_\beta := \frac{1}{\beta} \log \left( \frac{1}{K} \sum_{k=1}^K \exp \left(  \beta \widehat{\lossfunc}_k \right) \right).
\end{equation}
This gives us a nested Monte Carlo estimator \citep{rainforth2018nesting, rainforth2018nesting2} for the regularised minimax objective, which allows us to readily compute gradients of the policies when the likelihoods in $Q$ are reparametrisable. Otherwise, we use a REINFORCE-style estimator; see~\cref{appendix_sect:reinforce}. 

When $Q = \{q_1, \dots, q_K\}$ is finite and $r_0$ is uniform, the outer average can be computed exactly. Since \cref{eqn:lse_estimator} is then convex in the unbiased inner estimates, Jensen's inequality gives $\E[\widehat{\lossfunc}_\beta] \geq \lossfunc_\beta$, hence the upper bound $\max_k \lossfunc(q_k, \pi_\XX, \pi_\AA) \leq \E[\widehat{\lossfunc}_\beta] + \beta^{-1} \log K$.

\section{Experiments}
\label{sect:experiments}

\looseness=-1
We now demonstrate empirically that \ourmethod yields robust policies across a range of experimental design tasks. For non-robust baselines, we compare against \actionbed \citep{rossa2026action}, the closest non-robust analogue of
our method, and a Random baseline that trains an action policy on randomly selected designs. 

As robust baselines, we compare against the Gibbs \gls{eig} \citep{barlas2025robust}, which yields adaptive but not policy-based designs,
and Sibson's mutual information  \citep{abdulsamad2026maximin}, which yields static designs. As neither directly outputs actions, we take the
Bayes-optimal action under each experiment's loss with respect to the final robust posterior of each method, i.e. the Gibbs and tempered posteriors respectively.  We use $\alpha = 0.8$ for Sibson, and $\eta = 0.8$ for Gibbs, except on temporal discounting where Gibbs uses $\eta = 0.2$. See \cref{appendix_sect:experiments}.

We report the mean loss ($\pm$ one standard error) over $1\,024$ rollouts with $\theta$ drawn from the prior and observations drawn from the true \gls{dgp}, or $256$ for the Gibbs \gls{eig}, which is substantially more expensive as it optimises each design sequentially. We test all methods against an adversary which only modifies the likelihood component of the model. 

Although stochastic policies can in principle lead to improvements \citep{waite2022minimax, pinot2020randomization, kasy2016experimenters, banerjee2020theory}, we found they gave little to no benefit in our experiments (\cref{appendix_sect:addl_results}). This may reflect our particular parametrisation though, and we leave further investigation to future work.

\subsection{Linear Regression}
\label{subsect:experiments_lr}

\begin{figure}[!t]
    \centering
    \includegraphics[]{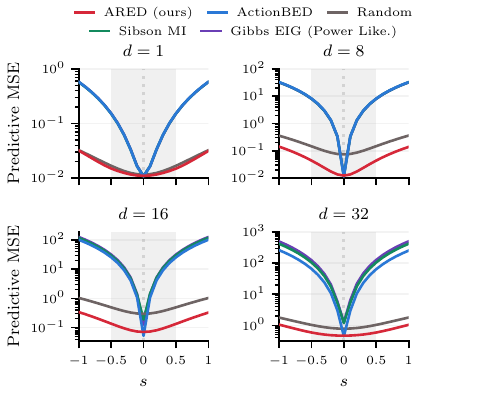}
    \caption{Predictive loss (mean $\pm$ s.e.) on linear regression under the likelihood $q_s$, as a function of the misspecification $s$. The shaded region shows the ambiguity set $|s| \leq 0.5$ with $s=0$ the nominal model. Standard errors are shown but negligible. The Sibson and Gibbs curves overlap with \actionbed for $d \in \{1, 8\}$, and show a similar trend for $d \in \{ 16, 32 \}$. Only \ourmethod outperforms Random across $s$.}
    \label{fig:lr_predictive_mse}
\end{figure}

We first consider the misspecified linear regression problem of
\citet{forster2025improving}. The goal is to fit a linear model in $d$ dimensions that predicts well under a test-time input distribution $p_*(x_*)$ \citep{smith2023prediction}, whose coordinates are $\mathrm{Beta}(5, 2)$ rescaled to $[-1, 1]$. We select $T=15$ designs $x_t \in [-1, 1]^d$, and we write $\widetilde{x}_t = [1, x_t^1, \dots, x_t^d]^{\sf T}$. See \cref{appendix_sect:addl_results} where we also consider a regret-based setup, using the minimal achievable loss as a baseline.

\looseness=-1
The nominal model has a Gaussian prior and likelihood $p(y \mid \theta, x) = \NN(y \mid \theta^{\sf T} \widetilde{x}, \sigma^2)$, and, following \citet{forster2025improving}, misspecification enters through a quadratic term, $q_s(y \mid \theta, x) = \NN(y \mid \theta^{\sf T} \widetilde{x} + s(\norm{x}^2 - 1), \sigma^2)$. We take $Q = \{ q_s : s \in [-0.5, 0.5] \}$ and $r_0$ uniform over $s$ in \ourmethod. %
The loss is a predictive squared error on inputs $x_* \sim p_*(x_*)$,
with test outcomes drawn from $q_s$, so that the loss depends on the model (\cref{app_subsect:choice_of_loss}).
For the Gibbs \gls{eig}, we use the power likelihood, as \citet{barlas2025robust} found all variants to perform similarly on linear
regression.

\Cref{fig:lr_predictive_mse} shows \actionbed, Sibson MI and the Gibbs
\gls{eig} perform similarly. All outperform Random under the nominal model
($s = 0$), but their losses rise sharply with $|s|$. Random is far less
sensitive to $s$. \ourmethod is similarly flat, but outperforms Random for every
$s$, and remains robust beyond the ambiguity set. The failure of the
baselines is clearest for $d = 1$. All three place designs on the boundary
$x = \pm 1$ (\cref{appendix_subsect:linear_gaussian}), where the
misspecification term $s(x^2 - 1)$ vanishes, so the data carry no information
about $s$. \ourmethod instead places designs in the interior
(\cref{fig:lr_rollouts}), where the curvature can be detected, as predicted by
\cref{subsect:theory}.

\subsection{Source Location Finding}
\label{subsect:experiments_lf}

\begin{figure}[!t]
    \centering
    \includegraphics[]{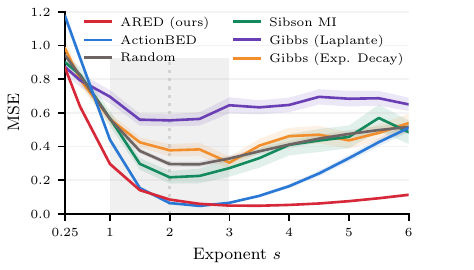}
    \caption{Loss (mean $\pm$ s.e.) on location finding as a function of the decay exponent $s$. The dotted line shows the nominal model $s = 2$, and the shaded region the ambiguity set $1 \leq s \leq 3$. \ourmethod is slightly worse than \actionbed near $s=2$ but far more robust elsewhere.}
    \label{fig:2d_2src_lf}
\end{figure}

Our second experiment is a misspecified variant of source location finding
\citep{sheng2005maximum}, a standard \gls{bed} benchmark
\citep{foster2021deep, blau2022optimizing, barlas2025robust,
phillips2026bayesian, huang2026efficient, rossa2026action}. The goal is to
locate two sources $\theta = (\theta_1, \theta_2)$, $\theta_k \in \R^2$, from
measurements of the total signal intensity at $T = 15$ locations
$x_t \in \R^2$. Under the likelihood $q_s$, observations are log-normal,
$\log y \sim \NN(\log \mu_s(\theta, x), \sigma^2)$, with mean intensity
\begin{equation}
    \mu_s(\theta, x) = b + \sum_{k=1}^2 \frac{a}{m + \norm{x - \theta_k}^s},
\end{equation}
where $a, b, m, \sigma^2 > 0$ are known and the prior is a standard Gaussian. The exponent $s > 0$ controls the signal decay rate, and the nominal model in the literature is an inverse-square law ($s = 2$). We treat the decay rate as uncertain, taking $Q = \{ q_s : s \in [1, 3] \}$ with $r_0$ uniform over $s$, $\AA = \Theta$, and a permutation-invariant squared-error loss \citep[Appendix~F]{rossa2026action}.

\Cref{fig:2d_2src_lf} shows \actionbed achieves the lowest loss at the nominal model, but its loss rises sharply away from it. \ourmethod is slightly worse at $s = 2$, but much better elsewhere, including outside the ambiguity set. Sibson performs only slightly better than Random, and its loss is no flatter in $s$. This is partly because its designs are static, which
shows the importance of adaptivity under misspecification. For the Gibbs \gls{eig}, we use the two variants that \citet{barlas2025robust} report performing best on location finding, \textit{Laplante} \citep{laplante2025robust} and \textit{Exponential Decay}. Their loss is typically worse than Random, as the Gibbs posteriors can fail to concentrate; their robust losses reduce the influence of each observation, which is further down-weighted by $\alpha$. %

\subsection{Temporal Discounting}
\label{subsect:experiments_htd}

\begin{figure}[!t]
    \centering
    \includegraphics[]{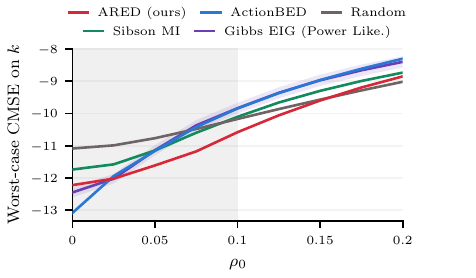}
    \caption{Loss (mean $\pm$ s.e.) on temporal discounting under the worst-case warp in the ambiguity set, as a function of the pointwise radius $\rho_0$. Standard errors are shown but negligible. Gibbs overlaps with \actionbed. \ourmethod is worse than \actionbed under the nominal model ($\rho_0 = 0$) but degrades far more slowly with $\rho_0$.}
    \label{fig:htd_gp_quant}
\end{figure}

Finally, we study temporal discounting, the decrease in the subjective value of a reward with the delay before it is received. Estimating
an individual's discount rate is important in fields like psychology and economics \citep{frederick2002time, ainslie1975specious, laibson1997golden}. Each design is a binary-choice question, ``would you prefer \pounds$R$ now or \pounds100 in $D$ days?'', so $x = (R, D)$ and $y \in \{0, 1\}$
indicates the response. We design $T = 10$ questions. The standard model
assumes hyperbolic discounting \citep{mazur1987adjusting, vincent2016hierarchical},
under which a reward of \pounds100 delayed by $D$ days has value $100\Delta$,
with discount factor $\Delta := 1/(1 + kD)$ and decay rate $k > 0$. The
participant's response depends on the difference between this value and $R$,
corrupted by response noise (see \cref{appendix_subsect:htd}). We take
$\AA = \R_{>0}$ and use the CMSE loss on $k$
\citep{rossa2026action}, which is a sum of the squared error on $k$ and the log-squared error. %

\looseness=-1
There is substantial disagreement in the literature about the form of the value function \citep{mazur1987adjusting, green2004discounting, doyle2013survey}. We
therefore introduce misspecification by replacing the value $100\Delta$ with
$100\,g(\Delta)$ for an unknown warp $g = \mathrm{id} + f$, where $f$ lies in
a ball in a reproducing kernel Hilbert space (RKHS)  with a squared-exponential kernel. Further, we construct this RKHS such that $f$ satisfies $f(0) = f(1) = 0$, so that immediate rewards keep their value and infinitely delayed rewards are worthless. The RKHS radius translates directly into a bound  on the pointwise deviation
$|g(\Delta) - \Delta| \leq \rho_0$, making this a highly interpretable choice. We train with $\rho_0 = 0.1$, i.e. the delayed reward is misvalued by at most \pounds10 at any point. The reference distribution $r_0$ is sampled from by drawing coefficients in a truncated eigenbasis of the kernel \citep{mercer1909functions, muandet2017kernel}, estimated using Nystr\"om's method \citep{nystrom1930praktische}. Results for a parametric alternative, the Green--Myerson family \citep{green2004discounting}, are in
\cref{appendix_subsect:htd}.

We evaluate each method under the worst-case warp of radius $\rho_0$, found by
optimising over the basis coefficients at evaluation time. %
\Cref{fig:htd_gp_quant} shows that \ourmethod incurs a higher loss than
\actionbed under the nominal model, but a lower loss as misspecification
grows. %
The Gibbs \gls{eig} closely tracks \actionbed, except for small $\rho_0$ where it lags. While the Sibson MI provides some gains at large $\rho_0$, its loss is generally higher than \ourmethod's.

\begin{figure}[!t]
    \centering
    \includegraphics[]{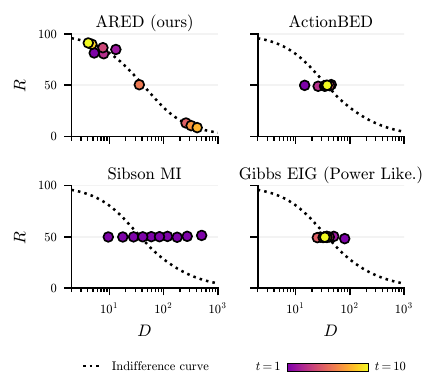}
    \caption{Designs $(R, D)$ selected by each method on temporal discounting, under worst-case warps in the RKHS ambiguity set. The other methods fix $R \approx 50$ and vary only the delay, whereas \ourmethod spreads its designs across a range of immediate rewards.}
    \label{fig:htd_rollouts}
\end{figure}

\looseness=-1
The designs in \cref{fig:htd_rollouts} illustrate why. \ourmethod spreads its designs out, whereas the baselines do not. Designs are most informative near the participant's {indifference curve}, the set of designs $(R, D)$ at which the two options have equal value, so that the participant is equally likely to choose either. 

Under the nominal model, the indifference delay $D^*$ at a fixed immediate reward $R_0$ satisfies $100/(1 + kD^*) = R_0$, so locating it determines $k$. %
\actionbed, Sibson and the Gibbs \gls{eig} exploit this, as all fix $R \approx 50$ and vary only the delay. Under a warped model, however, indifference requires $100\, g(1/(1 + kD^*)) = R_0$, so the indifference delay at a single $R_0$ confounds the decay rate with the shape of the value function. \ourmethod instead spreads its designs out over a wide range of immediate rewards, tracing out the indifference curve at many points. As discussed in \cref{sect:our_method}, this kind of model-discriminating data is exactly what the min--min--max game rewards, allowing the action policy to account for the warp.%

\section{Conclusion}
\label{sect:conclusion}

We introduce a framework for robust experimental design under model
misspecification, which jointly learns design and action policies that simultaneously perform well across every likelihood in an ambiguity set. Viewed through uncertainty reduction, existing robust methods appear to differ only in how they robustify the uncertainty measure. Recasting them in loss-driven terms reveals that the decision maker acts after nature selects the likelihood, which is equivalent to revealing the likelihood to them, so designs are never rewarded for discriminating between likelihoods. 

By lifting the downstream action to a policy, we instead let the decision maker commit first. The resulting objective differs from existing ones by the value of knowing the likelihood, rewarding data that identify it when this matters for the downstream action. Across several misspecified tasks, our practical KL-regularised method, \ourmethod, yields robust designs and decisions, whereas existing robust methods often improve little on non-robust ones. %

\subsection*{Acknowledgements}

GK and TR are supported by the UK EPSRC grant EP/Y037200/1. ZH is supported by the EPSRC CDT in Statistics and Machine Learning (EP/Y034813/1).

\bibliography{refs}
\bibliographystyle{apalike}

\clearpage
\appendix
\crefalias{section}{appendix}
\crefalias{subsection}{appendix}
\thispagestyle{empty}

\onecolumn
\aistatstitle{Robust Experimental Design Should Target Actions, Not Uncertainty: \\
Supplementary Materials}

\section{Theory and Proofs}
\label{appendix_sect:theory}
This section contains full proofs and additional discussion of our theoretical results. We use the convention that the total variation distance between two measures $\mu, \nu$ is $\norm{\mu - \nu}_{\mathrm{TV}} = \sup_{A}\left| \mu(A) - \nu(A) \right|$.

\paragraph{Setup.} Throughout, $\Theta$, $\XX$, $\YY$ and $\AA$ are standard Borel spaces, and all policies are Markov kernels. We write $\HH = \XX^T \times \YY^T$ for the space of all histories. For each $\pi_\XX \in \Pi_\XX$, a model $q \in Q$ induces a joint law $q(\theta, \history \mid \pi_\XX) \in \PP(\Theta \times \HH)$, and the loss functional for a loss $\ell: \AA \times \Theta \times Q \to \R$ is
\begin{equation} \label{eqn:loss_functional}
    \lossfunc(q, \pi_\XX, \pi_\AA) := \E_{q(\theta, \history \mid \pi_\XX) \pi_\AA(a \mid \history)}\left[ \ell(a, \theta, q) \right].
\end{equation}

Here, we allow for the loss to depend on the model, as is the case for predictive losses (\cref{app_subsect:choice_of_loss}), where test outcomes are drawn from $q$, and similarly for regrets. To allow nature to randomise, we equip $Q$ with a $\sigma$-algebra, and assume that $q \mapsto q(B \mid \pi_\XX)$ is measurable for every measurable $B \subseteq \Theta \times \HH$ and $\pi_\XX \in \Pi_\XX$, so that the hierarchical model $\mu_r(q, \theta, \history \mid \pi_\XX) = r(q) q(\theta, \history \mid \pi_\XX)$ is well-defined for every $r \in \PP(Q)$. When $Q$ is a topological space, we use its Borel $\sigma$-algebra and equip $\PP(Q)$ with the narrow topology. Observe that $\PP(Q)$ is convex regardless of $Q$.

\paragraph{Assumptions.} We make the following assumptions where necessary.
\begin{assumption} \label{assump:bounded_loss}
    The loss $\ell: \AA \times \Theta \times Q \to \R$ is jointly measurable and bounded below.
\end{assumption}
\begin{assumption} \label{assump:convex_policy}
    The set of admissible action policies is $\Pi_\AA = \PP(\AA \mid \HH)$, the set of all Markov kernels from $\HH$ to $\AA$.
\end{assumption}
\begin{assumption} \label{assump:compact_ambiguity}
    The space $Q$ is a compact metrizable space.
\end{assumption}
\begin{assumption} \label{assump:conts_tv}
    The space $Q$ is a topological space and, for every $\pi_\XX \in \Pi_\XX$, the map $q \mapsto q(\theta, \history \mid \pi_\XX)$ from $Q$ to $\PP(\Theta \times \HH)$ is continuous in total variation.
\end{assumption}
\begin{assumption} \label{assump:loss_conts_q}
    The space ${Q}$ is a topological space and, for every $a \in \mathcal{A}$ and $\theta \in \Theta$, the map $q \mapsto \ell(a, \theta, q)$ is continuous.
\end{assumption}
\begin{assumption} \label{assump:envelope}
    There exist non-empty measurable sets $\AA_1 \subseteq \AA_2 \subseteq \dots$ with $\bigcup_n \AA_n = \AA$, and measurable functions $g_n: \Theta \to [0, \infty)$ with $\ell(a, \theta, q) \leq g_n(\theta)$ for all $a \in \AA_n$, $\theta \in \Theta$, and $q \in Q$, such that for every $n \in \mathbb{N}$ and $\pi_\XX \in \Pi_\XX$,
    \begin{equation}
        \lim_{m \to \infty} \sup_{q \in Q} \E_{q(\theta \mid \pi_\XX)}\left[ g_n(\theta) \1\{ g_n(\theta) > m \} \right] = 0,
    \end{equation}
    where $q(\theta \mid \pi_\XX)$ denotes the marginal of $q(\theta, \history \mid \pi_\XX)$ over $\theta$.
\end{assumption}

\cref{assump:bounded_loss} ensures that all expected losses are well-defined in $(-\infty, \infty]$, and that orders of integration may be exchanged by Tonelli's theorem. The lower bound is required to hold uniformly, i.e., there is a $c \ge 0$ with $\ell(a, \theta, q) \ge -c$ for all $a$, $\theta$ and $q$. It permits losses that are unbounded above, such as the squared error, and policies whose expected loss is infinite, but excludes the log loss $\ell(a, \theta, q) = -\log a(\theta)$ on continuous $\Theta$ unless the densities in $\AA$ are uniformly bounded. This can be handled by truncating the log loss from below at some $-c$. \cref{assump:convex_policy} is used in two ways in \cref{app:order_of_play}: $\Pi_\AA$ is convex, which allows the order of play to be exchanged, and it contains every deterministic policy, which allows Bayes-optimal actions to be lifted to action policies. Importantly, we place no further restrictions on $\pi_\AA(\cdot \mid \history) \in \PP(\AA)$, which may be a Dirac measure.

Since \cref{assump:bounded_loss} permits infinite expected losses, some results are stated only for policies with a finite worst-case loss, $\sup_{q \in Q} \lossfunc(q, \pi_\XX, \pi_\AA) < \infty$. This is a condition on the policies rather than on the problem: whenever $\lossfunc^\star < \infty$, only such policies can be minimax optimal.

\cref{assump:compact_ambiguity} and \cref{assump:conts_tv} are more substantive assumptions which together imply that the set of induced laws $\{ q(\theta, \history \mid \pi_\XX) : q \in Q \}$ is compact in total variation. Under \cref{assump:conts_tv}, the measurability of $q \mapsto q(B \mid \pi_\XX)$ assumed above is automatic, as this map is continuous. Both assumptions hold trivially when $Q$ is finite and carries the discrete topology. More generally, they hold for continuously parametrised families (\cref{prop:parametric_assumptions}), like those used in our linear regression and location finding experiments, and also for the nonparametric RKHS ambiguity set used in our temporal discounting experiment (\cref{prop:rkhs_assumptions}). Together, these cover every ambiguity set used in this work.

The following result verifies \cref{assump:compact_ambiguity} and \cref{assump:conts_tv} for continuously parametrised families of likelihoods, including every parametric ambiguity set used in our experiments.

\begin{prop}[Parametric ambiguity sets] \label{prop:parametric_assumptions}
    Suppose that nature selects only the likelihood, as in \cref{subsect:theory}, so that a likelihood $q(y \mid \theta, x)$ induces the joint law
    \begin{equation} \label{eqn:likelihood_induced_law}
        q(\theta, \history \mid \pi_\XX) = p(\theta) \prod_{t=1}^T \pi_\XX(x_t \mid h_{t-1}) \, q(y_t \mid \theta, x_t).
    \end{equation}
    Let $\Psi$ be a compact metrizable space, such as a compact subset of $\R^d$, and let $Q = \{ q_\psi : \psi \in \Psi \}$, which we identify with $\Psi$, so that nature selects $\psi \in \Psi$. Suppose that there is a $\sigma$-finite measure $\nu$ on $\YY$ such that
    \begin{enumerate}
        \item[(i)] for every $\psi \in \Psi$, the likelihood $q_\psi(\cdot \mid \theta, x)$ has a density $q_\psi(y \mid \theta, x)$ with respect to $\nu$, which is jointly measurable in $(y, \theta, x)$; and
        \item[(ii)] for every $(y, \theta, x) \in \YY \times \Theta \times \XX$, the map $\psi \mapsto q_\psi(y \mid \theta, x)$ is continuous on $\Psi$.
    \end{enumerate}
    Then \cref{assump:compact_ambiguity} and \cref{assump:conts_tv} hold. 
\end{prop}
\begin{proof}
    \cref{assump:compact_ambiguity} holds by assumption, since $Q$ is identified with $\Psi$. For \cref{assump:conts_tv}, fix $\pi_\XX \in \Pi_\XX$. As $\Psi$ is metrizable, it suffices to show that $\norm{q_{\psi_n}(\theta, \history \mid \pi_\XX) - q_\psi(\theta, \history \mid \pi_\XX)}_{\mathrm{TV}} \to 0$ whenever $\psi_n \to \psi$ in $\Psi$.

    We may assume without loss of generality that $\nu$ is a probability measure. Indeed, as $\nu$ is $\sigma$-finite, there is a measurable $w: \YY \to (0, \infty)$ with $\int w \d \nu = 1$, and replacing $\nu$ by $w \nu$ and each density $q_\psi(y \mid \theta, x)$ by $q_\psi(y \mid \theta, x) / w(y)$ preserves (i) and (ii), as $w$ does not depend on $\psi$.

    Now define the probability measure $m$ on $\Theta \times \HH$ by drawing $\theta$ from the prior, designs from $\pi_\XX$, and observations from $\nu$, i.e., 
    \begin{equation}
        m(\theta, \history) := p(\theta) \prod_{t=1}^T \pi_\XX(x_t \mid h_{t-1}) \, \nu(y_t).
    \end{equation}
    This does not depend on $\psi$. For each $\psi \in \Psi$ let $F_\psi(\theta, \history) := \prod_{t=1}^T q_\psi(y_t \mid \theta, x_t)$,
    which is measurable by (i). Integrating out $y_T, x_T, \dots, y_1, x_1$ in turn and applying Tonelli's theorem shows that $\int g \d q_\psi(\cdot \mid \pi_\XX) = \int g F_\psi \d m$ for every non-negative measurable $g$. Hence $F_\psi$ is a probability density of $q_\psi(\theta, \history \mid \pi_\XX)$ with respect to $m$. By (ii), $F_{\psi_n} \to F_\psi$ pointwise on $\Theta \times \HH$, as a finite product of convergent sequences. Since every $F_{\psi_n}$ and $F_\psi$ integrates to one under $m$, Scheff\'e's lemma \citep[5.10]{williams1991probability} gives
    \begin{equation}
        \norm{q_{\psi_n}(\theta, \history \mid \pi_\XX) - q_\psi(\theta, \history \mid \pi_\XX)}_{\mathrm{TV}} = \frac{1}{2} \int \left| F_{\psi_n} - F_\psi \right| \d m \to 0.
    \end{equation}
\end{proof}

\paragraph{Application to our experiments.} We now show that \cref{prop:parametric_assumptions} holds for the ambiguity sets used for linear regression (\cref{subsect:experiments_lr}), location finding (\cref{subsect:experiments_lf}) and the Green--Myerson family in temporal discounting (\cref{appendix_subsect:htd}). In each case here, $\Psi$ is a compact interval, the prior is fixed, and each density below is continuous, and hence measurable, in $(y, \theta, x)$. It therefore remains only to check (ii).
    \begin{itemize}
        \item \emph{Linear regression.} $\Psi = [-0.5, 0.5]$, $\nu$ is Lebesgue measure on $\R$, and $q_s(y \mid \theta, x)$ in \cref{eqn:lr_misspec} is continuous in $s$.
        \item \emph{Location finding.} $\Psi = [1, 3]$, $\nu$ is Lebesgue measure on $(0, \infty)$, and $q_s(y \mid \theta, x) = (y \sigma \sqrt{2 \pi})^{-1} \exp\big( -(\log y - \log \mu_s(\theta, x))^2 / 2 \sigma^2 \big)$. By \cref{eqn:lf_mean}, $s \mapsto \mu_s(\theta, x)$ is continuous on $[1, 3]$, since $s \mapsto \norm{x - \theta_k}^s$ is continuous (and identically zero if $x = \theta_k$) and $m > 0$. Moreover, $\mu_s(\theta, x) \geq b > 0$, so $s \mapsto \log \mu_s(\theta, x)$ is continuous.
        \item \emph{Temporal discounting (Green--Myerson).} $\Psi = [0.75, 1.25]$, $\nu$ is counting measure on $\{0, 1\}$, and $q_s(y = 1 \mid \theta, x) = \epsilon + (1 - 2\epsilon) \Phi\big( (100 \, \Delta^s - R) / \alpha \big)$, where $\Delta = 1/(1 + kD) \in (0, 1)$ and $\alpha > 0$. This is continuous in $s$, and so is $q_s(y = 0 \mid \theta, x) = 1 - q_s(y = 1 \mid \theta, x)$. \qedhere
    \end{itemize}
We verify the RKHS ambiguity set used in our temporal discounting experiments in \cref{prop:rkhs_assumptions}. 

In contrast, \cref{assump:compact_ambiguity} and \cref{assump:conts_tv} can fail for ambiguity sets defined by divergence balls. For example, a KL ball around the nominal model is compact in the narrow topology \citep[Lemma~1.4.3]{dupuis1997weak}, but in general not in total variation. However, nonparametric ambiguity sets are not \textit{necessarily} excluded, and we emphasise that \cref{assump:compact_ambiguity} and \cref{assump:conts_tv} are sufficient conditions chosen to cover the ambiguity sets used in this work, rather than fundamental restrictions of our framework.

\Cref{assump:loss_conts_q} holds trivially when $\ell$ does not depend on $q$, as in
our location finding and temporal discounting experiments. It is used
only in the proofs of \Cref{lemma:loss_lsc} and \Cref{lemma:narrow_continuity}, to pass
limits in $q$ through the loss. For linear regression, with ${Q}$ identified with $\Psi = [-0.5, 0.5]$, the loss in \Cref{eq:lr-loss} is a quadratic polynomial in $s$, and so is continuous. If $\ell$ is replaced by a regret $\ell(a, \theta, q) - b(q)$, then \Cref{assump:bounded_loss,assump:loss_conts_q,assump:envelope} continue to hold whenever $b$ is bounded and continuous on ${Q}$, with $g_n$ replaced by $g_n + \sup_{q \in {Q}} |b(q)|$ in \Cref{assump:envelope}. For example, this is the case for the linear regression baseline $b_\theta(q_s) = \sigma^2 + c_d s^2$ considered in \Cref{app_subsect:choice_of_loss}.

\cref{assump:envelope} replaces an upper bound on the loss, and is used only in \cref{app:order_of_play}. It requires that the loss is dominated, uniformly over $Q$, by a uniformly integrable function of $\theta$ once the actions are restricted to $\AA_n$, and holds with $\AA_n = \AA$ and constant $g_n$ if $\ell$ is bounded above. If nature selects only the likelihood, then $q(\theta \mid \pi_\XX) = p(\theta)$ for every $q \in Q$, and the condition reduces to $\E_{p(\theta)}\left[ g_n(\theta) \right] < \infty$. For example, the squared error $\ell(a, \theta, q) = \norm{a - \theta}^2$ on $\AA = \Theta = \R^d$ satisfies \cref{assump:envelope} with $\AA_n = \{ a : \norm{a} \leq n \}$ and $g_n(\theta) = 2 n^2 + 2 \norm{\theta}^2$ whenever the prior has a finite second moment. Similarly, the predictive loss of our linear regression
experiment depends on the model through the test
outcome, and is given in closed form by
\begin{equation}\label{eq:lr-loss}
  \ell(\hat\theta, \theta, q_s)
  = \sigma^2 + \mathbb{E}_{p_*(x_*)}\Big[
      \big((\theta - \hat\theta)^{\mathsf{T}}\tilde{x}_*
      + s(\|x_*\|^2 - 1)\big)^2\Big].
\end{equation}
Since $\|\tilde{x}_*\|^2 \le d + 1$ and $0 \le \|x_*\|^2 \le d$ for
$x_* \in [-1, 1]^d$, \Cref{assump:envelope} holds with
$\mathcal{A}_n = \{\hat\theta : \|\hat\theta\| \le n\}$ and $g_n(\theta) = \sigma^2 + 4(d + 1)(n^2 + \|\theta\|^2) + \tfrac{1}{2}\max\{1, (d - 1)^2\}$
for all $|s| \le 1/2$, as the prior is Gaussian.

\subsection{Basic Results}

We first prove a basic regularity lemma about the loss functional $\lossfunc$.

\begin{lemma}\label{lemma:loss_lsc}
  Under \Cref{assump:bounded_loss}, for every $\pi_{\mathcal{X}} \in \Pi_{\mathcal{X}}$ and $\pi_{\mathcal{A}} \in \Pi_{\mathcal{A}}$, the expected loss  $\lossfunc(q, \pi_{\mathcal{X}}, \pi_{\mathcal{A}})$ is well-defined for every
  $q \in {Q}$, with values in $[\inf \ell, \infty]$, and  $q \mapsto \lossfunc(q, \pi_{\mathcal{X}}, \pi_{\mathcal{A}})$ is measurable. If \Cref{assump:compact_ambiguity,assump:conts_tv,assump:loss_conts_q} also hold, then this map is lower
  semicontinuous. 
\end{lemma}

\begin{proof}
  Let $c \ge 0$ be such that $\ell \ge -c$, and define
  \[
    f_q(\theta, h_T)
    := \int \ell(a, \theta, q)\, \pi_{\mathcal{A}}(\mathrm{d}a \mid h_T).
  \]
  Since $\ell + c \ge 0$ is jointly measurable and $\pi_{\mathcal{A}}$ is
  a Markov kernel, $(q, \theta, h_T) \mapsto f_q(\theta, h_T)$ is
  well-defined and measurable, with values in $[\inf \ell, \infty]$
  \citep[Lemma~1.41]{kallenberg2002foundations}. Hence
  $\lossfunc(q, \pi_{\mathcal{X}}, \pi_{\mathcal{A}})
   = \mathbb{E}_{q(\theta, h_T \mid \pi_{\mathcal{X}})}[f_q(\theta, h_T)]
   \in [\inf \ell, \infty]$
  is well-defined, and it is measurable in $q$ by the same result, as
  $q \mapsto q(\theta, h_T \mid \pi_{\mathcal{X}})$ is a Markov kernel.

  Now suppose that \Cref{assump:compact_ambiguity,assump:conts_tv,assump:loss_conts_q} hold. As ${Q}$ is
  metrizable, it suffices to show that
  $\liminf_k \lossfunc(q_k, \pi_{\mathcal{X}}, \pi_{\mathcal{A}}) \ge \lossfunc(q, \pi_{\mathcal{X}}, \pi_{\mathcal{A}})$ whenever $q_k \to q$. Write $\mathbb{E}_k$ and $\mathbb{E}$ for
  expectations under $q_k(\theta, h_T \mid \pi_{\mathcal{X}})$ and   $q(\theta, h_T \mid \pi_{\mathcal{X}})$, and let
  $\delta_k := \|q_k(\theta, h_T \mid \pi_{\mathcal{X}})
               - q(\theta, h_T \mid \pi_{\mathcal{X}})\|_{\mathrm{TV}}$,
  so that $\delta_k \to 0$ by \Cref{assump:conts_tv}. By \Cref{assump:loss_conts_q} and Fatou's
  lemma, which applies as $\ell \ge -c$, we have
  $\liminf_k f_{q_k}(\theta, h_T) \ge f_q(\theta, h_T)$ for every
  $(\theta, h_T)$. Fix $m \in \mathbb{N}$. Since $\min(f_{q_k}, m)$ takes
  values in $[-c, m]$,
  \[
    \mathbb{E}_k[\min(f_{q_k}, m)]
    \ge \mathbb{E}[\min(f_{q_k}, m)] - (m + c)\,\delta_k,
  \]
  and by Fatou's lemma,
  $\liminf_k \mathbb{E}[\min(f_{q_k}, m)] \ge \mathbb{E}[\min(f_q, m)]$.
  Hence
  \[
    \liminf_{k \to \infty} L(q_k, \pi_{\mathcal{X}}, \pi_{\mathcal{A}})
    \ge \liminf_{k \to \infty} \mathbb{E}_k[\min(f_{q_k}, m)]
    \ge \mathbb{E}[\min(f_q, m)],
  \]
  and letting $m \to \infty$ gives the claim by monotone convergence.
\end{proof}

By \cref{lemma:loss_lsc}, under \cref{assump:bounded_loss} the expected loss against a randomised adversary $r \in \PP(Q)$,
\begin{equation} \label{eqn:loss_functional_randomised}
    \lossfunc(r, \pi_\XX, \pi_\AA) := \E_{q \sim r}\left[ \lossfunc(q, \pi_\XX, \pi_\AA) \right] = \E_{\mu_r(q, \theta, \history \mid \pi_\XX) \pi_\AA(a \mid \history)}\left[ \ell(a, \theta, q) \right],
\end{equation}
is well-defined in $(-\infty, \infty]$, where the second equality is Tonelli's theorem, which applies as $\ell$ is bounded below. In particular, $\lossfunc(\delta_q, \pi_\XX, \pi_\AA) = \lossfunc(q, \pi_\XX, \pi_\AA)$. The next lemma shows that optimising an expectation over a set of distributions containing all point masses is equivalent to optimising pointwise.

\begin{lemma} \label{lemma:randomising_is_null}
    Let $X$ be a measurable space, let $f: X \to (-\infty, \infty]$ be measurable and bounded below, and let $B \subseteq \PP(X)$ be such that $\{ \delta_x: x \in X \} \subseteq B$. Then,
    \begin{equation}
        \inf_{\mu \in B} \E_{x \sim \mu}[f(x)] = \inf_{x \in X} f(x) \qquad \text{and} \qquad \sup_{\mu \in B} \E_{x \sim \mu}[f(x)] = \sup_{x \in X} f(x).
    \end{equation}
\end{lemma}
\begin{proof}
    As $f$ is bounded below, $\int f \d \mu \in (-\infty, \infty]$ is well-defined for every $\mu \in B$, and $\inf_{x \in X} f(x) \leq \int f \d \mu \leq \sup_{x \in X} f(x)$ by monotonicity of the integral. Conversely, for each $x \in X$ we have $\delta_x \in B$ and $\int f \d \delta_x = f(x)$, so that $\inf_{\mu \in B} \int f \d \mu \leq f(x) \leq \sup_{\mu \in B} \int f \d \mu$. Taking the infimum and the supremum over $x \in X$ yields the two claims.
\end{proof}

In particular, an adversary that randomly selects $q \in Q$ can do no better than a deterministic adversary against any fixed design and action policy, as claimed in \cref{subsect:theory}.

\begin{restatable}[]{prop}{stochadvlift} \label{prop:max_lifting}
    Under \cref{assump:bounded_loss}, for every $\pi_\XX \in \Pi_\XX$ and $\pi_\AA \in \Pi_\AA$, we have that $\sup_{r \in \PP(Q)} \lossfunc(r, \pi_\XX, \pi_\AA) = \sup_{q \in Q} \lossfunc(q, \pi_\XX, \pi_\AA)$.
\end{restatable}
\begin{proof}
    By \cref{lemma:loss_lsc}, $q \mapsto \lossfunc(q, \pi_\XX, \pi_\AA)$ is measurable and bounded below, so the claim follows from \cref{lemma:randomising_is_null} with $X = Q$, $B = \PP(Q)$ and $f = \lossfunc(\cdot, \pi_\XX, \pi_\AA)$.
\end{proof}

\subsection{Regularised Adversary}
\label{app_subsect:reg_adv}

We now discuss the regularised adversary. Using the Gibbs variational principle \citep{donsker1975asymptotic}, it is possible to give a closed-form solution to the inner maximisation problem, as an exponential tilting of the reference $r_0$. The following is a formal restatement of~\cref{prop:gibbs_adversary}, which also makes precise the sense in which $\beta$ interpolates between the reference $r_0$ and the worst case over $Q$.

\begin{prop}
\label{prop:gibbs_adversary_formal}
    Fix $\pi_\XX \in \Pi_\XX$ and $\pi_\AA \in \Pi_\AA$, and suppose that \cref{assump:bounded_loss} holds and that $\sup_{q \in Q} \lossfunc(q, \pi_\XX, \pi_\AA) < \infty$. Then:
    \begin{enumerate}
        \item For every $\beta > 0$, \cref{eqn:lse_objective} holds, and the supremum in \cref{eqn:regularised_adversary} is uniquely attained by the probability measure $r^\star$ defined by
        \begin{equation}
            \frac{\d r^\star}{\d r_0}(q) = \frac{\exp\big(\beta \lossfunc(q, \pi_\XX, \pi_\AA)\big)}{\E_{q' \sim r_0}\big[\exp\big(\beta \lossfunc(q', \pi_\XX, \pi_\AA)\big)\big]}.
        \end{equation}
        \item The map $\beta \mapsto \lossfunc_\beta(\pi_\XX, \pi_\AA)$ is non-decreasing on $(0, \infty)$, with
        \begin{equation}
            \lim_{\beta \to 0} \lossfunc_\beta(\pi_\XX, \pi_\AA) = \lossfunc(r_0, \pi_\XX, \pi_\AA), \qquad \lim_{\beta \to \infty} \lossfunc_\beta(\pi_\XX, \pi_\AA) = \operatorname*{ess\,sup}_{q \sim r_0} \lossfunc(q, \pi_\XX, \pi_\AA).
        \end{equation}
        In particular, $\lossfunc(r_0, \pi_\XX, \pi_\AA) \leq \lossfunc_\beta(\pi_\XX, \pi_\AA) \leq \operatorname*{ess\,sup}_{q \sim r_0} \lossfunc(q, \pi_\XX, \pi_\AA) \leq \sup_{q \in Q} \lossfunc(q, \pi_\XX, \pi_\AA)$ for every $\beta > 0$.
        \item If \cref{assump:compact_ambiguity}, \cref{assump:conts_tv}, and \cref{assump:loss_conts_q} also hold, then
        \begin{equation}
            \operatorname*{ess\,sup}_{q \sim r_0} \lossfunc(q, \pi_\XX, \pi_\AA) = \sup_{q \in \mathrm{supp}(r_0)} \lossfunc(q, \pi_\XX, \pi_\AA),
        \end{equation}
        which is $\sup_{q \in Q} \lossfunc(q, \pi_\XX, \pi_\AA)$ when $r_0$ has full support.
    \end{enumerate}
\end{prop}
\begin{proof}
    By \cref{lemma:loss_lsc} and assumption, $q \mapsto \lossfunc(q, \pi_\XX, \pi_\AA)$ is measurable and bounded.

    \textit{Part (i).} This is the Gibbs variational principle for bounded measurable functions \citep[Proposition~1.4.2]{dupuis1997weak}, applied to $q \mapsto -\beta \lossfunc(q, \pi_\XX, \pi_\AA)$ and divided by $\beta$.

    \textit{Part (ii).} By part (i),
    \begin{equation}
        \lossfunc_\beta(\pi_\XX, \pi_\AA) = \log \left( \E_{q \sim r_0}\Big[ \exp\big(\lossfunc(q, \pi_\XX, \pi_\AA)\big)^\beta \Big]^{1/\beta} \right)
    \end{equation}
    is the logarithm of the $L^\beta(r_0)$ norm of the bounded function $q \mapsto \exp\big(\lossfunc(q, \pi_\XX, \pi_\AA)\big)$. As $r_0$ is a probability measure, this norm is non-decreasing in $\beta$, and converges to $\exp\big(\E_{q \sim r_0}\left[ \lossfunc(q, \pi_\XX, \pi_\AA) \right]\big)$ as $\beta \to 0$ and to $\exp\big(\operatorname*{ess\,sup}_{q \sim r_0} \lossfunc(q, \pi_\XX, \pi_\AA)\big)$ as $\beta \to \infty$ \citep[Chapter~3, Exercises~4 and~5]{rudin1987real}. Taking logarithms gives the claim, as $\E_{q \sim r_0}\left[ \lossfunc(q, \pi_\XX, \pi_\AA) \right] = \lossfunc(r_0, \pi_\XX, \pi_\AA)$ by \cref{eqn:loss_functional_randomised}.

    \textit{Part (iii).} Since $Q$ is compact and metrizable, it is separable, so $\mathrm{supp}(r_0)$ is closed and satisfies $r_0(\mathrm{supp}(r_0)) = 1$. Hence
    \begin{equation}
        \operatorname*{ess\,sup}_{q \sim r_0} \lossfunc(q, \pi_\XX, \pi_\AA) \leq \sup_{q \in \mathrm{supp}(r_0)} \lossfunc(q, \pi_\XX, \pi_\AA).
    \end{equation}
    Conversely, let $q_0 \in \mathrm{supp}(r_0)$ and $\varepsilon > 0$. By \cref{lemma:loss_lsc}, $q \mapsto \lossfunc(q, \pi_\XX, \pi_\AA)$ is lower semicontinuous, so $\{q \in Q : \lossfunc(q, \pi_\XX, \pi_\AA) > \lossfunc(q_0, \pi_\XX, \pi_\AA) - \varepsilon\}$ is an open neighbourhood of $q_0$, and hence has positive $r_0$-measure by definition of the support. Thus
    \begin{equation}
        \operatorname*{ess\,sup}_{q \sim r_0} \lossfunc(q, \pi_\XX, \pi_\AA) \geq \lossfunc(q_0, \pi_\XX, \pi_\AA) - \varepsilon,
    \end{equation}
    and the reverse inequality follows as $q_0 \in \mathrm{supp}(r_0)$ and $\varepsilon > 0$ are arbitrary.
\end{proof}

\subsection{Performance Guarantees}
This subsection concerns the various performance guarantees (or lack thereof) discussed in the main paper. Both results hold whenever the expected losses are well-defined, e.g., under \cref{assump:bounded_loss}. As in \cref{subsect:theory}, they are stated for models of the form $p(\theta) q(\history \mid \theta, \pi_\XX)$, so that $q^\dagger$ may be interpreted as the true likelihood. However, neither proof uses this factorisation. For a general ambiguity set $Q$ as in \cref{subsect:min_min_max_game}, the same arguments show that \cref{prop:no_guarantee} holds as stated, and that \cref{prop:guarantee} holds in the form $\lossfunc(q^\dagger, \pi_\XX^\star, \pi_\AA^\star) \leq \lossfunc^\star$, where $q^\dagger \in Q$ is now the true joint law of $(\theta, \history)$.

We begin by proving that our min-min-max game provides performance guarantees when the true likelihood is in the ambiguity set.

\guarantee*
\begin{proof}
    Since $q^\dagger \in Q$,
    \begin{equation}
        \lossfunc(q^\dagger, \pi_\XX, \pi_\AA) \leq \sup_{q \in Q} \lossfunc(q, \pi_\XX, \pi_\AA) = {\lossfunc^\prime}(\pi_\XX, \pi_\AA).
    \end{equation}
    Since $\lossfunc^\star$ is the infimum of ${\lossfunc^\prime}$ over all policy pairs, $\lossfunc^\star \leq {\lossfunc^\prime}(\pi_\XX, \pi_\AA)$, with equality precisely when $(\pi_\XX, \pi_\AA)$ attains this infimum.
\end{proof}

Next, we show that the min-max-min game cannot provide performance guarantees when it is not equivalent to the min-min-max game.

\noguarantee*

\begin{proof}
First, recall that ${\sf J}^\star \leq \lossfunc^\star$ by the max-min inequality. Let $(\pi_\XX, \pi_\AA) \in \Pi_\XX \times \Pi_\AA$ be arbitrary. By the definition of $\lossfunc^\star$ as an infimum over policy pairs,
\begin{equation} \label{eqn:sup_lower_bound}
    \lossfunc^\star \leq {\lossfunc^\prime}(\pi_\XX, \pi_\AA) = \sup_{q \in Q} \lossfunc(q, \pi_\XX, \pi_\AA).
\end{equation}
If ${\sf J}^\star < \lossfunc^\star$, then ${\lossfunc^\prime}(\pi_\XX, \pi_\AA) > {\sf J}^\star$, so by definition of the supremum there exists $q \in Q$ with $\lossfunc(q, \pi_\XX, \pi_\AA) > {\sf J}^\star$.
\end{proof}

\subsection{Other Methods as Min-Max-Min Games}
\label{app:other_methods}

In this section, we discuss the interpretation of the Sibson-MI \citep{abdulsamad2026maximin} and GBOED \citep{barlas2025robust} as min--max--min games of the form \cref{eqn:worst_case_efl}. While the Sibson-MI was originally derived from a two-player game, this interpretation of GBOED is new.

Both methods score a single design $x$ and observation $y$ at a time. The Sibson MI is only phrased for $T=1$, but the Gibbs EIG performs myopic design optimisation for $T > 1$, i.e., using the Gibbs posterior as the prior in the next step. We thus focus here on the $T=1$ case as the $T>1$ case for myopic designs follows by appropriately conditioning on $h_t$. 

As in \cref{subsect:oop}, both take $\AA = \PP(\Theta)$ and the log loss relative to the prior, $\ell(a, \theta) = \log p(\theta) - \log a(\theta)$. For any $q(\theta, y \mid x)$, the Bayes-optimal action is then the posterior $q(\theta \mid y, x)$ by Gibbs' inequality, so that
\begin{equation} \label{eqn:log_loss_bayes_risk}
    \E_{q(y \mid x)}\left[ \inf_{a \in \AA} \E_{q(\theta \mid y, x)}\left[ \log \frac{p(\theta)}{a(\theta)} \right] \right] = - \E_{q(y \mid x)}\left[ \kl\left[ q(\theta \mid y, x) \mid\mid p(\theta) \right] \right].
\end{equation}

\subsubsection{Sibson's $\alpha$-Mutual Information}

\citet{abdulsamad2026maximin} propose a method for robust BED in the static ($T=1$) setting. In particular, they fix $\alpha \in (0, 1)$ and propose to select a stochastic design policy $\pi_\XX(x)$ by maximising \textit{Sibson's $\alpha$-mutual information} \citep{sibson1969information, esposito2022sibson}
\begin{equation}
    \sibsonmi(x) := \frac{\alpha}{\alpha - 1} \log \E_{p(y \mid x)} \left[ \left( \E_{p(\theta)}\left[ \left(\frac{p(y \mid \theta, x)}{p(y \mid x)}\right)^\alpha \right] \right)^{1/\alpha} \right]
\end{equation}
in expectation over $x \sim \pi_\XX$. As $\alpha \to 1$, $\sibsonmi(x)$ converges to the standard mutual information (i.e., the EIG). While \citet{abdulsamad2026maximin} also regularise the design policy to improve its empirical performance, we focus on the unregularised case to make the distinction with our approach more clear.

As shown by \citet{abdulsamad2026maximin}, Sibson's $\alpha$-mutual information arises from the min--max--min game in \cref{eqn:worst_case_efl} under a particular choice of ambiguity set. For a fixed $\rho > 0$, they let nature select a conditional joint law $q(\theta, y \mid x)$ from
\begin{equation}
    Q_\rho(\pi_\XX) := \bigg\{ q(\theta, y \mid x) : \E_{\pi_\XX(x)}\left[ \kl\left[ q(\theta, y \mid x) \mid\mid p(\theta, y \mid x) \right] \right] \leq \rho \bigg\},
\end{equation}
i.e., all conditional joint laws on $(\theta, y)$ whose average KL divergence to the nominal model $p(\theta, y \mid x) = p(\theta) p(y \mid \theta, x)$ under the policy $\pi_\XX$ is at most $\rho$. Since $\E_{q(y \mid x)}\left[ \kl\left[ q(\theta \mid y, x) \mid\mid p(\theta) \right] \right] = \kl\left[ q(\theta, y \mid x) \mid\mid p(\theta) q(y \mid x) \right]$, by \cref{eqn:log_loss_bayes_risk} the game in \cref{eqn:worst_case_efl} becomes
\begin{equation} \label{eqn:sibson_game}
    \pi_\XX^* = \argmax_{\pi_\XX \in \Pi_\XX} \inf_{q \in Q_\rho(\pi_\XX)} \E_{\pi_\XX(x)}\left[ \kl\left[ q(\theta, y \mid x) \mid\mid p(\theta) q(y \mid x) \right] \right].
\end{equation}
The inner problem is solved by Lagrangian duality. For a multiplier $\beta > 0$ and $\alpha = \beta / (1 + \beta) \in (0, 1)$, the penalised problem has the closed form \citep[Proposition~1]{abdulsamad2026maximin}
\begin{equation}
    \inf_{q(\theta, y \mid x)} \Big\{ \kl\left[ q(\theta, y \mid x) \mid\mid p(\theta) q(y \mid x) \right] + \beta \, \kl\left[ q(\theta, y \mid x) \mid\mid p(\theta, y \mid x) \right] \Big\} = \sibsonmi(x),
\end{equation}
where the infimum is attained by a joint law with the tempered posterior $q(\theta \mid y, x) \propto p(\theta) p(y \mid \theta, x)^\alpha$, and the inner infimum in \cref{eqn:sibson_game} is \citep[Lemma~1]{abdulsamad2026maximin}
\begin{equation}
    \inf_{q \in Q_\rho(\pi_\XX)} \E_{\pi_\XX(x)}\left[ \kl\left[ q(\theta, y \mid x) \mid\mid p(\theta) q(y \mid x) \right] \right] = \sup_{\beta > 0} \Big\{ \E_{\pi_\XX(x)}\left[ \eig^S_{\beta / (1 + \beta)}(x) \right] - \beta \rho \Big\}.
\end{equation}
The order $\alpha$ is thus determined by the radius $\rho$ through the optimal multiplier $\beta$.

This corresponds to a game where a designer selects a design policy, nature selects an adversarial conditional joint law, and a decision maker acts last, with full knowledge of both the design policy and nature's law. Note that the ambiguity set depends on the design policy, and that nature may perturb the marginal of $\theta$ as well as the likelihood, so the reference term $\log p(\theta)$ in the loss does not drop out. In~\cref{app:order_of_play}, we compare against the general form of this game in \cref{eqn:worst_case_efl}, with an arbitrary loss $\ell$ and ambiguity set $Q$.

\subsubsection{GBOED and Gibbs EIG}

\citet{barlas2025robust} propose a method called GBOED, in which designs are selected by sequentially optimising their proposed \textit{Gibbs EIG}. While they do not derive it in this fashion, their method is also defined in terms of a min--max--min game, as in the Sibson-MI.

They originally derive their method by considering an inferential loss $\varphi(\theta, y, x)$, fixing a weight $\eta > 0$, and defining the pseudo-joint $p_\varphi(\theta, y \mid x) := p(\theta) \exp(-\eta \varphi(\theta, y, x))$, with pseudo-marginal $p_\varphi(y \mid x) := \int p_\varphi(\theta, y \mid x) \d \theta$ and Gibbs posterior \citep{bissiri2016general}
\begin{equation}
    p_\varphi(\theta \mid y, x) := \frac{p(\theta) \exp(- \eta \varphi(y, \theta, x))}{p_\varphi(y \mid x)}.
\end{equation}
By analogy with the standard EIG, they define the Gibbs EIG of a design to be
\begin{equation}
    \gibbseig_\varphi(x) := \int p_\varphi(y \mid x) \kl\left[ p_\varphi(\theta \mid y,x) \mid\mid p(\theta) \right] \d y.
\end{equation}
When $\int \exp(-\eta \varphi(\theta, y, x)) \d y = 1$ for all $(\theta, x)$, this is the standard EIG under the surrogate likelihood $\exp(- \eta \varphi(\theta, y, x))$. Otherwise, $p_\varphi(y \mid x)$ is unnormalised, and any design dependence of the normalising constant leaks into the design criterion, as noted by \citet[Appendix~H]{abdulsamad2026maximin}. Designs are then selected as $\argmax_{x \in \XX} \gibbseig_\varphi(x)$, followed by updating to the Gibbs posterior after each observation.

We now show that the negative Gibbs EIG is the value of the min--max--min game in \cref{eqn:worst_case_efl}, where nature chooses an \textit{unnormalised} joint $q(\theta, y \mid x)$ which is constrained to match the pseudo-marginal $p_\varphi(y \mid x)$. In particular, the adversary in GBOED can never attack the marginal of the data. For a non-negative function $q(\theta, y \mid x)$, we write $q(y \mid x) := \int q(\theta, y \mid x) \d \theta$, $q(\theta \mid y, x) := q(\theta, y \mid x) / q(y \mid x)$, and $\E_{q(\theta, y \mid x)}\left[ f(\theta, y) \right] := \int f(\theta, y) q(\theta, y \mid x) \d \theta \d y$, and similarly for $\E_{q(y \mid x)}$. %

\begin{prop} \label{prop:gboed_game_formal}
    Fix $x \in \XX$ and $\eta > 0$, and suppose that $0 < p_\varphi(y \mid x) < \infty$ for all $y \in \YY$, and that $\E_{p_\varphi(\theta, y \mid x)}\left[ \left| \varphi(\theta, y,  x) \right| \right]$ and $\int p_\varphi(y \mid x) \left| \log p_\varphi(y \mid x) \right| \d y$ are finite. Let $Q_\varphi(x)$ be the set of non-negative functions $q(\theta, y \mid x)$ with $\int q(\theta, y \mid x) \d \theta = p_\varphi(y \mid x)$, $\E_{q(\theta, y \mid x)}\left[ \left| \varphi(\theta, y,  x) \right| \right] < \infty$, and
    $\E_{q(\theta, y \mid x)}\left[ \varphi(\theta, y,  x) \right] \leq \E_{p_\varphi(\theta, y \mid x)}\left[ \varphi(\theta, y, x) \right]$. Then,
    \begin{equation} \label{eqn:gboed_game_formal}
        -\gibbseig_\varphi(x) = \sup_{q \in Q_\varphi(x)} \E_{q(y \mid x)}\left[ \inf_{a \in \AA} \E_{q(\theta \mid y, x)}\left[ \log \frac{p(\theta)}{a(\theta)} \right] \right],
    \end{equation}
    and the supremum is attained by $q(\theta, y \mid x) = p_\varphi(\theta, y \mid x)$, uniquely up to null sets, with Bayes-optimal action $a(\theta) = p_\varphi(\theta \mid y, x)$.
\end{prop}

\begin{proof}
For any $y \in \YY$ and any density $r(\theta)$ with $\E_{r(\theta)}\left[ \left| \varphi(y, \theta, x) \right| \right] < \infty$, expanding the definition of the Gibbs posterior gives
\begin{equation} \label{eq:gibbs-identity}
    \kl\left[ r(\theta) \mid\mid p(\theta) \right] = \kl\left[ r(\theta) \mid\mid p_\varphi(\theta \mid y, x) \right] - \eta \E_{r(\theta)}\left[ \varphi(y, \theta, x) \right] - \log p_\varphi(y \mid x).
\end{equation}
Applying \cref{eq:gibbs-identity} with $r(\theta) = p_\varphi(\theta \mid y, x)$ and integrating against $p_\varphi(y \mid x)$ gives
\begin{equation} \label{eqn:gibbs_eig_expanded}
    \gibbseig_\varphi(x) = - \eta \E_{p_\varphi(\theta, y \mid x)}\left[ \varphi(\theta, y,  x) \right] - \int p_\varphi(y \mid x) \log p_\varphi(y \mid x) \d y,
\end{equation}
which is finite by assumption.

Now let $q \in Q_\varphi(x)$, so that $q(y \mid x) = p_\varphi(y \mid x)$. As $\varphi$ is integrable under $q$, we have $\E_{q(\theta \mid y, x)}\left[ \left| \varphi(\theta, y, x) \right| \right] < \infty$ for almost every $y$. Applying \cref{eq:gibbs-identity} with $r(\theta) = q(\theta \mid y, x)$ and integrating against $p_\varphi(y \mid x)$,
\begin{align}
    \E_{q(y \mid x)}\left[ \kl\left[ q(\theta \mid y, x) \mid\mid p(\theta) \right] \right]
    &= \E_{q(y \mid x)}\left[ \kl\left[ q(\theta \mid y, x) \mid\mid p_\varphi(\theta \mid y, x) \right] \right] - \eta \E_{q(\theta, y \mid x)}\left[ \varphi(\theta, y, x) \right] \notag \\
    &\qquad - \int p_\varphi(y \mid x) \log p_\varphi(y \mid x) \d y \notag \\
    &\geq \E_{q(y \mid x)}\left[ \kl\left[ q(\theta \mid y, x) \mid\mid p_\varphi(\theta \mid y, x) \right] \right] + \gibbseig_\varphi(x) \label{eqn:gboed_lower_bound} \\
    &\geq \gibbseig_\varphi(x), \notag
\end{align}
where the first inequality uses $\E_{q(\theta, y \mid x)}\left[ \varphi(\theta, y, x) \right] \leq \E_{p_\varphi(\theta, y, x \mid x)}\left[ \varphi(y, \theta, x) \right]$ and \cref{eqn:gibbs_eig_expanded}. By \cref{eqn:log_loss_bayes_risk}, the objective in \cref{eqn:gboed_game_formal} is therefore at most $-\gibbseig_\varphi(x)$ for every $q \in Q_\varphi(x)$. Since $p_\varphi \in Q_\varphi(x)$ attains this value, \cref{eqn:gboed_game_formal} holds. By \cref{eqn:gboed_lower_bound}, any $q \in Q_\varphi(x)$ attaining the supremum satisfies $\kl\left[ q(\theta \mid y, x) \mid\mid p_\varphi(\theta \mid y, x) \right] = 0$ for almost every $y$, and hence $q = p_\varphi$ almost everywhere.
\end{proof}

GBOED therefore selects a single design by solving \cref{eqn:worst_case_efl} with $T = 1$ and $Q = Q_\varphi(x)$. For $T > 1$, however, GBOED does not solve a single game of this form. Instead, the Gibbs EIG is applied greedily: after observing $h_{t-1}$, the prior $p(\theta)$ is replaced by the Gibbs posterior $p_\varphi(\theta \mid h_{t-1}) \propto p(\theta) \exp\big(-\eta \sum_{s=1}^{t-1} \varphi(\theta, y_s, x_s)\big)$, and the next design $x_t$ is selected to maximise the resulting Gibbs EIG. Applying \cref{prop:gboed_game_formal} with $p_\varphi(\theta \mid h_{t-1})$ in place of $p(\theta)$ shows that each step is a separate one-step min--max--min game, whose worst-case model is the Gibbs pseudo-joint $p_\varphi(\theta \mid h_{t-1}) \exp(-\eta \varphi(\theta, y_t, x_t))$, and whose Bayes-optimal action is the updated Gibbs posterior $p_\varphi(\theta \mid h_t)$. In other words, the Gibbs update is the decision maker's best response to nature's model at step $t$, and it becomes the reference for the game at step $t + 1$.

This sequence of games differs from a single game over $T$ steps, as studied in \cref{subsect:theory} and \cref{app:order_of_play}, in three ways. First, nature selects a new model at every step, from an ambiguity set that depends on the history $h_{t-1}$ through the Gibbs posterior, rather than committing to a single model which generates the entire history. Second, each of these models is a joint over $(\theta, y_t)$ whose marginal over $\theta$ is not required to agree with the current belief $p_\varphi(\theta \mid h_{t-1})$, so nature is not restricted to selecting a likelihood. Third, the decision maker acts at every step, under a loss $\log p_\varphi(\theta \mid h_{t-1}) - \log a(\theta)$ that changes with the history, and each design $x_t$ is selected myopically for its own game. Sequential GBOED is therefore not an instance of the $T$-step game analysed in \cref{app:order_of_play}. Within each step, however, the order of play is that of \cref{eqn:worst_case_efl}: nature moves before the decision maker.

\subsection{On the Order of Play}
\label{app:order_of_play}

This section contains the formal statement and proof of \cref{theorem:eur_versions_main}, given in \cref{theorem:eur_versions}, as well as the decomposition in \cref{eqn:minminmax_gen_mi} and \cref{eqn:minmaxmin_gen_mi}, and conditions under which the two games coincide. Throughout, $Q$ is an arbitrary set of models as in \cref{subsect:min_min_max_game}. In particular, we do not require that nature selects only the likelihood, which is the special case $q(\theta, \history \mid \pi_\XX) = p(\theta) q(\history \mid \theta, \pi_\XX)$ considered in \cref{subsect:theory}. All results are stated for a fixed design policy $\pi_\XX$, and so remain valid if $Q$ depends on $\pi_\XX$. For readability, we write all joint laws in terms of their densities, so that e.g. $\mu_r(\theta, \history \mid \pi_\XX) = \int r(q) q(\theta, \history \mid \pi_\XX) \d q$. Under \cref{assump:bounded_loss}, all exchanges of integrals below are justified by Tonelli's theorem. All conditional densities exist as regular conditional distributions, since $\Theta$ and $\mathcal{H}$ are standard Borel, and so is ${Q}$ under \cref{assump:compact_ambiguity}, as every compact metrizable space is Polish.

We first recall the minimax theorem of \citet{fan1953minimax}, which gives conditions under which we may swap the order of minima and maxima. This requires us to relax the notions of convexity and concavity to allow for arbitrary sets.
\begin{definition}[Fan Convexity \citep{fan1953minimax}]
Let $X, Y$ be arbitrary sets and suppose $f: X \times Y \to \R$ is a real-valued function. We say that $f$ is Fan concave in $x$ if for any $x_1, x_2 \in X$ and $\lambda \in [0, 1]$ there exists $x_0 \in X$ such that $f(x_0, y) \geq \lambda f(x_1, y) + (1 - \lambda) f(x_2, y)$ for all $y \in Y$. Similarly, we say that $f$ is Fan convex in $y$ if for any $y_1, y_2 \in Y$ and $\lambda \in [0, 1]$ there exists $y_0 \in Y$ with $f(x, y_0) \leq \lambda f(x, y_1) + (1 - \lambda)f(x, y _2)$ for all $x \in X$.
\end{definition}

\begin{theorem}[Fan's Minimax Theorem \citep{fan1953minimax}] \label{theorem:fan_minimax}
    Let $X$ be a compact Hausdorff space and $Y$ an arbitrary set. Let $f: X \times Y \to \R$ be a real-valued function which is Fan concave in $x$ and Fan convex in $y$, and such that $f(\cdot, y)$ is upper semicontinuous for each $y \in Y$. Then, $\max_{x \in X} \inf_{y \in Y} f(x, y) = \inf_{y \in Y} \max_{x \in X} f(x, y)$.
\end{theorem}
This result follows immediately from applying the original result of \citet{fan1953minimax} to $-f$. Note that $f$ is Fan concave in $x$ if $X$ is a convex set and $f(\cdot, y)$ is concave for each $y \in Y$, and similarly that $f$ is Fan convex in $y$ if $Y$ is a convex set and $f(x, \cdot)$ is convex for each $x \in X$.

Next, recall the generalised entropy ${\sf H}_\ell$ of \cref{eqn:gen_entropy} \citep{degroot1962uncertainty, dawid2007geometry}. %
As the loss may depend on the model, we extend it to beliefs over both the model and the parameter, defining for $\nu \in \PP(Q \times \Theta)$ the functional 
\begin{equation}\label{eq:gen-entropy-joint}
  \mathsf{H}_\ell[\nu]
  := \inf_{a \in \mathcal{A}} \mathbb{E}_{\nu(q, \theta)}\big[\ell(a, \theta, q)\big].
\end{equation}

Under \Cref{assump:bounded_loss}, it takes values in $[\inf \ell, \infty]$. If $\ell$ does not depend on $q$, then $\mathsf{H}_\ell[\nu]$ is the standard generalised entropy evaluated at the $\theta$-marginal of $\nu$. If instead the model is known,
i.e., $\nu = \delta_q \otimes \nu'$ for some $q \in {Q}$ and $\nu' \in \mathcal{P}(\Theta)$, then
$\mathsf{H}_\ell[\nu] = \inf_{a \in \mathcal{A}} \mathbb{E}_{\nu'(\theta)}[\ell(a, \theta, q)]$.

\begin{lemma}\label{lemma:entropy_concave}
  Under \Cref{assump:bounded_loss}, the generalised entropy $\nu \mapsto \mathsf{H}_\ell[\nu]$
  is concave on $\mathcal{P}({Q} \times \Theta)$.
\end{lemma}

\begin{proof}
  For every $a \in \mathcal{A}$, the map
  $\nu \mapsto \mathbb{E}_{\nu(q, \theta)}[\ell(a, \theta, q)]$ is linear.
  Hence $\mathsf{H}_\ell$ is concave, as a pointwise infimum of linear
  functionals.
\end{proof}

We now show that the action policy and a randomised adversary may exchange their order of play. As the loss may be unbounded above, $\lossfunc$ may be infinite and need not be continuous in the adversary. We therefore first restrict to policies whose actions lie in one of the sets $\AA_n$ of \cref{assump:envelope}. For $n \in \mathbb{N}$, let $\Pi_\AA^n$ be the set of all $\pi_\AA \in \Pi_\AA$ such that $\pi_\AA(\AA_n \mid \history) = 1$ for every $\history$.

\begin{lemma} \label{lemma:narrow_continuity}
    Under \cref{assump:bounded_loss}, \cref{assump:convex_policy}, 
    \cref{assump:compact_ambiguity},
    \cref{assump:conts_tv}, \cref{assump:loss_conts_q} and \cref{assump:envelope}, for every $\pi_\XX \in \Pi_\XX$:
    \begin{enumerate}
        \item For every $n \in \mathbb{N}$ and $\pi_\AA \in \Pi_\AA^n$, the map $q \mapsto \lossfunc(q, \pi_\XX, \pi_\AA)$ is continuous and bounded on $Q$. Hence $r \mapsto \lossfunc(r, \pi_\XX, \pi_\AA)$ is real-valued and narrowly continuous on $\PP(Q)$.
        \item For every $r \in \PP(Q)$,
        \begin{equation} \label{eqn:truncation}
            \inf_{\pi_\AA \in \Pi_\AA} \lossfunc(r, \pi_\XX, \pi_\AA) = \inf_{\pi_\AA \in \bigcup_n \Pi_\AA^n} \lossfunc(r, \pi_\XX, \pi_\AA).
        \end{equation}
        \item The map $q \mapsto \inf_{\pi_\AA \in \Pi_\AA} \lossfunc(q, \pi_\XX, \pi_\AA)$ is upper semicontinuous and bounded on $Q$.
    \end{enumerate}
\end{lemma}
\begin{proof}
  Let $c \ge 0$ be such that $\ell \ge -c$. For $n \in \mathbb{N}$ and
  $t \ge 0$, write
  \[
    \tau_n(t) := \sup_{q \in {Q}}
      \mathbb{E}_{q(\theta \mid \pi_{\mathcal{X}})}
      \big[g_n(\theta)\,\mathbf{1}\{g_n(\theta) > t\}\big],
  \]
  so that $\tau_n(t) \to 0$ as $t \to \infty$ by \Cref{assump:envelope}.

  \emph{Part (i).} Let $\pi_{\mathcal{A}} \in \Pi^n_{\mathcal{A}}$ and,
  for $q \in {Q}$, let $f_q$ be as in the proof of
  \Cref{lemma:loss_lsc}. Since $\pi_{\mathcal{A}}(\mathcal{A}_n \mid h_T) = 1$,
  \Cref{assump:bounded_loss,assump:envelope} give $-c \le f_q(\theta, h_T) \le g_n(\theta)$ for
  all $q$, $\theta$ and $h_T$, and
  $\lossfunc(q, \pi_{\mathcal{X}}, \pi_{\mathcal{A}})
   = \mathbb{E}_{q(\theta, h_T \mid \pi_{\mathcal{X}})}[f_q(\theta, h_T)]$.
  In particular, $\lossfunc(q, \pi_{\mathcal{X}}, \pi_{\mathcal{A}})$ lies in
  $[-c, t + \tau_n(t)]$ for every $q \in {Q}$ and $t \ge 0$, so
  $q \mapsto \lossfunc(q, \pi_{\mathcal{X}}, \pi_{\mathcal{A}})$ is bounded.

  As ${Q}$ is metrizable by \Cref{assump:compact_ambiguity}, it suffices to prove
  sequential continuity. Let $q_k \to q$ in ${Q}$, and define   $\mathbb{E}_k$, $\mathbb{E}$ and $\delta_k \to 0$ as in the proof of    \Cref{lemma:loss_lsc}. Then
  \begin{equation}\label{eq:split}
    \big|\lossfunc(q_k, \pi_{\mathcal{X}}, \pi_{\mathcal{A}})
         - \lossfunc(q, \pi_{\mathcal{X}}, \pi_{\mathcal{A}})\big|
    \le \big|\mathbb{E}_k[f_q] - \mathbb{E}[f_q]\big|
      + \mathbb{E}_k\big[|f_{q_k} - f_q|\big].
  \end{equation}

  For the first term of \Cref{eq:split}, fix $m \in \mathbb{N}$. Since
  $0 \le f_q - \min(f_q, m) \le g_n \mathbf{1}\{g_n > m\}$, the
  expectations of $f_q$ and $\min(f_q, m)$ differ by at most $\tau_n(m)$
  under every model in ${Q}$. As $\min(f_q, m)$ takes values in
  $[-c, m]$, it follows that
  \[
    \big|\mathbb{E}_k[f_q] - \mathbb{E}[f_q]\big|
    \le 2\tau_n(m) + (m + c)\,\delta_k.
  \]

  For the second term, let $\Delta_k := |f_{q_k} - f_q|$. For fixed   $(\theta, h_T)$, \Cref{assump:loss_conts_q} gives   $\ell(a, \theta, q_k) \to \ell(a, \theta, q)$ for every $a$, and
  $-c \le \ell(a, \theta, q_k) \le g_n(\theta)$ for
  $\pi_{\mathcal{A}}(\cdot \mid h_T)$-almost every $a$, so that
  $\Delta_k(\theta, h_T) \to 0$ by dominated convergence. Moreover,
  $0 \le \Delta_k \le g_n + c$, and hence
  $\Delta_k \le \min(\Delta_k, m) + (g_n + c)\,\mathbf{1}\{g_n + c > m\}$
  for every $m$. As $\min(\Delta_k, m)$ takes values in $[0, m]$,
  \[
    \mathbb{E}_k[\Delta_k]
    \le \mathbb{E}[\min(\Delta_k, m)] + m\,\delta_k
      + \sup_{q' \in {Q}}
        \mathbb{E}_{q'(\theta \mid \pi_{\mathcal{X}})}
        \big[(g_n(\theta) + c)\,\mathbf{1}\{g_n(\theta) > m - c\}\big].
  \]
  The first term vanishes as $k \to \infty$ by bounded convergence. For
  $m > c$, the last term is at most
  $\big(1 + c/(m - c)\big)\,\tau_n(m - c)$ by Markov's inequality.

  Letting $k \to \infty$ and then $m \to \infty$ shows that both terms of
  \Cref{eq:split} vanish. Thus
  $q \mapsto L(q, \pi_{\mathcal{X}}, \pi_{\mathcal{A}})$ is continuous
  and bounded on ${Q}$. Since
  $\lossfunc(r, \pi_{\mathcal{X}}, \pi_{\mathcal{A}})
   = \mathbb{E}_{q \sim r}[\lossfunc(q, \pi_{\mathcal{X}}, \pi_{\mathcal{A}})]$,
  the second claim holds by the definition of the narrow topology.

  When $\ell$ does not depend on $q$, the second term of \Cref{eq:split}   vanishes. The first-term bound then shows   $q \mapsto \lossfunc(q, \pi_{\mathcal{X}}, \pi_{\mathcal{A}})$ is a uniform
  limit of the continuous maps   $q \mapsto \mathbb{E}_{q(\theta, h_T \mid \pi_{\mathcal{X}})}[\min(f, m)]$,   so in that case \Cref{assump:compact_ambiguity,assump:loss_conts_q} are not needed.
  
    \emph{Part (ii).} As $\bigcup_n \Pi^n_\AA \subseteq \Pi_\AA$, it suffices to
    show that the right-hand side of \Cref{eqn:truncation} is at most the left-hand
    side. Let $\pi_\AA \in \Pi_\AA$ with $\lossfunc(r, \pi_\XX, \pi_\AA) < \infty$,
    fix $a_0 \in \mathcal{A}_1$, and for $n \in \mathbb{N}$ consider the policy
    which follows $\pi_\AA$, but replaces any action outside of $\mathcal{A}_n$
    with $a_0$,
    \begin{equation}\label{eq:truncpolicy}
      \pi^n_\AA(B \mid h_T)
      := \pi_\AA(B \cap \mathcal{A}_n \mid h_T)
       + \pi_\AA(\mathcal{A} \setminus \mathcal{A}_n \mid h_T)\,\delta_{a_0}(B).
    \end{equation}
    Then $\pi^n_\AA \in \Pi^n_\AA$ by \Cref{assump:convex_policy}, and
    \[
      \lossfunc(r, \pi_\XX, \pi^n_\AA)
      = \mathbb{E}_{\mu_r(q, \theta, h_T \mid \pi_\XX)\,\pi_\AA(a \mid h_T)}
        \big[\ell(a, \theta, q)\,\mathbf{1}\{a \in \mathcal{A}_n\}
             + \ell(a_0, \theta, q)\,\mathbf{1}\{a \notin \mathcal{A}_n\}\big].
    \]
    As $\bigcup_n \mathcal{A}_n = \mathcal{A}$, the integrand converges pointwise
    to $\ell(a, \theta, q)$ as $n \to \infty$. Since
    $-c \le \ell(a_0, \theta, q) \le g_1(\theta)$ for every $q$, the integrand is
    dominated by $|\ell(a, \theta, q)| + g_1(\theta) + c$. This is integrable,
    since $\lossfunc(r, \pi_\XX, \pi_\AA) < \infty$ and $\ell \ge -c$, and since
    $\sup_{q \in {Q}} \mathbb{E}_{q(\theta \mid \pi_\XX)}[g_1(\theta)] < \infty$
    by \Cref{assump:envelope}. By dominated convergence,
    $\lossfunc(r, \pi_\XX, \pi^n_\AA) \to \lossfunc(r, \pi_\XX, \pi_\AA)$, which
    proves the claim.

    \textit{Part (iii).} By part (ii) with $r = \delta_q$, this map is the pointwise infimum over $\pi_\AA \in \bigcup_n \Pi_\AA^n$ of the maps $q \mapsto \lossfunc(q, \pi_\XX, \pi_\AA)$, which are continuous by part (i). It is therefore upper semicontinuous. It is bounded below by $-c$, and bounded above by $\sup_{q \in Q} \lossfunc(q, \pi_\XX, \delta_{a_0})$ for any fixed $a_0 \in \AA_1$, which is finite by part (i) as the constant policy $\delta_{a_0}$ lies in $\Pi_\AA^1$.
\end{proof}

\begin{prop} \label{prop:minimax_change}
    Under \cref{assump:bounded_loss}, \cref{assump:convex_policy}, \cref{assump:compact_ambiguity}, \cref{assump:conts_tv}, \cref{assump:loss_conts_q}, and \cref{assump:envelope}, for every $\pi_\XX \in \Pi_\XX$,
    \begin{equation}
    \inf_{\pi_\AA \in \Pi_\AA} \sup_{r \in \PP(Q)} \lossfunc(r, \pi_\XX, \pi_\AA) = \max_{r \in \PP(Q)} \inf_{\pi_\AA \in \Pi_\AA} \lossfunc(r,\pi_\XX, \pi_\AA),
    \end{equation}
    where both sides are finite. In particular, the adversary attains its supremum on the right-hand side.
\end{prop}
\begin{proof}
    We apply \cref{theorem:fan_minimax} to the function $(r, \pi_\AA) \mapsto \lossfunc(r, \pi_\XX, \pi_\AA)$ on $\PP(Q) \times \bigcup_n \Pi_\AA^n$, which is real-valued by \cref{lemma:narrow_continuity}. Since $Q$ is compact and metrizable, Prokhorov's theorem yields that $\PP(Q)$ is compact and metrizable in the narrow topology, and in particular Hausdorff. By \cref{lemma:narrow_continuity}, $r \mapsto \lossfunc(r, \pi_\XX, \pi_\AA)$ is narrowly continuous for every $\pi_\AA \in \bigcup_n \Pi_\AA^n$. By \cref{eqn:loss_functional_randomised}, $\lossfunc(r, \pi_\XX, \pi_\AA)$ is an integral against $r$ and against $\pi_\AA$, so that for all $\lambda \in [0, 1]$,
    \begin{align}
        \lossfunc(\lambda r + (1 - \lambda) r', \pi_\XX, \pi_\AA) &= \lambda \lossfunc(r, \pi_\XX, \pi_\AA) + (1 - \lambda) \lossfunc(r', \pi_\XX, \pi_\AA), \\
        \lossfunc(r, \pi_\XX, \lambda \pi_\AA + (1 - \lambda) \pi_\AA') &= \lambda \lossfunc(r, \pi_\XX, \pi_\AA) + (1 - \lambda) \lossfunc(r, \pi_\XX, \pi_\AA').
    \end{align}
    Since $\PP(Q)$ is convex, the first identity shows that this function is Fan concave in $r$. Since the sets $\Pi_\AA^n$ are convex and increasing in $n$, their union is convex, so the second identity shows that this function is Fan convex in $\pi_\AA$. Hence, by \cref{theorem:fan_minimax},
    \begin{equation} \label{eqn:fan_applied}
        \max_{r \in \PP(Q)} \inf_{\pi_\AA \in \bigcup_n \Pi_\AA^n} \lossfunc(r, \pi_\XX, \pi_\AA) = \inf_{\pi_\AA \in \bigcup_n \Pi_\AA^n} \max_{r \in \PP(Q)} \lossfunc(r, \pi_\XX, \pi_\AA),
    \end{equation}
    and both sides are finite, as $\lossfunc$ is bounded below. By \cref{eqn:truncation}, the left-hand side of \cref{eqn:fan_applied} is $\max_{r \in \PP(Q)} \inf_{\pi_\AA \in \Pi_\AA} \lossfunc(r, \pi_\XX, \pi_\AA)$. As $\bigcup_n \Pi_\AA^n \subseteq \Pi_\AA$, the right-hand side of \cref{eqn:fan_applied} is at least $\inf_{\pi_\AA \in \Pi_\AA} \sup_{r \in \PP(Q)} \lossfunc(r, \pi_\XX, \pi_\AA)$, which by the max--min inequality is in turn at least $\sup_{r \in \PP(Q)} \inf_{\pi_\AA \in \Pi_\AA} \lossfunc(r, \pi_\XX, \pi_\AA)$. All of these quantities are therefore equal.
\end{proof}

\paragraph{Lifting Bayes-optimal actions.} Next, we make precise the lifting of pointwise Bayes-optimal actions to action policies in \cref{eqn:lifting}, which we state for a randomised adversary.

\begin{lemma} \label{lemma:lifting}
    Under \cref{assump:bounded_loss}, \cref{assump:convex_policy}, and \cref{assump:compact_ambiguity}, for every $\pi_\XX \in \Pi_\XX$ and $r \in \PP(Q)$,
    \begin{equation} \label{eqn:lifting_formal}
        \inf_{\pi_\AA \in \Pi_\AA} \lossfunc(r, \pi_\XX, \pi_\AA) = \E_{\mu_r(\history \mid \pi_\XX)}\Big[ {\sf H}_\ell\big[ \mu_r(q, \theta \mid \history, \pi_\XX) \big] \Big].
    \end{equation}
    In particular, taking $r = \delta_q$, for which
  $\mu_{\delta_q}(\cdot \mid h_T, \pi_\XX) = \delta_q \otimes q(\theta \mid h_T, \pi_\XX)$
  and \Cref{assump:compact_ambiguity} is not needed, gives \Cref{eqn:lifting} for every $q \in {Q}$.
\end{lemma}

\begin{proof}
  Let $\pi_\AA \in \Pi_\AA$. By \Cref{eqn:loss_functional_randomised},
  \begin{align}
    \lossfunc(r, \pi_\XX, \pi_\AA)
    &= \int r(q)\, q(\theta, h_T \mid \pi_\XX)\, \pi_\AA(a \mid h_T)\,
       \ell(a, \theta, q)\, \mathrm{d}q\, \mathrm{d}\theta\, \mathrm{d}h_T\, \mathrm{d}a
       \nonumber \\
    &= \int \mu_r(h_T \mid \pi_\XX)
       \bigg[\int \pi_\AA(a \mid h_T)
       \bigg[\int \mu_r(q, \theta \mid h_T, \pi_\XX)\, \ell(a, \theta, q)\,
       \mathrm{d}q\, \mathrm{d}\theta\bigg] \mathrm{d}a\bigg] \mathrm{d}h_T,
       \label{eq:lifting-factor}
  \end{align}
  where the second line uses the factorisation
  $\mu_r(q, \theta, h_T \mid \pi_\XX)
   = \mu_r(h_T \mid \pi_\XX)\, \mu_r(q, \theta \mid h_T, \pi_\XX)$.
  The innermost integral in \Cref{eq:lifting-factor} is the posterior
  expected loss
  $\mathbb{E}_{\mu_r(q, \theta \mid h_T, \pi_\XX)}[\ell(a, \theta, q)]$ of the
  action $a$, whose infimum over $a \in \mathcal{A}$ is
  $\mathsf{H}_\ell[\mu_r(q, \theta \mid h_T, \pi_\XX)]$ by
  \Cref{eq:gen-entropy-joint}. For each $h_T$, \Cref{lemma:randomising_is_null} with
  $X = \mathcal{A}$ and $B = \mathcal{P}(\mathcal{A})$ shows that
  \begin{equation}\label{eq:lifting-lower}
    \int \pi_\AA(a \mid h_T)\,
      \mathbb{E}_{\mu_r(q, \theta \mid h_T, \pi_\XX)}[\ell(a, \theta, q)]\, \mathrm{d}a
    \ge \mathsf{H}_\ell\big[\mu_r(q, \theta \mid h_T, \pi_\XX)\big].
  \end{equation}
  Substituting this into \Cref{eq:lifting-factor} shows that the left-hand
  side of \Cref{eqn:lifting_formal} is at least the right-hand side.

  Conversely, let $\varepsilon > 0$. By a measurable selection theorem
  \citep[Proposition~7.50]{bertsekas1978stochastic}, there exists a
  measurable map $a_\varepsilon : \mathcal{H} \to \mathcal{A}$ such that, for
  $\mu_r(h_T \mid \pi_\XX)$-almost every $h_T$,
  \begin{equation}\label{eq:lifting-select}
    \mathbb{E}_{\mu_r(q, \theta \mid h_T, \pi_\XX)}
      \big[\ell(a_\varepsilon(h_T), \theta, q)\big]
    \le \mathsf{H}_\ell\big[\mu_r(q, \theta \mid h_T, \pi_\XX)\big] + \varepsilon.
  \end{equation}
  By \Cref{assump:convex_policy}, the deterministic policy  $\pi_\AA(a \mid h_T) = \delta_{a_\varepsilon(h_T)}(a)$ lies in $\Pi_\AA$, and   by \Cref{eq:lifting-factor} its expected loss is at most the right-hand side   of \Cref{eqn:lifting_formal} plus $\varepsilon$. As $\varepsilon > 0$ is arbitrary,
  the claim follows.
\end{proof}

We can now state and prove the formal version of \cref{theorem:eur_versions_main}.

\begin{theorem} \label{theorem:eur_versions}
Under \cref{assump:bounded_loss}, \cref{assump:convex_policy}, \cref{assump:compact_ambiguity}, \cref{assump:conts_tv}, \cref{assump:loss_conts_q}, and \cref{assump:envelope}, for every $\pi_\XX \in \Pi_\XX$,
\begin{align}
    \inf_{\pi_\AA \in \Pi_\AA} \; \sup_{q \in Q} \; \lossfunc(q, \pi_\XX, \pi_\AA) &= \sup_{r \in \PP(Q)} \E_{\mu_r(\history \mid \pi_\XX)}\Big[ {\sf H}_\ell\big[ \mu_r(q, \theta \mid \history, \pi_\XX) \big] \Big], \label{eqn:minminmax_entropy_formal} \\
    \sup_{q \in Q} \; \inf_{\pi_\AA \in \Pi_\AA} \; \lossfunc(q, \pi_\XX, \pi_\AA) &= \sup_{r \in \PP(Q)} \E_{\mu_r(q, \history \mid \pi_\XX)}\Big[ {\sf H}_\ell\big[\delta_q \otimes \mu_r(\theta \mid \history, q, \pi_\XX) \big] \Big], \label{eqn:minmaxmin_entropy_formal}
\end{align}
where all four quantities are finite, and the supremum over $r \in \PP(Q)$ in \cref{eqn:minminmax_entropy_formal} is attained.
\end{theorem}
\begin{proof}
    For \cref{eqn:minminmax_entropy_formal}, we have
    \begin{align}
        \inf_{\pi_\AA \in \Pi_\AA} \sup_{q \in Q} \lossfunc(q, \pi_\XX, \pi_\AA) &= \inf_{\pi_\AA \in \Pi_\AA} \sup_{r \in \PP(Q)} \lossfunc(r, \pi_\XX, \pi_\AA) \\
        &= \max_{r \in \PP(Q)} \inf_{\pi_\AA \in \Pi_\AA} \lossfunc(r, \pi_\XX, \pi_\AA) \\
        &= \max_{r \in \PP(Q)} \E_{\mu_r(\history \mid \pi_\XX)}\Big[ {\sf H}_\ell\big[ \mu_r(q, \theta \mid \history, \pi_\XX) \big] \Big],
    \end{align}
    by \cref{prop:max_lifting}, \cref{prop:minimax_change} and \cref{lemma:lifting} respectively.

    For \Cref{eqn:minmaxmin_entropy_formal}, conditioning
$\mu_r(q, \theta, h_T \mid \pi_\XX) = r(q)\,q(\theta, h_T \mid \pi_\XX)$ on $q$
shows that
\begin{equation}\label{eq:cond-on-q}
  \mu_r(q, h_T \mid \pi_\XX) = r(q)\,q(h_T \mid \pi_\XX),
\end{equation}
and that the conditional law of $(q, \theta)$ given $(h_T, q)$ is
$\delta_q \otimes q(\theta \mid h_T, \pi_\XX)$. Hence, for every
$r \in \mathcal{P}({Q})$,
\begin{align} \label{eqn:known_q_risk}
  \mathbb{E}_{\mu_r(q, h_T \mid \pi_\XX)}
    \Big[\mathsf{H}_\ell\big[\delta_q \otimes q(\theta \mid h_T, \pi_\XX)\big]\Big]
  &= \mathbb{E}_{q \sim r}\Big[\mathbb{E}_{q(h_T \mid \pi_\XX)}
    \Big[\mathsf{H}_\ell\big[\delta_q \otimes q(\theta \mid h_T, \pi_\XX)\big]\Big]\Big]
    \nonumber \\
  &= \mathbb{E}_{q \sim r}\Big[\inf_{\pi_\AA \in \Pi_\AA}
     \lossfunc(q, \pi_\XX, \pi_\AA)\Big].
\end{align}

    By \cref{lemma:narrow_continuity}, $q \mapsto \inf_{\pi_\AA \in \Pi_\AA} \lossfunc(q, \pi_\XX, \pi_\AA)$ is measurable and bounded, so that \cref{lemma:randomising_is_null} with $X = {Q}$ and $B = \mathcal{P}({Q})$ gives
    \begin{equation}
        \sup_{r \in \PP(Q)} \E_{q \sim r}\Big[ \inf_{\pi_\AA \in \Pi_\AA} \lossfunc(q, \pi_\XX, \pi_\AA) \Big] = \sup_{q \in Q} \inf_{\pi_\AA \in \Pi_\AA} \lossfunc(q, \pi_\XX, \pi_\AA).
    \end{equation}
    Combining this with \cref{eqn:known_q_risk} gives \cref{eqn:minmaxmin_entropy_formal}. Finally, the left-hand side of \cref{eqn:minminmax_entropy_formal} is finite by \cref{prop:minimax_change}, and the left-hand side of \cref{eqn:minmaxmin_entropy_formal} is finite by \cref{lemma:narrow_continuity}.
\end{proof}

The proof shows exactly where the two games differ. By \cref{eqn:known_q_risk}, letting the decision maker act after nature is equivalent to letting nature draw $q \sim r$, and then telling the decision maker which $q$ was drawn, so that they may use a different action policy for each $q$. When the decision maker acts first, nature again draws $q \sim r$, but a single action policy must now perform well on average over $q$, which it can only learn about through the data. The gap between the two is the value of knowing $q$, which we now make precise. For $r \in \PP(Q)$ and $\pi_\XX \in \Pi_\XX$, we define
\begin{equation} \label{eqn:value_of_q}
    {\sf I}_\ell^r(\pi_\XX) := \E_{\mu_r(\history \mid \pi_\XX)}\Big[ {\sf H}_\ell\big[ \mu_r(q, \theta \mid \history, \pi_\XX) \big] \Big]
    - \E_{\mu_r(q, \history \mid \pi_\XX)}\Big[ {\sf H}_\ell\big[ \delta_q \otimes \mu_r(\theta \mid \history, q, \pi_\XX) \big] \Big],
\end{equation}
the generalised conditional mutual information between $(q, \theta)$ and $q$ given $\history$ \citep{degroot1962uncertainty}. When $\ell$ does not depend on $q$, this is the generalised conditional mutual information between $\theta$ and $q$ given $h_T$. 

\begin{corollary} \label{cor:value_of_q}
    Under \cref{assump:bounded_loss}, \cref{assump:convex_policy}, \cref{assump:compact_ambiguity}, \cref{assump:conts_tv}, \cref{assump:loss_conts_q}, and \cref{assump:envelope}, for every $\pi_\XX \in \Pi_\XX$ and $r \in \PP(Q)$,
    \begin{equation} \label{eqn:value_of_q_risks}
        {\sf I}_\ell^r(\pi_\XX) = \inf_{\pi_\AA \in \Pi_\AA} \E_{q \sim r}\Big[ \lossfunc(q, \pi_\XX, \pi_\AA) \Big] - \E_{q \sim r}\Big[ \inf_{\pi_\AA \in \Pi_\AA} \lossfunc(q, \pi_\XX, \pi_\AA) \Big] \in [0, \infty),
    \end{equation}
    and
    \begin{align}
        \inf_{\pi_\AA \in \Pi_\AA} \sup_{q \in Q} \lossfunc(q, \pi_\XX, \pi_\AA) &= \sup_{r \in \PP(Q)} \Big\{ \E_{q \sim r}\Big[ \inf_{\pi_\AA \in \Pi_\AA} \lossfunc(q, \pi_\XX, \pi_\AA) \Big] + {\sf I}_\ell^r(\pi_\XX) \Big\}, \label{eqn:minminmax_decomp} \\
        \sup_{q \in Q} \inf_{\pi_\AA \in \Pi_\AA} \lossfunc(q, \pi_\XX, \pi_\AA) &= \sup_{r \in \PP(Q)} \E_{q \sim r}\Big[ \inf_{\pi_\AA \in \Pi_\AA} \lossfunc(q, \pi_\XX, \pi_\AA) \Big]. \label{eqn:minmaxmin_decomp}
    \end{align}
    Taking the infimum over $\pi_\XX \in \Pi_\XX$ gives \cref{eqn:minminmax_gen_mi} and \cref{eqn:minmaxmin_gen_mi}.
\end{corollary}
\begin{proof}
    The first term of \cref{eqn:value_of_q} is $\inf_{\pi_\AA \in \Pi_\AA} \lossfunc(r, \pi_\XX, \pi_\AA) = \inf_{\pi_\AA \in \Pi_\AA} \E_{q \sim r}\left[ \lossfunc(q, \pi_\XX, \pi_\AA) \right]$ by \cref{lemma:lifting}, and the second term is $\E_{q \sim r}\left[ \inf_{\pi_\AA \in \Pi_\AA} \lossfunc(q, \pi_\XX, \pi_\AA) \right]$ by \cref{eqn:known_q_risk}. Both are finite by \cref{prop:minimax_change} and \cref{lemma:narrow_continuity}, which gives the identity in \cref{eqn:value_of_q_risks}. For every $\pi_\AA' \in \Pi_\AA$ and $q \in Q$ we have $\lossfunc(q, \pi_\XX, \pi_\AA') \geq \inf_{\pi_\AA \in \Pi_\AA} \lossfunc(q, \pi_\XX, \pi_\AA)$, and taking the expectation over $q \sim r$ and then the infimum over $\pi_\AA'$ shows that ${\sf I}_\ell^r(\pi_\XX) \geq 0$. Finally, \cref{eqn:minminmax_decomp} and \cref{eqn:minmaxmin_decomp} are \cref{eqn:minminmax_entropy_formal} and \cref{eqn:minmaxmin_entropy_formal}, rewritten using \cref{eqn:value_of_q} and \cref{eqn:known_q_risk}.
\end{proof}

The non-negativity of ${\sf I}_\ell^r(\pi_\XX)$ can also be seen as an instance of Jensen's inequality, since ${\sf H}_\ell$ is concave by \cref{lemma:entropy_concave} and $\mu_r(q, \theta \mid h_T, \pi_\XX) = \mathbb{E}_{\mu_r(q' \mid h_T, \pi_\XX)} \big[\delta_{q'} \otimes q'(\theta \mid h_T, \pi_\XX)\big]$.

\paragraph{When do the two games coincide?} By \cref{cor:value_of_q}, the order of play is immaterial precisely when nature gains nothing from hiding its choice of model. The following shows that this is the case whenever every mixture of models in $Q$ is itself a model in $Q$, in the setting where the loss itself does not depend on $q$.

\begin{prop} \label{prop:games_coincide}
    Take the assumptions of \cref{theorem:eur_versions} and fix $\pi_\XX \in \Pi_\XX$. Suppose that $\ell(a, \theta, q) = \ell(a, \theta)$ does not depend on $q$, and suppose that for every $r \in \PP(Q)$ there exists $\overline{q}_r \in Q$ such that
    \begin{equation} \label{eqn:mixture_closed}
        \overline{q}_r(\theta, \history \mid \pi_\XX) = \int r(q) q(\theta, \history \mid \pi_\XX) \d q.
    \end{equation}
    Then,
    \begin{equation}
        \inf_{\pi_\AA \in \Pi_\AA} \sup_{q \in Q} \lossfunc(q, \pi_\XX, \pi_\AA) = \sup_{q \in Q} \inf_{\pi_\AA \in \Pi_\AA} \lossfunc(q, \pi_\XX, \pi_\AA).
    \end{equation}
\end{prop}
\begin{proof}
    Let $r \in \PP(Q)$. The right-hand side of \cref{eqn:mixture_closed} is $\mu_r(\theta, \history \mid \pi_\XX)$, so by \cref{eqn:loss_functional_randomised}, for every $\pi_\AA \in \Pi_\AA$,
    \begin{equation}
        \lossfunc(r, \pi_\XX, \pi_\AA) = \E_{\mu_r(\theta, \history \mid \pi_\XX) \pi_\AA(a \mid \history)}\left[ \ell(a, \theta) \right] = \lossfunc(\overline{q}_r, \pi_\XX, \pi_\AA).
    \end{equation}
    It follows that
    \begin{equation}
        \inf_{\pi_\AA \in \Pi_\AA}\lossfunc(r, \pi_\XX, \pi_\AA) = \inf_{\pi_\AA \in \Pi_\AA} \lossfunc(\overline{q}_r, \pi_\XX, \pi_\AA) \leq \sup_{q \in Q} \inf_{\pi_\AA \in \Pi_\AA} \lossfunc(q, \pi_\XX, \pi_\AA).
    \end{equation}
    Taking the supremum over $r \in \PP(Q)$ and applying \cref{prop:max_lifting} and \cref{prop:minimax_change},
    \begin{equation}
        \inf_{\pi_\AA \in \Pi_\AA} \sup_{q \in Q} \lossfunc(q, \pi_\XX, \pi_\AA) = \sup_{r \in \PP(Q)} \inf_{\pi_\AA \in \Pi_\AA} \lossfunc(r, \pi_\XX, \pi_\AA) \leq \sup_{q \in Q} \inf_{\pi_\AA \in \Pi_\AA} \lossfunc(q, \pi_\XX, \pi_\AA).
    \end{equation}
    The reverse inequality is the max--min inequality.
\end{proof}

The condition in \cref{eqn:mixture_closed} concerns the laws that the models induce over $(\theta, \history)$, rather than $Q$ itself, and whether it holds depends on both $Q$ and $T$. Suppose first that $T = 1$, so that $\history = (x, y)$ and
\begin{equation}
    \int r(q) q(\theta, x, y \mid \pi_\XX) \d q = \pi_\XX(x) \int r(q) q(\theta, y \mid x) \d q.
\end{equation}
The induced law is then linear in the model, and \cref{eqn:mixture_closed} holds whenever $Q$ is a set of conditional joint laws $q(\theta, y \mid x)$ which is closed under mixtures, in that $\int r(q) q(\theta, y \mid x) \d q$ lies in $Q$ for every $r \in \PP(Q)$. The same is true if nature selects only the likelihood and $Q$ is a set of likelihoods $q(y \mid \theta, x)$ which is closed under mixtures. For finitely supported $r$, this is precisely convexity of $Q$. For a single experiment and an ambiguity set which is closed under mixtures, the order of play therefore does not matter. However, we emphasise that this is a quite restrictive special case.

There are two ways in which \cref{eqn:mixture_closed} can fail, and these are the settings in which the order of play can be consequential. The first is when $Q$ is not convex, e.g., when $Q$ is a finite set of candidate models or a parametric family, as in \cref{example:order_matters} below. The second is when $T > 1$ and nature must commit to a single likelihood for the entire experiment, as in \cref{subsect:theory}. In this case,
\begin{equation} \label{eqn:mixture_of_products}
    \int r(q) q(\theta, \history \mid \pi_\XX) \d q = p(\theta) \left[ \prod_{t=1}^T \pi_\XX(x_t \mid h_{t-1}) \right] \int r(q) \prod_{t=1}^T q(y_t \mid \theta, x_t) \d q,
\end{equation}
and a mixture of product likelihoods is not in general a product likelihood, even if $Q$ is convex. Under the right-hand side of \cref{eqn:mixture_of_products}, the observations are dependent given $\theta$, because earlier observations are informative about which likelihood nature has selected. It is exactly this dependence that allows a design policy to gather data which discriminate between models.

\begin{example} \label{example:order_matters}
    Let $\Theta = \YY = \AA = \{0, 1\}$ with $p(\theta)$ uniform, let $T = 1$ with a single design, so that $\Pi_\XX = \{\pi_\XX\}$, and let $\ell(a, \theta) = \1\{ a \neq \theta \}$. Let $Q = \{q_0, q_1\}$, where $y = \theta$ under $q_0$ and $y = 1 - \theta$ under $q_1$. If $q$ is known, then $\theta$ can be recovered from $y$ exactly, so that $\sup_{q \in Q} \inf_{\pi_\AA \in \Pi_\AA} \lossfunc(q, \pi_\XX, \pi_\AA) = 0$. On the other hand, for every $\pi_\AA \in \Pi_\AA$,
    \begin{equation}
        \lossfunc(q_0, \pi_\XX, \pi_\AA) + \lossfunc(q_1, \pi_\XX, \pi_\AA) = \frac{1}{2} \sum_{y \in \{0, 1\}} \big[ \pi_\AA(a \neq y \mid y) + \pi_\AA(a = y \mid y) \big] = 1,
    \end{equation}
    so that $\inf_{\pi_\AA \in \Pi_\AA} \sup_{q \in Q} \lossfunc(q, \pi_\XX, \pi_\AA) = 1/2$, which is attained by choosing $a$ uniformly at random. Here \cref{eqn:mixture_closed} fails, since under the uniform mixture of $q_0$ and $q_1$, $y$ is independent of $\theta$.
\end{example}

\subsection{On the Choice of Loss}
\label{app_subsect:choice_of_loss}

Under standard Bayesian decision theory, which only considers a fixed model $q$, subtracting any quantity that does not depend on the policies from $\lossfunc(q, \pi_\XX, \pi_\AA)$ leaves the optimal policies unchanged. In particular, adding to $\ell(a, \theta)$ any function of $\theta$ alone does not affect Bayes-optimal designs or actions. In the minimax problem \cref{eqn:main_minimax_problem}, however, only shifts that are constant over $Q$ do not affect the optimal policies. For a baseline $b : Q \to \R$, consider the regret formulation
\begin{equation} \label{eqn:minimax_regret}
    \inf_{\pi_\XX \in \Pi_\XX, \, \pi_\AA \in \Pi_\AA} \; \sup_{q \in Q} \; \Big\{ \lossfunc(q, \pi_\XX, \pi_\AA) - b(q) \Big\}.
\end{equation}

Note that a function $c(\theta)$ added to the loss contributes $\E_{q(\theta \mid \pi_\XX)}[c(\theta)]$ to $\lossfunc(q, \pi_\XX, \pi_\AA)$. This is constant over $Q$ when nature selects only the likelihood, but not when nature may also perturb the prior. 

There are several natural notions of the best loss achievable under $q$, which differ in what the oracle is assumed to know. Assuming the relevant quantities are well-defined, we may take the expected loss of an oracle that knows $\theta$, the risk of the best policies for $q$, or the risk of the best action policy for $q$ given the design policy:
\begin{align}
    b_\theta(q) &:= \E_{q(\theta \mid \pi_\XX)}\Big[ \inf_{a \in \AA} \ell(a, \theta, q) \Big], \label{eqn:baseline_theta} \\
    b_\star(q) &:= \inf_{\pi_\XX' \in \Pi_\XX, \, \pi_\AA' \in \Pi_\AA} \lossfunc(q, \pi_\XX', \pi_\AA'), \label{eqn:baseline_star} \\
    b_\XX(q, \pi_\XX) &:= \inf_{\pi_\AA' \in \Pi_\AA} \lossfunc(q, \pi_\XX, \pi_\AA') = \E_{q(\history \mid \pi_\XX)}\Big[ \inf_{a \in \AA} \E_{q(\theta \mid \history)}\left[ \ell(a, \theta, q) \right] \Big], \label{eqn:baseline_X}
\end{align}
where the last equality is by \cref{lemma:lifting}. 

Here $b_\theta$ does not depend on $\pi_\XX$ when nature selects only the likelihood, and in general $b_\theta(q) \leq b_\star(q) \leq b_\XX(q, \pi_\XX)$ for every $\pi_\XX$. The baseline $b_\theta$ gives the classical  regret. The baseline $b_\star$ compares against an experimenter who knew $q$ before designing the experiment. However, evaluating $b_\star(q)$ requires solving a separate experimental design problem for each $q \in Q$, and is generally intractable in practice. The baseline $b_\XX$ depends on the design policy, and so does not necessarily reward informative designs. In particular, when $Q = \{q\}$ is a singleton, the regret $\lossfunc(q, \pi_\XX, \pi_\AA) - b_\XX(q, \pi_\XX)$ vanishes for every design policy once $\pi_\AA$ is Bayes-optimal. In fact, by \cref{cor:value_of_q}, for every $r \in \PP(Q)$ and $\pi_\AA \in \Pi_\AA$,
\begin{equation}
    \E_{q \sim r}\Big[ \lossfunc(q, \pi_\XX, \pi_\AA) - b_\XX(q, \pi_\XX) \Big] \geq {\sf I}_\ell^r(\pi_\XX),
\end{equation}
so this regret notion isolates the value of knowing the model in \cref{eqn:minminmax_decomp}, and ignores the risk of not knowing the optimal action once the model itself is known. 

In all of our experiments, nature selects only the likelihood, and we optimise the loss directly. On location finding and temporal discounting, the loss does not depend on $q$, and $\inf_{a} \ell(a, \theta)$ equals $0$ for the permutation-invariant squared error and $\log \delta$ for the CMSE loss in \cref{eqn:htd_cmse}. Hence $b_\theta$ is constant on $Q$, and our objective coincides with the classical regret.

For linear regression, the loss \cref{eqn:lr_predictive_loss} depends on $q_s$ through the test outcome, and $b_\theta$ is not constant. For fixed $(\theta, s)$, the best linear predictor attains the noise variance plus the error of the best linear approximation to the misspecification term $s(\norm{x_*}^2 - 1)$ under $p_*(x_*)$. Since the coordinates of $x_*$ are independent, this gives
\begin{equation}
    b_\theta(q_s) = \sigma^2 + c_d \, s^2, \qquad c_d := d \, \min_{w \in \R^2} \E\big[ \big( (x_*^1)^2 - w_0 - w_1 x_*^1 \big)^2 \big] = \frac{d}{63},
\end{equation}
where the minimum is computed under the rescaled $\mathrm{Beta}(5, 2)$ distribution of \cref{appendix_subsect:linear_gaussian}. This baseline does not depend on $\theta$, but grows with $|s|$, so the two formulations differ. Nonetheless, the loss of \ourmethod lies close to this floor. At the values of $s$ reported in \cref{tab:linear_regression_quant}, its regret varies by at most $0.003$ over the ambiguity set $|s| \leq 0.5$, for every $d$. For $d = 8$, it lies between $0.0019$ and $0.0030$ for all $|s| \leq 1$, whereas that of \actionbed grows from $0.001$ at $s = 0$ to $8.21$ at $s = 0.5$. The increase in the loss of \ourmethod with $|s|$ is therefore almost entirely due to irreducible misspecification error. Since $b_\theta$ is available in closed form, minimising the Savage regret would only require subtracting $b_\theta(q_k)$ from each $\widehat{\lossfunc}_k$ in \cref{eqn:lse_estimator}. We train \ourmethod with this regret on linear regression in \cref{appendix_sect:addl_results}. 

The baselines $b_\star$ and $b_\XX$ generally vary over $Q$ in all three experiments, for instance because the informativeness of the data changes with the decay exponent in location finding. Minimax regret with respect to these baselines may therefore lead to different policies, and we leave its investigation to future work.

\paragraph{A worked example.}
We now give a simple example showing that the choice of baseline can change the minimax solution significantly. To isolate the effect of the baseline, we remove the experiment entirely. Take $T = 0$, so that no data is observed, and an action policy is simply a distribution $\pi_\AA \in \PP(\AA)$ over actions. Let $\AA = \{1, 2, 3\}$ and $\Theta = \{1, 3\}$, and let nature choose $\theta$ directly, i.e., $Q = \{\delta_1, \delta_3\}$, so that $\lossfunc(\delta_\theta, \pi_\AA) = \E_{\pi_\AA(a)}\left[ \ell(a, \theta) \right].$

Consider the loss
\begin{equation}
    \begin{array}{c|ccc}
        & a = 1 & a = 2 & a = 3 \\ \hline
        \ell(a, 1) & 0 & 1 & 5000 \\
        \ell(a, 3) & d + 5000 & d + 1 & d
    \end{array}
\end{equation}
for some $d \geq 0$. Action $1$ is optimal if $\theta = 1$, and action $3$ is optimal if $\theta = 3$, but each is very costly if $\theta$ takes the other value. Action $2$ is optimal under neither, but is always within $1$ of optimal, and so acts as a hedge. The constant $d$ is an irreducible loss under $\theta = 3$: it is incurred by every action, as happens when one model is intrinsically harder than another, e.g., because its observations or outcomes are noisier. 

All three baselines \cref{eqn:baseline_theta,eqn:baseline_star,eqn:baseline_X} coincide with the floor $c_\theta := \min_{a \in \AA} \ell(a, \theta)$, the loss of the best action when $\theta$ is known. Here $c_1 = 0$ and $c_3 = d$, so the regret $\ell(a, \theta) - c_\theta$ is given by the same table with $d = 0$. Minimax regret thus corresponds to the case $d = 0$, and minimax loss with a large irreducible loss corresponds to large $d$.

Under any fixed belief over $\theta$, $d$ only adds a constant to the expected loss of every action, and never changes the Bayes action. In contrast, the minimax problem depends on $d$. The worst-case loss of a policy $\pi_\AA = (p_1, p_2, p_3)$ is
\begin{equation} \label{eqn:example_1}
    \max_{q \in Q} \lossfunc(q, \pi_\AA) = \max\big\{ p_2 + 5000\, p_3, \;\; d + 5000\, p_1 + p_2 \big\},
\end{equation}
and one can verify that this is minimised by
\begin{equation}
    \pi_\AA^\star = (0, \, 1 - s, \, s), \qquad s := \min\{ d / 5000, \, 1 \}.
\end{equation}
For $d < 5000$, the two terms in the maximum in \cref{eqn:example_1} are equal under $\pi_\AA^\star$, so nature is indifferent between the two models. Conversely, $\pi_\AA^\star$ is a Bayes action under the mixture $\lambda \delta_1 + (1 - \lambda) \delta_3$ with $\lambda = 1/5000$. The pair $(\pi_\AA^\star, \lambda \delta_1 + (1 - \lambda) \delta_3)$ therefore forms a saddle point over $\PP(\AA) \times \PP(Q)$, and by \cref{prop:max_lifting} $\pi_\AA^\star$ also solves the minimax problem over $Q$. For $d \geq 5000$, the policy $\pi_\AA^\star = \delta_3$ and the model $\delta_3$ form a saddle point in the same way. Two cases are of particular interest:
\begin{enumerate}
    \item \emph{Minimax loss with a large irreducible loss ($d \geq 5000$).} The irreducible loss under $\delta_3$ is so large that nature selects $\delta_3$ regardless of the action policy. The minimax policy is then $a = 3$, the Bayes action under this single worst-case model.
    \item \emph{Minimax regret ($d = 0$).} Once the irreducible loss is removed, nature has no preferred model, and the unique minimax policy is the hedge $a = 2$. This policy is not a Bayes action under either model in $Q$, so it can never be obtained by acting optimally against a single worst-case model. Instead, it is a Bayes action under a least favourable \emph{mixture} of models, as in \cref{subsect:theory}. Here the order of play also matters: if nature moves first, the decision maker can always achieve zero regret, so that $\max_{q \in Q} \min_{\pi_\AA} = 0 < 1 = \min_{\pi_\AA} \max_{q \in Q}$.
\end{enumerate}

Note further that being a Bayes action under a least favourable mixture is not sufficient for being minimax. For $0 < d < 5000$, actions $2$ and $3$, and every mixture of them, are Bayes actions against $\lambda = 1/5000$, but only $\pi_\AA^\star$ is minimax.

\section{Gradient Estimation with Non-Reparametrisable Likelihoods}
\label{appendix_sect:reinforce}

When the likelihoods in $Q$ are reparametrisable, gradients of \cref{eqn:lse_estimator} with respect to the policies are obtained by backpropagating through the rollouts. This is not possible when the observations are discrete, as in our temporal discounting experiments (\cref{appendix_subsect:htd}). In this case, we instead use a score-function (REINFORCE-style) estimator \citep{williams1992simple}. Throughout this section, we consider deterministic policies, as used in our experiments, so that $x_t = \pi_\XX(h_{t-1})$ and $a = \pi_\AA(\history)$. We further assume that nature selects only the likelihood, so that $\log q(\history \mid \theta, \pi_\XX) = \sum_{t=1}^T \log q(y_t \mid \theta, x_t)$, and that each likelihood $q(y \mid \theta, x)$ is differentiable in $x$.

\paragraph{Score-function gradient.} Let $\phi$ denote the parameters of both policies. The loss $\lossfunc(q, \pi_\XX, \pi_\AA)$ depends on $\phi$ both through the designs and actions computed by the policies, and through the distribution of the observations. Thus, its gradient is the sum of a pathwise term and a score-function term,
\begin{equation} \label{eqn:score_gradient}
    \nabla_\phi \lossfunc(q, \pi_\XX, \pi_\AA) = \E_{p(\theta) q(\history \mid \theta, \pi_\XX)}\Big[ \ell\big(\pi_\AA(\history), \theta, q\big) \, \nabla_\phi \log q(\history \mid \theta, \pi_\XX) + \nabla_\phi \ell\big(\pi_\AA(\history), \theta, q \big) \Big],
\end{equation}
where both gradients inside the expectation are taken with the observations $y_{1:T}$ held fixed. Backpropagating through the loss alone recovers only the second term. For the parameters of the action policy the first term vanishes, as $\pi_\AA$ does not affect the distribution of the observations.

\paragraph{Surrogate loss.} In \ourmethod we estimate \cref{eqn:score_gradient} separately for each of the likelihoods $q_1, \dots, q_K \sim r_0$ in \cref{eqn:lse_estimator}. For the $m$th rollout under $q_k$, write $\ell_{k,m} := \ell(a_{k,m}, \theta_{k,m}, q_k)$ for its loss and ${\log q_{k,m} := \log q_k(h_{T,k,m} \mid \theta_{k,m}, \pi_\XX)}$ for its log-likelihood. For variance reduction, we use the leave-one-out baseline \citep{kool2019buy}
\begin{equation}
    b_{k,m} := \frac{1}{M - 1} \sum_{m' \neq m} \ell_{k,m'}.
\end{equation}
We implement the resulting estimator with the DiCE operator \citep{foerster2018dice}, $\square_{k,m} := \exp\big( \log q_{k,m} - \mathrm{stopgrad}(\log q_{k,m}) \big)$, where $\mathrm{stopgrad}$ denotes the stop-gradient operator, so that an automatic differentiation framework yields $\square_{k,m} = 1$ and $\nabla_\phi \square_{k,m} = \nabla_\phi \log q_{k,m}$. The resulting surrogate loss is
\begin{equation} \label{eqn:dice_surrogate}
    \widetilde{\lossfunc}_k := \frac{1}{M} \sum_{m=1}^M \Big[ \mathrm{stopgrad}\big( \ell_{k,m} - b_{k,m} \big) \, \big( \square_{k,m} - 1 \big) + \ell_{k,m} \Big].
\end{equation}
The value of \cref{eqn:dice_surrogate} is exactly the Monte Carlo estimate $\widehat{\lossfunc}_k$, and its gradient is
\begin{equation}
    \nabla_\phi \widetilde{\lossfunc}_k = \frac{1}{M} \sum_{m=1}^M \Big[ \big( \ell_{k,m} - b_{k,m} \big) \, \nabla_\phi \log q_{k,m} + \nabla_\phi \ell_{k,m} \Big].
\end{equation}
This is an unbiased estimate of \cref{eqn:score_gradient} for $q = q_k$. Indeed, the baseline does not introduce any bias, since $b_{k,m}$ is independent of the $m$th rollout and $\E_{q_k(\history \mid \theta, \pi_\XX)}\left[ \nabla_\phi \log q_k(\history \mid \theta, \pi_\XX) \right] = 0$. In practice, we use the same draws $\theta_{k,m} = \theta_m \sim p(\theta)$ for every $k$, with separate observations, log-likelihoods and baselines for each $k$.

\paragraph{Log-sum-exp objective.} For our robust objective, we apply the log-sum-exp in \cref{eqn:lse_estimator} to the surrogates $\widetilde{\lossfunc}_k$ rather than to the loss estimates, and minimise
\begin{equation} \label{eqn:lse_surrogate}
    \widetilde{\lossfunc}_\beta := \frac{1}{\beta} \log \left( \frac{1}{K} \sum_{k=1}^K \exp \left(  \beta \widetilde{\lossfunc}_k \right) \right).
\end{equation}
The value of \cref{eqn:lse_surrogate} is exactly $\widehat{\lossfunc}_\beta$ in~\cref{eqn:lse_estimator}, and by the chain rule its gradient is
\begin{equation} \label{eqn:lse_gradient}
    \nabla_\phi \widetilde{\lossfunc}_\beta = \sum_{k=1}^K \widehat{\omega}_k \, \nabla_\phi \widetilde{\lossfunc}_k,
    \qquad
    \widehat{\omega}_k := \frac{\exp\big(\beta \widehat{\lossfunc}_k\big)}{\sum_{k'=1}^K \exp\big(\beta \widehat{\lossfunc}_{k'}\big)}.
\end{equation}
This is a plug-in estimate of the gradient of \cref{eqn:lse_objective}, which is the expected gradient under the tilted adversary $r^\star$ of \cref{prop:gibbs_adversary},
\begin{equation}
    \nabla_\phi \lossfunc_\beta(\pi_\XX, \pi_\AA) = \frac{\E_{q \sim r_0}\Big[ \exp\big(\beta \lossfunc(q, \pi_\XX, \pi_\AA)\big) \, \nabla_\phi \lossfunc(q, \pi_\XX, \pi_\AA) \Big]}{\E_{q \sim r_0}\Big[ \exp\big(\beta \lossfunc(q, \pi_\XX, \pi_\AA)\big) \Big]} = \E_{q \sim r^\star}\Big[ \nabla_\phi \lossfunc(q, \pi_\XX, \pi_\AA) \Big].
\end{equation}
The weights $\widehat{\omega}_k$ are thus a self-normalised approximation of $r^\star$ on the samples $q_k \sim r_0$, so that each update focuses on the likelihoods under which the current policies perform worst.

The fact that the surrogate in \cref{eqn:dice_surrogate} preserves the value of the loss estimate is essential here. The weights in \cref{eqn:lse_gradient} are computed from the values of the surrogates, and so are the correct softmax weights only because $\widetilde{\lossfunc}_k = \widehat{\lossfunc}_k$. The more common surrogate $M^{-1} \sum_{m=1}^M \left[ \mathrm{stopgrad}(\ell_{k,m} - b_{k,m}) \log q_{k,m} + \ell_{k,m} \right]$ has the same gradient as \cref{eqn:dice_surrogate} but a different value, and would give incorrect weights. Conversely, applying the log-sum-exp to the loss estimates $\widehat{\lossfunc}_k$ directly would give the correct weights, but would drop the score-function term for every likelihood.

\section{Experiment Details}
\label{appendix_sect:experiments}

In this section, we provide additional details regarding our experiments. We first describe the settings which are shared across all of our experiments, followed by the details specific to each. All of our experiments were conducted on an internal cluster using an NVIDIA H100 GPU.

\paragraph{Architectures.} Both \actionbed and \ourmethod require fitting neural networks for the design and action policies. In addition, the Random baseline requires fitting an action network. We closely follow the architectures used in \actionbed \citep{rossa2026action}, and all policies are deterministic unless otherwise stated.

All of our experiments use a shared action policy architecture, which is an MLP with GELU activations and layer sizes $[T * d_{\mathrm{emb}}, 512, 256, 128, d_a]$, where $d_{\mathrm{emb}}$ is an embedding dimension and $d_a$ is the dimension of the actions. For location finding, we simply concatenate each $(x_t, y_t)$, so that $d_{\mathrm{emb}} = d_x + d_y$, where $d_x$ and $d_y$ are the design and observation dimensions, respectively. For temporal discounting and linear regression, we first pass each $x_t$ and $y_t$ through separate small embedding MLPs, each having a single hidden layer of width $64$ and an output dimension of $16$. These embeddings are then concatenated to give  $d_{\mathrm{emb}} = 32$. For the design policy, we use a TNP-inspired architecture \citep{rossa2026action,huang2025aline,nguyen2022transformer} with two transformer blocks, four attention heads and an embedding dimension of $64$. The input tokens $(x_t, y_t)$ for the design net are embedded in exactly the same way as the action net as described above.

\paragraph{Training.} All networks are trained with the Adam optimiser, with momentum parameters $(0.8, 0.998)$, and an initial learning rate of $5 \times 10^{-4}$. We additionally use a gradient clipping of $1.0$ on temporal discounting. 
For \actionbed and \ourmethod, we follow \citet{rossa2026action} and use a warm-up phase, in which only the action network is trained on random designs for $10\,000$ gradient steps, before jointly training the action and design networks for $50\,000$ steps. After the warm-up phase, we decay the learning rate by a factor of $0.95$ every $2\,000$ steps. We use a batch size of $M = 1\,024$ rollouts, except on temporal discounting where we use $M = 4\,096$ to further reduce the variance of the score-function estimator of \cref{appendix_sect:reinforce}. \actionbed uses the same loss as \ourmethod in each experiment, but is trained only under the nominal model. For \ourmethod, we draw $K = 5$ likelihoods from $r_0$ at each gradient step in all experiments, and the inverse temperature in \cref{eqn:lse_estimator} is $\beta = 50$ for location finding and $\beta = 10$ for linear regression and temporal discounting.

\paragraph{Baselines.} The Random baseline draws its designs from a fixed distribution, specified for each experiment below, and only trains an action network. For the Sibson MI baseline \citep{abdulsamad2026maximin}, we select a static batch of designs $x_{1:T}$ by maximising Sibson's $\alpha$-mutual information between $\theta$ and $y_{1:T}$ under the nominal model. As in \cref{app:other_methods}, we use the maximiser of this criterion directly, rather than the regularised stochastic design policy of \citet{abdulsamad2026maximin}, instead choosing to optimise it by gradient ascent from several random initialisations, keeping the best. The Gibbs \gls{eig} baseline \citep{barlas2025robust} is available in closed form for linear regression (\cref{appendix_subsect:linear_gaussian}), and its implementation for the remaining experiments is described at the end of this section. We use $\alpha = 0.8$ throughout for the Sibson's $\alpha$-mutual information. For the Gibbs EIG, we use $\eta = 0.8$, except on temporal discounting, where we use $\eta = 0.2$.

\paragraph{Evaluation.} In every experiment, we report the mean loss ($\pm$ one standard error) over $1\,024$ rollouts ($256$ for the Gibbs \gls{eig}), where in each rollout $\theta$ is drawn from the prior and the observations are drawn from the likelihood $q$ under consideration. \actionbed, \ourmethod and Random act using their learned action policies. The Gibbs \gls{eig} and Sibson MI baselines do not directly output actions, so for these we take the Bayes-optimal action under the loss of each experiment with respect to their final robust posterior, i.e., the Gibbs posterior for GBOED and the tempered posterior $q(\theta \mid \history) \propto p(\theta) \prod_{t=1}^T p(y_t \mid \theta, x_t)^\alpha$ for Sibson's $\alpha$-mutual information. The Bayes optimal action under the corresponding posteriors are found numerically, as detailed below.

\subsection{Linear Regression}
\label{appendix_subsect:linear_gaussian}

We consider the misspecified linear regression problem of \citet{forster2025improving} described in \cref{subsect:experiments_lr}. The goal is to fit a linear regression model in $d$ dimensions which predicts well under a test-time input distribution $p_*(x_*)$, by selecting $T = 15$ designs $x_t \in [-1, 1]^d$ at which to observe noisy evaluations of a regression function which may be nonlinear. The coordinates of $x_*$ are drawn independently from a $\mathrm{Beta}(5, 2)$ distribution rescaled to $[-1, 1]$, i.e.,
\begin{equation}
    u^i \sim \mathrm{Beta}(5, 2), \qquad x_*^i = 2 u^i - 1, \qquad i = 1, \dots, d,
\end{equation}
so that the test-time inputs concentrate in one region of the design space. We consider $d \in \{1, 8, 16, 32\}$ to study how performance scales with dimension.

The nominal model assumes that the regression function is linear. We write $\widetilde{x} = [1, x^1, \dots, x^d]^{\sf T} \in \R^{d+1}$ for a design with a bias term prepended, so that for parameters $\theta \in \R^{d+1}$,
\begin{equation}
    p(y \mid \theta, x) = \NN(y \mid \theta^{\sf T} \widetilde{x}, \sigma^2),
\end{equation}
with $\sigma = 0.1$. The prior is $p(\theta) = \NN(0, \Sigma_0)$ with $\Sigma_0 = \mathrm{diag}(1, 0.25, \dots, 0.25)$, where the first entry is the prior variance of the intercept. Following \citet{forster2025improving}, we introduce misspecification by adding a quadratic term to the mean function, whose strength is controlled by $s \in \R$,
\begin{equation} \label{eqn:lr_misspec}
    q_s(y \mid \theta, x) = \NN\big(y \mid \theta^{\sf T} \widetilde{x} + s(\norm{x}^2 - 1), \sigma^2\big),
\end{equation}
so that $s = 0$ recovers the nominal model. We take $Q = \{ q_s : s \in [-0.5, 0.5] \}$, and the reference distribution $r_0$ draws $s$ uniformly from $[-0.5, 0.5]$. At evaluation time, we also consider values of $s$ outside of this range (\cref{fig:lr_predictive_mse} and \cref{appendix_sect:addl_results}).

Since the downstream goal is prediction, we use a predictive loss \citep{smith2023prediction}. The action space is $\AA = \Theta$, where an action $a = \widehat{\theta}$ specifies the linear model $x \mapsto \widehat{\theta}^{\sf T} \widetilde{x}$, and the loss is its expected squared error on a test outcome $y_*$ at an input $x_* \sim p_*(x_*)$,
\begin{equation} \label{eqn:lr_predictive_loss}
    \ell(\widehat{\theta}, \theta, q_s) = \E_{p_*(x_*) q_s(y_* \mid \theta, x_*)}\left[ \big(y_* - \widehat{\theta}^{\sf T} \widetilde{x}_* \big)^2 \right] %
\end{equation}
Here the test outcome is generated by the same likelihood $q_s$ as the observations, so that the loss depends on the model as well as on $\theta$.
Its closed form is given in \Cref{eq:lr-loss}. 
For all methods, the loss in \cref{eqn:lr_predictive_loss} is estimated using $512$ test pairs $(x_*, y_*)$ per rollout. Designs for the \random baseline are drawn from the test-time input distribution $p_*(x_*)$.

\paragraph{Baselines.} Both the Gibbs \gls{eig} and Sibson MI baselines select designs and perform inference under the nominal model, so that the misspecification $s$ enters only through the observed data and the evaluation. For this model, both criteria and both posteriors are available in closed form, so neither baseline requires any Monte Carlo estimation. Both baselines take the posterior mean $\widehat{\theta} = \mu_T$ as their action. This is the Bayes-optimal action for the loss in \cref{eqn:lr_predictive_loss} under the nominal model, for which the loss is $\sigma^2$ plus a positive semi-definite quadratic form in $\theta - \widehat{\theta}$. All methods are evaluated for each $s \in \{-1, -0.9, \dots, 1\}$.

\paragraph{Gibbs EIG.} Following \citet{barlas2025robust}, we use the power likelihood, i.e., the inferential loss $\varphi(y, \theta, x) = -\log p(y \mid \theta, x)$ with weight $\eta$, so that $\exp(-\eta \varphi(y, \theta, x)) = p(y \mid \theta, x)^\eta$. Since
\begin{equation}
    p(y \mid \theta, x)^\eta = c_\eta \, \NN\big(y \mid \theta^{\sf T} \widetilde{x}, \sigma^2 / \eta\big), \qquad c_\eta := (2 \pi \sigma^2)^{(1 - \eta)/2} \eta^{-1/2},
\end{equation}
the Gibbs posterior after $t$ experiments is the conjugate posterior $\NN(\mu_t, \Sigma_t)$ of a linear-Gaussian model with noise variance $\sigma^2 / \eta$,
\begin{equation} \label{eqn:lr_gibbs_posterior}
    \Sigma_t^{-1} = \Sigma_0^{-1} + \frac{\eta}{\sigma^2} \sum_{i=1}^t \widetilde{x}_i \widetilde{x}_i^{\sf T},
    \qquad
    \mu_t = \frac{\eta}{\sigma^2} \, \Sigma_t \sum_{i=1}^t \widetilde{x}_i y_i.
\end{equation}
As described in \cref{app:other_methods}, the design $x_t$ is selected by maximising the Gibbs \gls{eig} with the prior replaced by the current Gibbs posterior $\NN(\mu_{t-1}, \Sigma_{t-1})$, which is
\begin{equation} \label{eqn:lr_gibbs_eig}
    \gibbseig_\varphi(x) = \frac{c_\eta}{2} \log\Big( 1 + \frac{\eta}{\sigma^2} \, \widetilde{x}^{\sf T} \Sigma_{t-1} \widetilde{x} \Big).
\end{equation}
At each step, we maximise \cref{eqn:lr_gibbs_eig} over $x \in [-1, 1]^d$, observe $y_t$ from the true likelihood $q_s$, and update the posterior via \cref{eqn:lr_gibbs_posterior}. The maximisation uses Adam with $200$ steps and learning rate $0.1$ on an unconstrained parametrisation of $[-1, 1]^d$, from $32$ random initialisations near the centre of the design space, keeping the best. Note that $c_\eta$ does not depend on $x$, and that $\Sigma_t$ does not depend on the observations, so the resulting sequence of designs is non-adaptive.

\paragraph{Sibson MI.} Following \citet{abdulsamad2026maximin}, a static batch of designs $x_{1:T}$ is selected before any data are observed, by maximising Sibson's $\alpha$-mutual information between $\theta$ and $y_{1:T}$. Writing $\widetilde{X} \in \R^{T \times (d+1)}$ for the matrix with rows $\widetilde{x}_t^{\sf T}$, this is \citep[Appendix~G.1]{abdulsamad2026maximin}
\begin{equation} \label{eqn:lr_sibson}
    \sibsonmi(x_{1:T}) = \frac{1}{2} \log \Big| I_T + \frac{\alpha}{\sigma^2} \widetilde{X} \Sigma_0 \widetilde{X}^{\sf T} \Big|,
\end{equation}
which is the standard \gls{eig} at $\alpha = 1$. As in \cref{app:other_methods}, we use the maximiser of \cref{eqn:lr_sibson} directly, rather than the regularised stochastic design policy of \citet{abdulsamad2026maximin}. We maximise \cref{eqn:lr_sibson} jointly over all $T$ designs using Adam with $500$ steps and learning rate $0.1$, keeping the best of $32$ random initialisations. Inference uses the tempered posterior $q(\theta \mid y_{1:T}, x_{1:T}) \propto p(\theta) \prod_{t=1}^T p(y_t \mid \theta, x_t)^\alpha$ of \citet{abdulsamad2026maximin}, which is \cref{eqn:lr_gibbs_posterior} with $t = T$.

\paragraph{Relationship between the baselines.} By the matrix determinant lemma, with $\Sigma_t$ as in \cref{eqn:lr_gibbs_posterior},
\begin{equation} \label{eqn:lr_sibson_greedy}
    \frac{1}{2} \log \Big| I_T + \frac{\alpha}{\sigma^2} \widetilde{X} \Sigma_0 \widetilde{X}^{\sf T} \Big|
    = \sum_{t=1}^T \frac{1}{2} \log\Big( 1 + \frac{\alpha}{\sigma^2} \, \widetilde{x}_t^{\sf T} \Sigma_{t-1} \widetilde{x}_t \Big).
\end{equation}
Taking $\alpha = \eta$, up to the constant $c_\eta$, the Gibbs \gls{eig} baseline is therefore the greedy maximisation of \cref{eqn:lr_sibson}, and the two baselines use the same posterior. In this task, they differ only in the greedy versus joint optimisation of the same criterion. In our runs, the greedy sequence attains within roughly $1\%$ of the jointly optimised value (e.g., $48.6$ versus $48.9$ nats at $d = 32$). Neither set of designs depends on $s$ or on the observations. 

Moreover, both criteria are maximised only by designs at the vertices of $[-1, 1]^d$. Indeed, \cref{eqn:lr_gibbs_eig} is an increasing function of $\widetilde{x}^{\sf T} \Sigma_{t-1} \widetilde{x}$, which is a strictly convex quadratic function of $x$ as $\Sigma_{t-1}$ is positive definite, and a strictly convex function on $[-1, 1]^d$ attains its maximum only at vertices. By \cref{eqn:lr_sibson_greedy}, whose left-hand side does not depend on the order of the designs, the same holds for \cref{eqn:lr_sibson} as a function of any single design $x_t$ with the others held fixed. At a vertex we have $\norm{x}^2 = d$, so that the misspecification term in $q_s$ is the constant $s(d - 1)$. This vanishes when $d = 1$, and when $d > 1$ it cannot be distinguished from a shift of the intercept. In either case, the data gathered by these baselines cannot distinguish $q_s$ from the nominal model.

\subsection{Location Finding}
\label{appendix_subsect:location_finding}

The goal of the location finding task is to locate two unknown sources $\theta = (\theta_1, \theta_2)$, where each $\theta_k \in \R^2$. Designs are points $x \in \R^2$ corresponding to measurement locations, and $y > 0$ are noisy observations of the total amount of signal emitted by the sources, each of which decays with distance to the design. We select $T = 15$ designs.

The mean signal strength is assumed to be given by
\begin{equation} \label{eqn:lf_mean}
    \mu_s(\theta, x) = b + \sum_{k=1}^2 \frac{a}{m + \norm{x - \theta_k}^s}
\end{equation}
where $s > 0$ is an exponent that controls the rate of signal decay. We use a signal bias of $b = 0.1$, a signal amplitude of $a = 1$, and $m = 10^{-4}$, which bounds the signal of each source by $a / m$. The nominal model uses a standard Gaussian prior and assumes log-scale Gaussian noise with $s=2$ and noise scale $\sigma = 0.5$, i.e.,
\begin{equation}
    p(\theta_k) = \NN(0, I_2) \; \forall k,  \quad \log y \mid \theta, x \sim \NN(\log \mu_2(\theta, x), \sigma^2).
\end{equation}

We define the ambiguity set $Q$ by varying the exponent $s$ appearing in the mean signal function $\mu_s(\theta, x)$. That is, we write $q_s$ for the likelihood under which $\log y \mid \theta, x \sim \NN(\log \mu_s(\theta, x), \sigma^2)$, and take $Q = \{ q_s : s \in [1, 3] \}$, with the reference distribution $r_0$ drawing $s$ uniformly from $[1, 3]$. At evaluation time, we also consider values of $s$ outside of this range (\cref{fig:2d_2src_lf}). Results for other choices of the ambiguity set are given in \cref{appendix_sect:addl_results}. %

The action space is $\AA = \Theta$, so that an action $a = \widehat{\theta}$ is an estimate of the source locations. We use the permutation-invariant MSE loss proposed by \citet[Appendix~F]{rossa2026action}, for both \ourmethod and the loss-based baselines (\actionbed, Random). This is a variant of the standard squared-error loss on $\theta$ that accounts for the fact that there is no canonical ordering of the sources. %

\paragraph{Training Details.} As the likelihoods in this problem are reparametrisable, gradients are computed by backpropagating through the rollouts. Unlike our other experiments, we do not use an embedding MLP, so that the action network has layer sizes $[45, 512, 256, 128, 4]$. Designs for the \random baseline are drawn from a standard $\NN(0, I_2)$ distribution, and its action policy is trained with the same architecture and hyperparameters, for $50\,000$ steps in total.

\paragraph{Baselines.} For the Sibson MI baseline, Sibson's $\alpha$-mutual information is estimated by nested Monte Carlo, using $512$ outer samples and $512$ inner samples. We optimise the designs for $1\,000$ steps with a learning rate of $0.003$, which we found sufficient for convergence, from $8$ random initialisations. The Gibbs EIG is discussed further in \cref{appendix_subsect:gibbs}.

For inference, the tempered posterior $q(\theta \mid \history) \propto p(\theta) \prod_{t=1}^T p(y_t \mid \theta, x_t)^\alpha$ is not available in closed form, and we sample from it independently for each rollout using a sequential Monte Carlo sampler with Metropolis--Hastings rejuvenation \citep{chopin2002sequential}. We draw $4\,096$ particles from the prior, and then assimilate one observation at a time. At step $t$, each particle is reweighted by $p(y_t \mid \theta, x_t)^\alpha$, the particles are resampled using systematic resampling, and they are then rejuvenated with $10$ sweeps of random-walk Metropolis--Hastings targeting $p(\theta) \prod_{i=1}^t p(y_i \mid \theta, x_i)^\alpha$. The $4\,096$ equally weighted particles after step $T$ are taken as the posterior sample. The Metropolis--Hastings proposal is an isotropic Gaussian on all of the source coordinates, with an initial scale of $0.12$. This scale is held fixed within the $10$ sweeps, and adapted between assimilation steps: it is multiplied by $0.75$ if the acceptance rate is below $0.15$ and by $1.2$ if it is above $0.5$, and is clamped to $[0.01, 0.5]$.

For both baselines, the Bayes action is estimated numerically, where we iteratively alternate between re-ordering the source locations in $\theta$ to best match the current action $a$, followed by setting $a$ to the mean of the re-labelled particles, until convergence. As this scheme possibly converges to a local minimiser, we use $64$ random restarts in parallel. 

\subsection{Hyperbolic Temporal Discounting}
\label{appendix_subsect:htd}

The hyperbolic temporal discounting (HTD) task aims at assessing a participant's discounting rate of future rewards. Designs are questions of the form ``Would you prefer $\pounds R$ today or $\pounds 100$ in $D$ days?'', so that $x = (R, D)$ where $0 \leq R \leq 100$ and $D > 0$. Observations $y \in \{0, 1 \}$ indicate the participant's stated preference, with $y=0$ indicating the immediate reward of $\pounds R$ and $y=1$ indicating the later reward of $\pounds100$ in $D$ days. We design $T = 10$ questions. This task is challenging as it requires highly precise designs, i.e., those falling around the indifference curve. Furthermore, the discrete nature of the observations adds technical difficulties. 

There are two parameters $\theta = (k, \alpha)$ in the nominal model. Intuitively, $k$ controls the rate of decay of the value function, and $\alpha$ controls how noisy the responses are. The nominal model assumes that the value of a reward $R$ at delay $D$ is given by
\begin{equation}
    V(R, D) = \frac{R}{1 + kD}
\end{equation}
so that $V_0 := V(R, 0) = R$ and $V_1 := V(100, D) = 100 / (1+kD)$ is the value of the two propositions. The response model is then defined to be
\begin{equation}
    p(y = 1 \mid \theta, x) = \epsilon + (1 - 2 \epsilon) \Phi\left( \frac{V_1 - V_0}{\alpha} \right)
\end{equation}
where $\epsilon = 0.01$ is a noise rate and $\Phi(\cdot)$ is the standard Gaussian CDF. The nominal prior is
\begin{equation}
    \log k \sim \NN(-4.25, 1.5^2) \qquad \alpha \sim \mathrm{HalfNormal}(0, 2^2).
\end{equation}

We specify the ambiguity set $Q$ by modifying the value function $V(R,D)$. In particular, let $g: [0, 1] \to \R$ be a warping function of the discount factor $\Delta := 1 / (1 + kD)$, and define the warped value to be 
\begin{equation}
    V_g(R, D) = R \, g(\Delta) = R \, g\left( \frac{1}{1+ kD} \right),
\end{equation}
with corresponding likelihood $q_g(y = 1 \mid \theta, x) = \epsilon + (1 - 2 \epsilon) \Phi\left( (V_g(100, D) - V_g(R, 0)) / \alpha \right)$. The ambiguity set is then $Q = \{ q_g : g \in \GG \}$ for a set $\GG$ of warping functions, where the nominal model corresponds to the identity warp $g = \mathrm{id}$. We experiment with two cases.

First, we consider warps of the form
\begin{equation}
    \GG_{\mathrm{GM}} := \left\{ \Delta \mapsto \Delta^{s} : s > 0 \right\}
\end{equation}
so that the value function is controlled by a single parameter $s>0$, i.e., 
\begin{equation}
    V_s(R,D) = \frac{R}{(1 + kD)^s}.
\end{equation}
This corresponds to the Green-Myerson value function \citep{myerson1995discounting, green2004discounting} which is widely studied in the psychometrics literature. The standard HTD value function is a special case where $s = 1$. We take the ambiguity set to consist of the corresponding likelihoods with $s \in [0.75, 1.25]$. For the reference distribution $r_0$, we place a grid on the exponents $s \in \{ 0.75, 0.875, 1, 1.125, 1.25 \}$ and add jitter to each, i.e., independent Gaussian noise with standard deviation $0.06$, clipped to lie in $[0.75, 1.25]$. %

Second, we consider a much more flexible, nonparametric set of warps $\GG_{\kappa, \rho_0}$, given by a ball around the identity function in an RKHS. While the Green-Myerson family only modifies the rate of decay by a parameter $s$, function-space warps allow for more complex discounting functions in the ambiguity set. As this construction is more involved, we defer its details, together with the corresponding reference distribution $r_0$, to \cref{appendix_subsubsect:htd_rkhs}.

\paragraph{Loss Function.} Practitioners are primarily interested in the decay rate $k$, with $\alpha$ a nuisance parameter controlling the response noise. Rather than predicting the full $\theta$, we therefore take $\AA = \R_{>0}$, so that an action $a = \widehat{k}$ is an estimate of $k$ alone, and use the CMSE loss of \citet{rossa2026action},
\begin{equation} \label{eqn:htd_cmse}
    \ell(\widehat{k}, \theta) = |k - \widehat{k}|^2 + \log \left( |k - \widehat{k}|^2 + \delta \right),
\end{equation}
where $\delta = 10^{-6}$ is a small constant included for numerical reasons. As $k$ is typically small in magnitude, this loss is better suited to this task than the standard squared error \citep{rossa2026action}.

\paragraph{Training Details.} Since the designs are constrained, we follow DAD \citep{foster2021deep, hedman2025step} and reparametrise the output of our design policy with the mappings
\begin{equation} \label{eqn:htd_reparam}
    D \mapsto \exp\left(D - \log \E_{p(\theta)}[k] \right) \qquad R \mapsto 100 \, \mathrm{sigmoid}(R). 
\end{equation}
Furthermore, as $k > 0$, we reparametrise the output of our action policy via $k \mapsto \exp(k)$. For our \random baseline, we produce random designs by sampling $(R, D) \sim \NN(0, I_2)$ followed by the maps in \cref{eqn:htd_reparam}. These designs tend to be somewhat more realistic than e.g. a uniform distribution, with some designs tending to fall on both sides of the indifference curve. 

Since $y$ is discrete in this task, we train \actionbed and \ourmethod using the score-function estimator described in \cref{appendix_sect:reinforce}. We found during early experiments that a poor initialisation of the design policy could sometimes lead to poor local minima with action-based approaches. In particular, standard neural network initialisation techniques in conjunction with the reparametrisation in \cref{eqn:htd_reparam} tend to lead to designs which are highly clustered, thus yielding observations $y$ that are either all zeroes or all ones and resulting in a poor learning signal. To overcome this, we perform a data-dependent initialisation of the design network, aimed at making its outputs closer to the Random baseline. In particular, we draw a batch of $2\,048$ rollouts from the design network at initialisation and $2\,048$ random designs, and re-scale the final linear layer of the design network so that the mean and standard deviation of the policy designs match those of the random designs.

\paragraph{Baselines.} For the Sibson MI baseline, the design is static and the observations are binary, so we enumerate over all $2^T$ possible sequences of observations rather than sampling them, which avoids the need for a score-function estimator. We optimise the designs for $3\,000$ gradient steps with a learning rate of $0.01$ and an outer batch size of $8\,192$, from $16$ random initialisations. The tempered posterior is computed by quadrature on a fixed grid. This similarly allows us to estimate the Bayes action, by taking the same grid over $k$ as candidate actions, computing each candidate's expected posterior loss, and selecting the minimiser. See \cref{appendix_subsect:gibbs} for details on the Gibbs EIG baseline. 

\paragraph{Evaluation.} For the Green--Myerson ambiguity set, we evaluate each method under the likelihood with exponent $s$, over a grid of values of $s$ which extends beyond the ambiguity set. For the RKHS ambiguity set, we evaluate each method under the worst-case warp of pointwise radius $\rho_0$, which is found by optimising over the basis coefficients $a_{1:J}$ of the warp (\cref{appendix_subsubsect:htd_rkhs}) at evaluation time. This is a more stringent test than our training objective, which only uses samples from $r_0$. Results for the RKHS ambiguity set are given in \cref{subsect:experiments_htd}, and results for the Green--Myerson ambiguity set are given in \cref{appendix_sect:addl_results}.

\subsubsection{The RKHS Ambiguity Set}
\label{appendix_subsubsect:htd_rkhs}

We now describe the RKHS ambiguity set $\GG_{\kappa, \rho_0}$ used in our temporal discounting experiments, and the corresponding reference distribution $r_0$.

\paragraph{Construction.} Write $g = \mathrm{id} + f$ for a perturbation of the identity function, where $f$ lies in the RKHS $\HH_\kappa$ of a kernel $\kappa$ on $[0, 1]$, with inner product $\langle \cdot, \cdot \rangle_\kappa$ and norm $\norm{\cdot}_\kappa$. We would like to ensure that $g(1) = 1$ and $g(0) = 0$, to enforce $V_g(R, 0) = R$ and $\lim_{D \to \infty} V_g(R, D) = 0$ respectively. This requires $f(0) = f(1) = 0$, and we thus consider the space of functions
\begin{equation}
    \HH_0 := \left\{ f \in \HH_\kappa : f(0) = 0, f(1) = 0 \right\}.
\end{equation}
The following standard result shows that $\HH_0$ is itself an RKHS, and identifies its kernel. We write $C = \{0, 1\}$, $\kappa(\Delta, C) := (\kappa(\Delta, 0), \kappa(\Delta, 1))$ and $\kappa(C, \Delta) := \kappa(\Delta, C)^{\sf T}$, and write $\kappa(C, C)$ for the $2 \times 2$ Gram matrix of $\kappa$ on $C$.

\begin{prop} \label{prop:pinned_rkhs}
    Suppose that $\kappa(C, C)$ is invertible. Then $\HH_0$ is a closed subspace of $\HH_\kappa$, and equipped with the inner product $\langle \cdot, \cdot \rangle_\kappa$ it is an RKHS with reproducing kernel
    \begin{equation} \label{eqn:pinned_kernel}
        \kappa_0(\Delta,\Delta') = \kappa(\Delta,\Delta') - \kappa(\Delta,C) \kappa(C,C)^{-1} \kappa(C,\Delta').
    \end{equation}
\end{prop}
\begin{proof}
    Let $S := \mathrm{span}\{\kappa(\cdot,0), \kappa(\cdot,1)\} \subset \HH_\kappa$, and let $P$ be the orthogonal projection onto $S$. By the reproducing property, $\langle f, \kappa(\cdot, c) \rangle_\kappa = f(c)$ for every $f \in \HH_\kappa$ and $c \in C$, so that $\HH_0 = S^\perp$, which is a closed subspace of $\HH_\kappa$. 
    
    Fix $\Delta' \in [0, 1]$. The projection $P \kappa(\cdot, \Delta')$ is the unique element of $S$ such that $\kappa(\cdot, \Delta') - P \kappa(\cdot, \Delta')$ is orthogonal to $\kappa(\cdot, c)$ for each $c \in C$. Since $\langle \kappa(\cdot,\Delta'), \kappa(\cdot,c) \rangle_\kappa = \kappa(c, \Delta')$ and $\langle \kappa(\cdot,c'), \kappa(\cdot,c) \rangle_\kappa = \kappa(c, c')$, solving the resulting linear system gives $P\kappa(\cdot,\Delta') = \kappa(\cdot,C)\kappa(C,C)^{-1}\kappa(C,\Delta')$. Hence $\kappa_0(\cdot,\Delta') = (I-P)\kappa(\cdot,\Delta')$, which lies in $S^\perp$. Moreover, for every $f \in S^\perp$,
    \begin{equation}
        \langle f, \kappa_0(\cdot,\Delta') \rangle_\kappa = \langle f, \kappa(\cdot,\Delta') \rangle_\kappa - \langle f, P \kappa(\cdot,\Delta') \rangle_\kappa = f(\Delta').
    \end{equation}
    Hence $\kappa_0$ is the reproducing kernel of $S^\perp = \HH_0$ with the inherited inner product.
\end{proof}

Note that \cref{eqn:pinned_kernel} is the same kernel one obtains by conditioning a ${\sf GP}(0, \kappa)$ measure on its values at $C$, except that our construction requires no randomness in the definition of $f$. As $\HH_0$ inherits the inner product of $\HH_\kappa$, we continue to write $\norm{\cdot}_\kappa$ for its norm. In particular, $\norm{\kappa_0(\cdot, \Delta)}_\kappa^2 = \kappa_0(\Delta, \Delta)$ by the reproducing property. For a pointwise radius $\rho_0 > 0$, we then define the warp set to be
\begin{equation} \label{eqn:rkhs_warp_set}
    \GG_{\kappa,\rho_0} := \left\{ \mathrm{id} + f : f \in \HH_0, \ \norm{f}_\kappa \leq \rho  \right\}, \qquad \rho := \frac{\rho_0}{\sup_{\Delta \in [0, 1]} \sqrt{\kappa_0(\Delta, \Delta)}}.
\end{equation}
That is, $\GG_{\kappa,\rho_0}$ is the closed ball of radius $\rho$ in the RKHS $\HH_0$, translated to be centred at the identity function. The choice of kernel $\kappa$ controls the regularity of the functions in this space. Unlike many other approaches to robustness, this ambiguity set is highly interpretable: $\rho_0$ is the maximum allowable pointwise deviation from the identity. Indeed, by the reproducing property and Cauchy-Schwarz, for any $g = \mathrm{id}+ f \in \GG_{\kappa,\rho_0}$ and $\Delta \in [0, 1]$ we have
\begin{equation}
    |g(\Delta) - \Delta| = \left| \left\langle f , \kappa_0(\cdot, \Delta)\right\rangle_\kappa \right| \leq \norm{f}_\kappa \sqrt{\kappa_0(\Delta, \Delta)} \leq \rho_0.
\end{equation}

\paragraph{Basis Representation.} In practice, our method requires us to be able to sample $g \in \GG_{\kappa,\rho_0}$, which in turn requires us to be able to easily compute $\norm{f}_\kappa$. We therefore work with a basis representation. Suppose that $\kappa$ is continuous, and consider the Mercer expansion $\kappa_0(\Delta, \Delta') = \sum_j \lambda_j \phi_j(\Delta) \phi_j(\Delta')$ \citep{mercer1909functions, muandet2017kernel}, where $\lambda_1 \geq \lambda_2 \geq \dots > 0$ are the non-zero eigenvalues of the integral operator on $L^2[0, 1]$ associated with $\kappa_0$, and $\phi_j$ are the corresponding orthonormal eigenfunctions. Then $\{ \sqrt{\lambda_j} \phi_j \}_j$ is an orthonormal basis of $\HH_0$, so that for any sequence of square-summable coefficients $a = (a_1, a_2, \dots )$,
\begin{equation}
    \Big\lVert \sum_j a_j\sqrt{\lambda_j}\phi_j \Big\rVert_\kappa = \norm{a}_2.
\end{equation}
Thus, truncating at $J$ modes, every $a \in \R^J$ with $\norm{a}_2 \leq \rho$ defines a warp $\mathrm{id} + \sum_{j=1}^J a_j \sqrt{\lambda_j} \phi_j \in \GG_{\kappa,\rho_0}$, and a sampling distribution over $Q$ can be obtained from a distribution over such coefficients.

\paragraph{Kernel and Hyperparameters.} In our temporal discounting experiments, we choose a squared-exponential kernel $\kappa(\Delta,\Delta') = \exp(-(\Delta-\Delta')^2/2\sigma^2)$ where $\sigma = 0.3$ is a fixed length-scale. We set the pointwise radius to be $\rho_0 = 0.1$; since the delayed reward is $\pounds 100$, a value of $\rho_0 = 0.1$ means that its value shifts by at most $\pounds 10$. We select $J$ by using the leading modes, i.e., only selecting modes with $\lambda_j / \lambda_1 > 10^{-10}$, yielding $J=10$. Here $\sup_{\Delta \in [0, 1]} \sqrt{\kappa_0(\Delta,\Delta)} \approx 0.936$, which is readily computable, so that $\rho \approx 0.107$. The eigenpairs $(\phi_j, \lambda_j)$ associated with $\kappa_0$ are approximated using the Nystr\"om method on a 1025-point grid, and $g$ is evaluated via linear interpolation off the grid.

\paragraph{Monotonicity.} Under this setup, every $g \in \GG_{\kappa,\rho_0}$ is in fact strictly increasing, encoding a belief about the monotonicity of the value in the delay. Since $\kappa_0$ is smooth, derivatives also admit a reproducing property \citep{zhou2008derivative}, namely $f'(\Delta) = \langle f, \partial_2 \kappa_0(\cdot, \Delta) \rangle_\kappa$ with $\norm{\partial_2 \kappa_0(\cdot, \Delta)}_\kappa^2 = \partial_1 \partial_2 \kappa_0(\Delta, \Delta)$, yielding by Cauchy-Schwarz that
\begin{equation}
    |g'(\Delta) - 1| = |f'(\Delta)| \le \norm{f}_\kappa \sqrt{\partial_1 \partial_2 \kappa_0(\Delta,\Delta)} \le \frac{\rho}{\sigma}.
\end{equation}
The last inequality holds as $\partial_1\partial_2\kappa_0(\Delta,\Delta) = \sigma^{-2} - \partial_1\kappa(\Delta,C)\,\kappa(C,C)^{-1}\partial_2\kappa(C,\Delta) \le \sigma^{-2}$, since $\partial_2\kappa(C,\Delta) = \partial_1\kappa(\Delta,C)^{\sf T}$ and $\kappa(C,C)^{-1}$ is positive definite. Hence $g'(\Delta) \geq 1 - \rho / \sigma > 0$ whenever $\rho < \sigma$, which is true under our choices.

\paragraph{Sampling.} For the reference distribution $r_0$ over $\GG_{\kappa,\rho_0}$, we sample the coefficients $a_{1:J}$ in the basis expansion of $f$ via 
\begin{equation}
    \tau \sim U[0, 1]; \qquad \forall 1 \leq j \leq J \quad z_j \sim \mathcal N\big(0, (\lambda_j/\lambda_1)^{\gamma}\big)
\end{equation}
and setting $a =  \rho \tau z / \norm{z}_2$, so that $g = \mathrm{id} + \sum_{j=1}^J a_j \sqrt{\lambda_j} \phi_j$. By construction $\norm{a}_2 \leq \rho$, so each draw lies in $\GG_{\kappa,\rho_0}$. This corresponds to sampling a direction on the unit sphere in $\R^J$ (via $z/\norm{z}_2)$ and uniformly selecting a radius $\rho \tau \in [0, \rho]$ along this direction. This choice of variances $(\lambda_j/\lambda_1)^\gamma$ corresponds to an angular law which controls how much of the budget $\rho$ goes to each perturbation component $\phi_j$. Recall that the role of this sampling distribution is to approximate the worst-case likelihood in $\GG_{\kappa,\rho_0}$. Setting $\gamma \approx 0$ small, so that the angular distribution is nearly uniform, over-represents the large-$j$ modes, and can lead to poor approximations to the true maximum in the resulting log-sum-exp calculation. We set $\gamma = 0.5$ in our experiments. %

\paragraph{Evaluation.} In our experiments, we report the performance of the various methods considered under the worst-case warp. For policy-based methods (ActionBED, \ourmethod, Random), we estimate these worst-case warps by freezing the policy and performing stochastic gradient ascent on the warp coefficients to maximise the expected loss, using REINFORCE \citep{williams1992simple} as a gradient estimator as $y$ is discrete. We use 8 random restarts, a learning rate which decays linearly from $0.3$ to $0.01$ over $1\,000$ gradient steps with the Adam optimiser. For Gibbs EIG, calculating the worst-case warp would be prohibitively expensive due to the sequential nature of this method. We instead report the loss on the worst-case warp for the Random baseline. We note this is an optimistic evaluation of Gibbs EIG, and the true worst-case warp will give worse performance. However, \ourmethod outperforms Gibbs EIG even under this comparison that is slightly biased in Gibbs EIG's favour. The final evaluation in \cref{tab:htd_gp_quant} uses $M=2^{14}$ rollouts, except for Gibbs which uses $M=256$ due to its high computational costs.

\paragraph{Verifying Total Variation Compactness.} Although $\GG_{\kappa,\rho_0}$ is infinite-dimensional, the corresponding ambiguity set satisfies \cref{assump:compact_ambiguity} and \cref{assump:conts_tv}.  Write
\begin{equation}
    B_\rho := \left\{ f \in \HH_0 : \norm{f}_\kappa \leq \rho \right\},
\end{equation}
so that $\GG_{\kappa,\rho_0} = \mathrm{id} + B_\rho$, and index the ambiguity set $Q = \{ q_{\mathrm{id} + f} : f \in B_\rho \}$ by $f \in B_\rho$. As $B_\rho$ is not compact in the norm topology of $\HH_0$, we instead equip it with the weak topology.

\begin{prop}[RKHS ambiguity set is TV compact] \label{prop:rkhs_assumptions}
    Let $\kappa$ be a continuous kernel on $[0, 1]$ such that $\kappa(C, C)$ is invertible, let $\rho_0 > 0$, and let $\rho$ be as in \cref{eqn:rkhs_warp_set}. Equip $B_\rho$ with the weak topology of $\HH_0$. Then the ambiguity set $Q = \{ q_{\mathrm{id} + f} : f \in B_\rho \}$ satisfies \cref{assump:compact_ambiguity} and \cref{assump:conts_tv}.
\end{prop}
\begin{proof}
    By \cref{eqn:pinned_kernel}, $\kappa_0$ is continuous on $[0, 1]^2$. By the reproducing property and the Cauchy--Schwarz inequality, for every $f \in \HH_0$ and $\Delta, \Delta' \in [0, 1]$,
    \begin{equation} \label{eqn:rkhs_equicontinuity}
        |f(\Delta) - f(\Delta')| = \left| \left\langle f, \kappa_0(\cdot, \Delta) - \kappa_0(\cdot, \Delta') \right\rangle_\kappa \right| \leq \norm{f}_\kappa \, d_{\kappa_0}(\Delta, \Delta'),
    \end{equation}
    where $d_{\kappa_0}(\Delta, \Delta')^2 := \kappa_0(\Delta, \Delta) - 2 \kappa_0(\Delta, \Delta') + \kappa_0(\Delta', \Delta')$ is continuous and vanishes on the diagonal. Hence every $f \in \HH_0$ is continuous. Moreover, $\HH_0$ is separable. To see this, suppose $f \in \HH_0$ is orthogonal to $\kappa_0(\cdot, \Delta)$ for every $\Delta \in [0, 1] \cap \mathbb{Q}$. Then $f$ vanishes on a dense set, and so $f = 0$ by continuity. Hence the $\mathbb{Q}$-linear span of $\{ \kappa_0(\cdot, \Delta) : \Delta \in [0, 1] \cap \mathbb{Q} \}$ is a countable dense subset of $\HH_0$.

    By \cref{prop:pinned_rkhs}, $\HH_0$ is a Hilbert space, and by the Riesz representation theorem its weak and weak-$*$ topologies coincide. The closed ball $B_\rho$ is therefore weakly compact \citep[Theorem~3.16]{brezis2011functional}. Since $\HH_0^* \cong \HH_0$ is separable, the weak topology on $B_\rho$ is metrizable \citep[Theorem~3.29]{brezis2011functional}. 

    As $f(1) = 0$, the warped likelihood of \cref{appendix_subsect:htd} is
    \begin{equation}
        q_{\mathrm{id} + f}(y = 1 \mid \theta, x) = \epsilon + (1 - 2 \epsilon) \, \Phi\left( \frac{100 \, (\Delta + f(\Delta)) - R}{\alpha} \right),
    \end{equation}
    which is measurable in $(y, \theta, x)$, as $f$ is continuous by the above. For fixed $(\theta, x)$, the evaluation $f \mapsto f(\Delta) = \langle f, \kappa_0(\cdot, \Delta) \rangle_\kappa$ is a continuous linear functional on $\HH_0$, and is therefore weakly continuous. As $\Phi$ is continuous, $f \mapsto q_{\mathrm{id} + f}(y \mid \theta, x)$ is weakly continuous on $B_\rho$ for every $(y, \theta, x)$. The conditions of \cref{prop:parametric_assumptions} thus hold with $\Psi := B_\rho$, which is compact and metrizable by the above. This gives \cref{assump:compact_ambiguity} and \cref{assump:conts_tv}.
\end{proof}

In particular, \cref{prop:rkhs_assumptions} holds for the squared exponential kernel we use in practice. Furthermore, to make our setup practical, we use a truncated basis expansion when sampling from $r_0$, under which samples are of the form $\mathrm{id} + f_a$ with $f_a = \sum_{j=1}^J a_j \sqrt{\lambda_j} \phi_j$ and $a$ in the closed ball $\{ a \in \R^J : \norm{a}_2 \leq \rho \}$, which is compact. The likelihood depends on $a$ only through $f_a(\Delta)$, which is linear in $a$. The truncated family therefore satisfies \cref{prop:parametric_assumptions} directly, with $\Psi$ the $J$-dimensional ball. This also holds for the Nystr\"om-approximated, interpolated eigenfunctions used in our implementation.

\subsection{Gibbs EIG}
\label{appendix_subsect:gibbs}

We describe the Gibbs EIG baseline \citep{barlas2025robust} in additional detail here, as this requires specific considerations beyond those which we have already described, except on linear regression which admits closed-form Gibbs EIG expressions. For location finding (LF), we adapt the authors' variational implementation; for hyperbolic temporal discounting (HTD), we extend it to binary observations and continuous reward--delay designs.\footnote{We use the authors' code at revision \texttt{12926f2}, available at \url{https://github.com/yasirbarlas/GBOED/tree/12926f2722dbabfacb9af7f5f8a81f5979855bb7}, with the modifications described below.} The nominal likelihoods and priors are those specified in the task descriptions.

\paragraph{Posterior approximation.}
After observing history $h_t$, we approximate the Gibbs posterior by minimising the generalised variational objective \citep{knoblauch2022optimization}
\begin{equation}
    \mathcal{J}_t(q)
    = \operatorname{KL}\!\left(q(\theta)\,\|\,p(\theta)\right)
      + \eta\,\mathbb{E}_{q(\theta)}
        \!\left[\sum_{i=1}^{t}\mathcal{S}_i(\theta)\right].
    \label{eq:gboed-variational-objective}
\end{equation}
Here $\mathcal{S}_i$ is an inference scoring rule, distinct from the downstream decision loss. The factorised Gaussian LF guide follows the pinned code. For HTD, we introduce Gaussian factors in $(\log k,\log\alpha)$, retaining the half-normal prior on $\alpha$. Both use stochastic variational inference with the paper's Adam learning rate and iteration budget.

\paragraph{Implementation corrections for the LF baseline.}
We adapt the authors' LF implementation~\cite{barlas2025robust} at revision \texttt{12926f2}\footnote{Pinned source: \href{https://github.com/yasirbarlas/GBOED/blob/12926f2722dbabfacb9af7f5f8a81f5979855bb7/location.py}{\texttt{yasirbarlas/GBOED}, \texttt{location.py}}.} to address discrepancies that alter the variational target or omit a design coordinate from the GP surrogate.

\begin{enumerate}
\item \emph{Prior multiplicity.}
For a history of length $t$, \texttt{generalised\_elbo} replays a shared guide draw through \texttt{make\_location\_model}, whose prior distribution is batched over the history. This contributes $t\log r(\theta)-\log q(\theta)$, where $r$ is the current reference density and $q$ is the guide. With zero data loss, the implied target is proportional to $r^t$; for $r=\mathcal{N}(\mu,\Sigma)$, it has covariance $\Sigma/t$. We instead evaluate one joint prior and one joint guide log density per latent draw.

\item \emph{Repeated incorporation of past observations.}
The code replaces the reference density with the fitted guide before refitting the complete history, so earlier observations enter through both the reference and the loss. We instead retain the original prior and include each observation once in each refitting objective, initialising the guide from the previous fit.

\item \emph{Design-space dimensionality.}
Pyro's \texttt{Matern52(input\_dim=1)} uses only the first LF design coordinate, making the GP surrogate and its UCB acquisition independent of the second. We use \texttt{input\_dim=2}, retaining the Mat\'ern-$5/2$ kernel family, lengthscale $15$, variance $4$, and UCB coefficient $12$.
\end{enumerate}

\paragraph{Scoring rules.}
For LF, we retain the authors' weighted score-matching loss on log-intensity $z=\log y$, with inverse-multiquadric weight
\begin{equation}
    w_i(z)=a_w\left[1+(z-\gamma_i)^2/c_i^2\right]^{-1/2}.
\label{eq:gboed-lf-score}
\end{equation}
Both variants centre the kernel at the nominal posterior-predictive mean $\gamma_i$, estimated before observing $z_i$. Laplante sets $c_i^2$ to the predictive variance; Exponential Decay uses $c_i=9\exp[-0.1(i-1)]+1$. We use $1{,}000$ predictive samples and select decay rate $0.1$ from the rates investigated in the paper. Following the authors' implementation, the kernel amplitude $a_w$ and the external Gibbs multiplier $\eta$ are separate factors, both equal to $0.2$ in our experiments.

\begin{figure}
    \centering
    \includegraphics[width=0.4\linewidth]{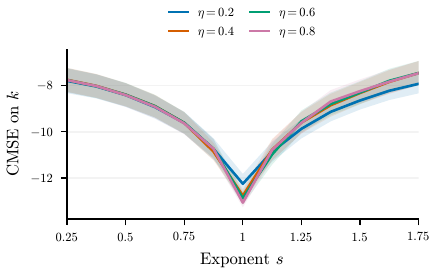}
    \includegraphics[width=0.4\linewidth]{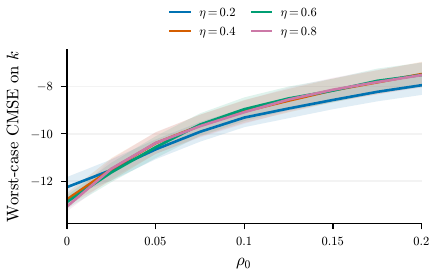}
    \caption{Sensitivity of GBOED to likelihood power $\eta$ in temporal discounting. Mean downstream CMSE on $k$ after $T=10$ observations under exponent misspecification (left) and GP-warp misspecification (right), for $\eta\in\{0.2,0.4,0.6,0.8\}$. The well-specified cases are $s=1$ and $\rho_0=0$, respectively. Curves average 32 rollouts per setting; shaded bands indicate ±1 standard error.}
    \label{fig:gboed_td}
\end{figure}

\paragraph{HTD extension.}
The paper discusses power likelihoods but does not report an HTD experiment. We use $\mathcal{S}_i(\theta)=-\log p(y_i\mid\theta,x_i)$ and fix $\eta=0.2$ following a separate pilot over $\{0.2,0.4,0.6,0.8\}$ (see Figure \ref{fig:gboed_td}), with fresh evaluation seeds. We transfer the LF SVI settings, GP-UCB rule and total design-search budget; the positive-parameter guide, binary-outcome calculation and rescaled, fitted GP below are task-specific adaptations.

To find the Bayes optimal action on HTD, we note that Gibbs uses stochastic variational inference, returning a Gaussian approximation to the posterior over $\log k$. This allows us to estimate the expected posterior loss for any action $a$ via quadrature; we then optimise $a$ by evaluating the expected posterior loss on a dense grid of $1\,024$ candidate actions, and selecting the minimiser.

\paragraph{Design optimisation.}
We use the self-normalised Gibbs-EIG estimator of \citet[Appendix~B]{barlas2025robust}. LF uses nested Monte Carlo. For HTD, we sum over both outcomes, using a fixed posterior sample bank within each design search. With $f_y(\theta,x)=p(y\mid\theta,x)^\eta$ and $Z_y(x)=\mathbb{E}_{q_t}[f_y(\theta,x)]$, we evaluate
\begin{equation}
    U_t(x)=
    \frac{\displaystyle\sum_{y=0}^{1}
      \left\{\mathbb{E}_{q_t}[f_y\log f_y]-Z_y\log Z_y\right\}}
    {Z_0+Z_1}.
    \label{eq:gboed-binary-acquisition}
\end{equation}
This implements the practical self-normalised objective, not the unnormalised pseudo-expectation. At the first decision, samples are drawn from the exact prior. Both tasks use Gaussian-process (GP) Bayesian optimisation with upper confidence bound $\mu_{\mathrm{GP}}+12\sigma_{\mathrm{GP}}$, returning the design with the largest evaluated Gibbs EIG. LF search is restricted to $[-4,4]^2$. HTD uses the task's unconstrained reward--delay reparameterisation. Initial candidates and optimisation restarts are uniform over the LF search box, and independently $\mathcal{N}(0,I_2)$ in raw HTD design coordinates. Its GP inputs and outputs are standardised and its kernel hyperparameters are fitted.

\input{tables/gboed}

\FloatBarrier
\section{Additional Experimental Results}
\label{appendix_sect:addl_results}

In this final appendix section, we include additional experimental results not included in the main paper.

\begin{figure}
    \centering
    \includegraphics[]{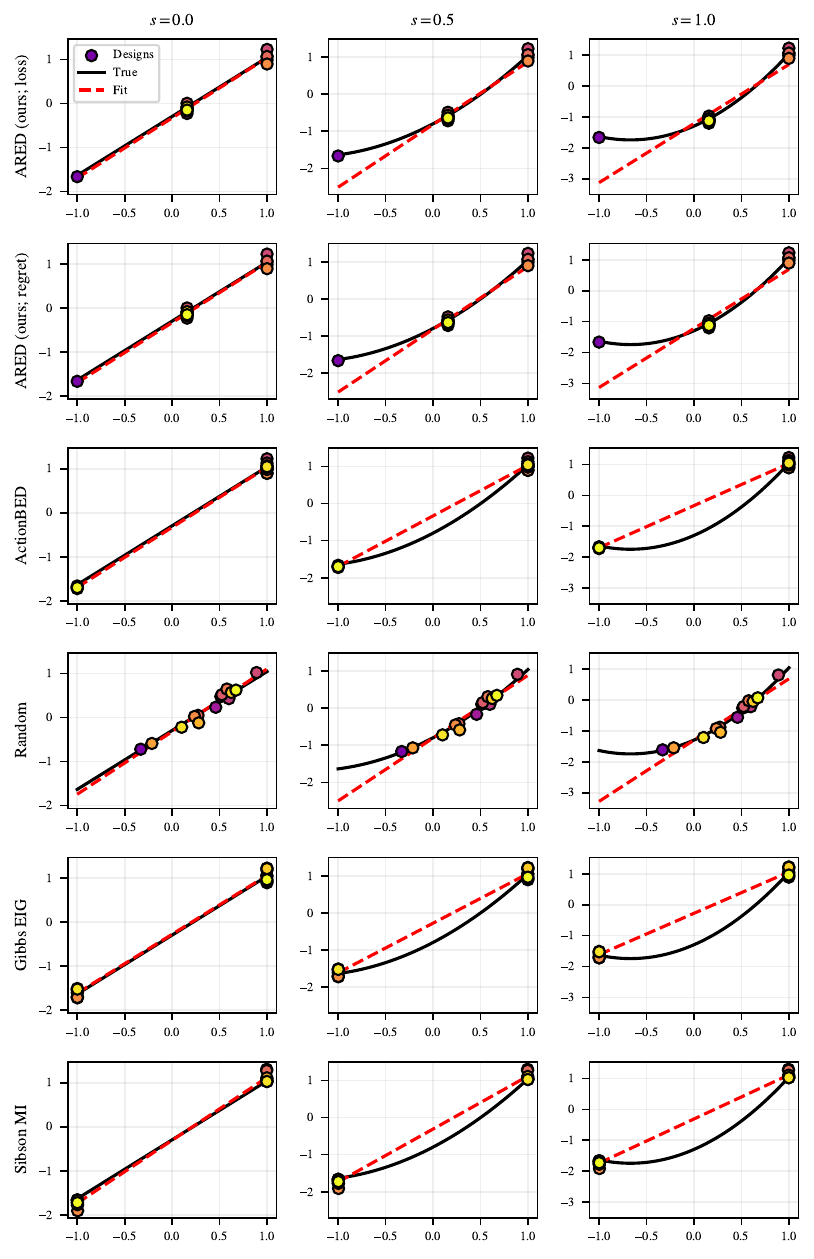}
    \caption{Example designs on the linear regression problem.}
    \label{fig:lr_rollouts}
\end{figure}

\paragraph{Linear Regression.}
\cref{tab:linear_regression_quant} provides a tabular version of our experimental results on the linear regression problem, as shown in \cref{fig:lr_predictive_mse}. In addition \cref{fig:lr_rollouts} shows several example designs on this task. 

\cref{tab:lr_ablations} contains several ablations as well. First, we show the effect of using a  stochastic action policy (``Stoch. A'') or both stochastic design and action policies (``Stoch. D+A''). We do this in practice by sampling a latent Gaussian noise vector of 8 dimensions and appending it to the input of each policy network. This allows the network to possibly randomise by using this latent as a source of entropy. We see that the randomised policies do no better than the non-random policies. However, this may be due to our relatively simple mechanism for randomisation, and future work is needed to more precisely study randomised policies in experimental design. Furthermore, we compare against an ablation of our method which is the $\beta \to 0$ limit of \ourmethod, i.e., we only sample models from $r_0$ and average rather than taking a log-sum-exp. Again, we see that the performance is comparable to our method with $\beta = 10$.

\begin{figure}[!h]
    \centering
    \includegraphics[]{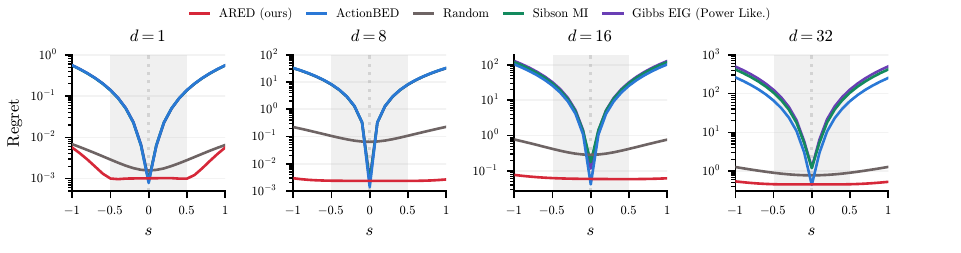}
    \caption{Regret for the linear regression problem, using a predictive squared-error loss with a baseline that corresponds to the minimal achievable loss when both $\theta, q$ are known.}
    \label{fig:lr_regret}
\end{figure}

In addition to the standard predictive loss (\cref{eqn:lr_predictive_loss}), we train \actionbed and \ourmethod using a regret-style loss

\begin{equation} \label{eqn:lr_regret_loss}
    \ell_{R}(\widehat{\theta}, \theta, q_s) = \E_{p_*(x_*) q_s(y_* \mid \theta, x_*)}\left[ \big(y_* - \widehat{\theta}^{\sf T} \widetilde{x}_* \big)^2 \right] - \left(\sigma^2 +  \frac{d s^2}{63} \right) %
\end{equation}
which arises from choosing the baseline $b(q)$ to be the minimal achievable loss when $\theta, q$ are known. All other hyperparameters remain the same as in the predictive loss setting. See \cref{app_subsect:choice_of_loss} for additional discussion. Rollouts are plotted in \cref{fig:lr_rollouts}, showing that the resulting designs are similar to the standard loss-based setting. We also plot the corresponding regret in \cref{fig:lr_regret}. Only \ourmethod has a regret which remains flat across the ambiguity set $Q$, indicating that our method attains designs that are highly robust to the misspecification considered in this experiment.

\input{tables/linear_regression}

\input{tables/lr_ablation_random}

\FloatBarrier

\paragraph{Location Finding.} \cref{tab:location_finding_quant} provides a tabular form of the data plotted in \cref{fig:2d_2src_lf}. In addition, we conduct an ablation, where we change the ambiguity set to be $s \in [2, 4]$ rather than $s \in [1, 3]$. Exponents $s < 2$ are generally more challenging than $s > 2$. We see that, by changing the ambiguity set to not cover $s < 2$, \ourmethod has an increased loss. However, this loss is still better than the other methods. Hence, while it is important to choose the ambiguity set in a way that reflects the ways in which we expect to encounter misspecification, \ourmethod tends to yield designs that give robustness even outside of the ambiguity set.

\looseness=-1
\cref{tab:location_finding_ablations} provides additional ablations, similar to those on linear regression. We again compare against stochastic design and/or action policies, using $r_0 = \UU(1,3)$. Here, we find that stochastic policies can indeed provide gains in performance, though small and not always statistically significant. We also find that the $\beta=0$ ablation of our method gives fairly strong results.

\input{tables/location_finding_main}

\input{tables/location_finding_ablation}

\FloatBarrier

\paragraph{Temporal Discounting.}
\Cref{fig:htd_green_myerson} shows results for the Green--Myerson ambiguity set described in \cref{appendix_subsect:htd}. As in our other experiments, the loss of \ourmethod is approximately flat across the ambiguity set, while the losses of the non-robust baselines rise sharply away from the nominal model. Sibson MI again performs only slightly better than Random, which we attribute largely to its non-adaptivity. Adaptivity is particularly important in this task, as informative questions lie close to the participant's indifference curve, whose location depends on the unknown $k$. The Gibbs \gls{eig}, which is adaptive, performs better than Sibson MI near the nominal model, but does not yield robust designs. Tabular results are in \cref{tab:htd_gm_quant}.

\begin{figure}[!ht]
    \centering
    \includegraphics[]{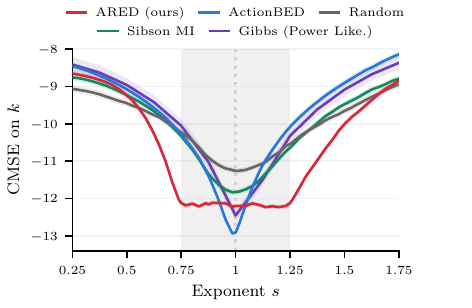}
    \caption{Loss (mean $\pm$ s.e.) on temporal discounting under the Green--Myerson likelihood with exponent $s$. The dotted line shows the nominal model $s = 1$, and the shaded region the ambiguity set $0.75 \leq s \leq 1.25$.}
    \label{fig:htd_green_myerson}
\end{figure}

\looseness=-1
\cref{tab:htd_gm_quant} contains an ablation where we consider the $\beta=0$ version of \ourmethod. We see on this problem that the $\beta=0$ variant has a significantly higher loss. Thus, the strong $\beta=0$ results on location finding and linear regression are task dependent. We additionally provide quantitative results for \cref{fig:htd_gp_quant} in \cref{tab:htd_gp_quant}. 

\input{tables/htd_gm_final}

\input{tables/htd_gp_final}

\paragraph{Computational Costs}

\cref{tab:wall_clock} reports wall-clock times for each method, measured on the same hardware as all of our experiments (a single NVIDIA H100 GPU; see \cref{appendix_sect:experiments}). We report the cost of training, and the cost of deployment, i.e., of producing the designs and final action for a single rollout.

\actionbed and \ourmethod incur an upfront training cost, after which each design and action requires only a forward pass of the corresponding policy network, so that deployment takes only milliseconds. The training cost of \ourmethod scales linearly with the number $K$ of likelihoods sampled from $r_0$ at each gradient step (\cref{eqn:lse_estimator}).

The Gibbs \gls{eig} baseline requires no training, but instead optimises each design from scratch at deployment, and on location finding and temporal discounting it also fits a variational approximation to the Gibbs posterior after each observation (\cref{appendix_subsect:gibbs}). This makes its deployment several orders of magnitude slower than that of the policy-based methods. The Sibson MI baseline fits a single static batch of designs, so that deployment consists only of making the measurements and computing the tempered posterior and the corresponding Bayes action. This is faster than \ourmethod on linear regression, where the posterior is available in closed form, and on temporal discounting, where the Bayes actions can be precomputed for all $2^T$ possible sequences of observations. It is slower on location finding, where the posterior is approximated by sequential Monte Carlo.

Our implementations are not optimised for speed, so \cref{tab:wall_clock} should be read as an indication of relative cost. These costs should also be weighed against performance: the robust baselines give little improvement over \actionbed in our experiments, whereas \ourmethod consistently yields robust designs.

\begin{table}[h]
    \centering
    \caption{Wall-clock times on a single NVIDIA H100 GPU. Training times are for the full training procedure; deployment times are for producing all designs and the final action of a single rollout. \vspace{1em}}
    \label{tab:wall_clock}
    \begin{tabular}{l rrrr c rrrr}
        \toprule
        & \multicolumn{4}{c}{Training} & & \multicolumn{4}{c}{Deployment (ms)} \\
        Task & \actionbed & \ourmethod & Sibson & Gibbs & & \actionbed & \ourmethod & Sibson & Gibbs \\
        \midrule
        LR ($d = 1$)  & 1.08\,h & 3.71\,h & 0.44\,s & -- & & 19.0 & 19.1 & 8.1  & $1.9 \times 10^{3}$ \\
        LR ($d = 32$) & 0.82\,h & 3.80\,h & 0.45\,s & -- & & 19.3 & 19.4 & 7.8  & $1.9 \times 10^{3}$ \\
        LF            & 0.74\,h & 3.33\,h & 95\,s   & -- & & 14.9 & 14.8 & 224  & $1.42 \times 10^{5}$ \\
        HTD           & 0.96\,h & 5.42\,h & 35\,s   & -- & & 14.4 & 14.4 & 3.89 & $1.38 \times 10^{5}$ \\
        \bottomrule
    \end{tabular}
\end{table}

\end{document}

%% file: tables/gboed.tex
\begin{table}[t]
\centering
\small
\begin{tabular}{lll}
\toprule
Parameter & LF & HTD (adapted) \\
\midrule
Gibbs multiplier $\eta$ & $0.8$  & $0.2$ \\
SVI steps per observation & $10{\,}000$  & $10{\,}000$ \\
Adam learning rate (SVI) & $0.005$  & $0.005$ \\
Guide samples per SVI step & $1$ & $1$ \\
Acquisition outer samples $N$ & $10{\,}000$  & --- \\
Acquisition inner samples $M$ & $100$  & --- \\
Acquisition parameter-bank size & --- & $10{\,}000$ \\
Total acquisition evaluations & $5{\,}000$  & $5{\,}000$ \\
Initial acquisition evaluations & $500$ & $500$ \\
Further rounds $\times$ evaluations & $9\times500$ & $9\times500$ \\
GP covariance & Mat\'ern-$5/2$  & Mat\'ern-$5/2$ \\
GP lengthscale & $15$ , fixed & $(1,1)$ initially \\
GP signal variance & $4$ , fixed & $1$ initially \\
GP noise variance / nugget & $0.04$ & $10^{-5}$ \\
UCB exploration coefficient & $12$  & $12$ \\
Fitted lengthscale bounds & --- & $[0.05,20]$ per coordinate \\
Fitted signal-variance bounds & --- & $[0.1,10]$ \\
GP hyperparameter fitting & None & $50$ Adam steps/fit, rate $0.05$ \\
Maximum points for GP fitting & --- & $512$ \\
L-BFGS evaluation limit & $20$ & $20$ \\
\bottomrule
\end{tabular}
\caption{GBOED settings.}
\label{tab:gboed-settings}
\end{table}

%% file: tables/linear_regression.tex
\begin{table}[ht]
    \centering
    \begin{tabular}{c|rrrrr}
        \toprule
        $s$
        & \ourmethod (ours)
        & \actionbed
        & Random
        & Gibbs EIG
        & Sibson MI \\
        \midrule

        \rowcolor{gray!15}
        & \multicolumn{5}{c}{1D Designs} \\
        $0.00$ & \MeanSD{0.0110}{0.00004} & \MeanSD{0.0108}{0.00004} & \MeanSD{0.0116}{0.00007} & \MeanSD{0.0109}{0.00009} & \MeanSD{0.0109}{0.00004} \\
        $0.20$ & \MeanSD{0.0116}{0.00004} & \MeanSD{0.0337}{0.00025} & \MeanSD{0.0125}{0.00008} & \MeanSD{0.0331}{0.00050} & \MeanSD{0.0336}{0.00025} \\
        $0.50$ & \MeanSD{0.0149}{0.00004} & \MeanSD{0.1535}{0.00062} & \MeanSD{0.0168}{0.00012} & \MeanSD{0.1516}{0.00128} & \MeanSD{0.1525}{0.00062} \\
        $0.80$ & \MeanSD{0.0228}{0.00008} & \MeanSD{0.3759}{0.00101} & \MeanSD{0.0250}{0.00019} & \MeanSD{0.3724}{0.00211} & \MeanSD{0.3730}{0.00101} \\
        $1.00$ & \MeanSD{0.0314}{0.00012} & \MeanSD{0.5812}{0.00129} & \MeanSD{0.0325}{0.00026} & \MeanSD{0.5764}{0.00270} & \MeanSD{0.5765}{0.00129} \\

        \rowcolor{gray!15}
        \midrule
        & \multicolumn{5}{c}{8D Designs} \\
        $0.00$ & \MeanSD{0.012}{0.00006} & \MeanSD{0.011}{0.00004} & \MeanSD{0.074}{0.00148} & \MeanSD{0.013}{0.00019} & \MeanSD{0.012}{0.00007} \\
        $0.20$ & \MeanSD{0.017}{0.00007} & \MeanSD{1.331}{0.00195} & \MeanSD{0.086}{0.00159} & \MeanSD{1.300}{0.00641} & \MeanSD{1.317}{0.00276} \\
        $0.50$ & \MeanSD{0.044}{0.00011} & \MeanSD{8.252}{0.00544} & \MeanSD{0.148}{0.00213} & \MeanSD{8.076}{0.01704} & \MeanSD{8.158}{0.00723} \\
        $0.80$ & \MeanSD{0.094}{0.00022} & \MeanSD{21.081}{0.01018} & \MeanSD{0.260}{0.00308} & \MeanSD{20.667}{0.02993} & \MeanSD{20.862}{0.01262} \\
        $1.00$ & \MeanSD{0.140}{0.00033} & \MeanSD{32.906}{0.01421} & \MeanSD{0.363}{0.00389} & \MeanSD{32.288}{0.04012} & \MeanSD{32.587}{0.01694} \\

        \rowcolor{gray!15}
        \midrule
        & \multicolumn{5}{c}{16D Designs} \\
        $0.00$ & \MeanSD{0.071}{0.0016} & \MeanSD{0.052}{0.0013} & \MeanSD{0.295}{0.0040} & \MeanSD{0.127}{0.0094} & \MeanSD{0.187}{0.0067} \\
        $0.20$ & \MeanSD{0.081}{0.0016} & \MeanSD{4.126}{0.0041} & \MeanSD{0.328}{0.0042} & \MeanSD{5.183}{0.0738} & \MeanSD{5.036}{0.0485} \\
        $0.50$ & \MeanSD{0.133}{0.0016} & \MeanSD{25.583}{0.0104} & \MeanSD{0.492}{0.0052} & \MeanSD{31.856}{0.1836} & \MeanSD{30.108}{0.1190} \\
        $0.80$ & \MeanSD{0.233}{0.0016} & \MeanSD{65.499}{0.0182} & \MeanSD{0.777}{0.0067} & \MeanSD{81.435}{0.2958} & \MeanSD{76.539}{0.1902} \\
        $1.00$ & \MeanSD{0.326}{0.0017} & \MeanSD{102.247}{0.0242} & \MeanSD{1.029}{0.0079} & \MeanSD{127.213}{0.3729} & \MeanSD{119.359}{0.2382} \\

        \rowcolor{gray!15}
        \midrule
        & \multicolumn{5}{c}{32D Designs} \\
        $0.00$ & \MeanSD{0.471}{0.0051} & \MeanSD{0.451}{0.0047} & \MeanSD{0.787}{0.0070} & \MeanSD{1.247}{0.0701} & \MeanSD{1.206}{0.0331} \\
        $0.20$ & \MeanSD{0.489}{0.0051} & \MeanSD{10.612}{0.0092} & \MeanSD{0.830}{0.0071} & \MeanSD{21.746}{0.5054} & \MeanSD{18.012}{0.2175} \\
        $0.50$ & \MeanSD{0.596}{0.0051} & \MeanSD{64.093}{0.0233} & \MeanSD{1.046}{0.0079} & \MeanSD{127.156}{1.2682} & \MeanSD{105.821}{0.5423} \\
        $0.80$ & \MeanSD{0.825}{0.0053} & \MeanSD{162.712}{0.0450} & \MeanSD{1.441}{0.0094} & \MeanSD{322.033}{2.0989} & \MeanSD{268.747}{0.8703} \\
        $1.00$ & \MeanSD{1.051}{0.0056} & \MeanSD{252.976}{0.0635} & \MeanSD{1.801}{0.0110} & \MeanSD{501.745}{2.7001} & \MeanSD{419.098}{1.0907} \\

        \bottomrule
    \end{tabular}
    \caption{Quantitative results on the linear regression problem, using a predictive loss, corresponding to \cref{fig:lr_predictive_mse}. Results are means $\pm$ one standard error across rollouts.}
    \label{tab:linear_regression_quant}
\end{table}

%% file: tables/lr_ablation_random.tex
\begin{table}[ht]
    \centering
    \begin{tabular}{c|cccc}
        \toprule
        $s$
        & \ourmethod
        & \ourmethod (Stoch. D+A)
        & \ourmethod (Stoch. A)
        & \ourmethod ($\beta = 0$) \\
        \midrule

        \rowcolor{gray!15}
        & \multicolumn{4}{c}{8D Designs} \\
        $0.00$ & \MeanSD{0.012}{0.00006} & \MeanSD{0.012}{0.00006} & \MeanSD{0.013}{0.00007} & \MeanSD{0.012}{0.00006} \\
        $0.20$ & \MeanSD{0.017}{0.00007} & \MeanSD{0.017}{0.00007} & \MeanSD{0.018}{0.00007} & \MeanSD{0.017}{0.00007} \\
        $0.50$ & \MeanSD{0.044}{0.00011} & \MeanSD{0.044}{0.00011} & \MeanSD{0.044}{0.00012} & \MeanSD{0.044}{0.00011} \\
        $0.80$ & \MeanSD{0.094}{0.00022} & \MeanSD{0.095}{0.00022} & \MeanSD{0.094}{0.00023} & \MeanSD{0.094}{0.00022} \\
        $1.00$ & \MeanSD{0.140}{0.00033} & \MeanSD{0.142}{0.00032} & \MeanSD{0.140}{0.00034} & \MeanSD{0.141}{0.00032} \\

        \bottomrule
    \end{tabular}
    \caption{Ablations on the linear regression task. Results are means $\pm$ one standard error across rollouts.}
    \label{tab:lr_ablations}
\end{table}

%% file: tables/location_finding_main.tex
\begin{table}[!tb]
    \scriptsize
    \centering
    \begin{tabular}{c|rrrrrrr}
        \toprule
        $s$
        & \ourmethod $\mathcal{U}(2,4)$
        & \ourmethod $\mathcal{U}(1,3)$
        & \actionbed
        & Random
        & Sibson MI
        & Gibbs (Laplante)
        & Gibbs (Exp. Decay) \\
        \midrule
        $0.50$ & \MeanSD{0.789}{0.0216} & \MeanSD{0.637}{0.0191} & \MeanSD{0.926}{0.0252} & \MeanSD{0.821}{0.0202} & \MeanSD{0.826}{0.0459} & \MeanSD{0.793}{0.0404} & \MeanSD{0.800}{0.0384} \\
        $1.00$ & \MeanSD{0.400}{0.0165} & \MeanSD{0.296}{0.0138} & \MeanSD{0.440}{0.0177} & \MeanSD{0.564}{0.0178} & \MeanSD{0.566}{0.0471} & \MeanSD{0.696}{0.0396} & \MeanSD{0.563}{0.0335} \\
        $2.00$ & \MeanSD{0.058}{0.0056} & \MeanSD{0.084}{0.0073} & \MeanSD{0.064}{0.0056} & \MeanSD{0.295}{0.0150} & \MeanSD{0.217}{0.0370} & \MeanSD{0.555}{0.0356} & \MeanSD{0.377}{0.0364} \\
        $3.00$ & \MeanSD{0.023}{0.0034} & \MeanSD{0.048}{0.0047} & \MeanSD{0.065}{0.0051} & \MeanSD{0.328}{0.0181} & \MeanSD{0.271}{0.0515} & \MeanSD{0.645}{0.0480} & \MeanSD{0.304}{0.0360} \\
        $4.00$ & \MeanSD{0.018}{0.0029} & \MeanSD{0.053}{0.0050} & \MeanSD{0.164}{0.0127} & \MeanSD{0.411}{0.0210} & \MeanSD{0.409}{0.0632} & \MeanSD{0.647}{0.0435} & \MeanSD{0.461}{0.0499} \\
        $5.00$ & \MeanSD{0.024}{0.0050} & \MeanSD{0.075}{0.0063} & \MeanSD{0.330}{0.0199} & \MeanSD{0.474}{0.0229} & \MeanSD{0.457}{0.0676} & \MeanSD{0.684}{0.0465} & \MeanSD{0.436}{0.0479} \\

        \bottomrule
    \end{tabular}
    \caption{Location finding results (mean $\pm$ one s.e. over rollouts).}
    \label{tab:location_finding_quant}
\end{table}

%% file: tables/location_finding_ablation.tex
\begin{table}[!t]
    \centering
    \begin{tabular}{c|rrrr}
        \toprule
        $s$
        & \ourmethod $\UU(1, 3)$
        & \ourmethod (Stoch. D+A)
        & \ourmethod (Stoch. A)
        & \ourmethod ($\beta = 0$) \\
        \midrule
        $0.50$ & \MeanSD{0.637}{0.0191} & \MeanSD{0.653}{0.0192} & \MeanSD{0.621}{0.0186} & \MeanSD{0.665}{0.0183} \\
        $1.00$ & \MeanSD{0.296}{0.0138} & \MeanSD{0.281}{0.0128} & \MeanSD{0.272}{0.0124} & \MeanSD{0.295}{0.0126} \\
        $2.00$ & \MeanSD{0.084}{0.0073} & \MeanSD{0.076}{0.0060} & \MeanSD{0.066}{0.0034} & \MeanSD{0.056}{0.0049} \\
        $3.00$ & \MeanSD{0.048}{0.0047} & \MeanSD{0.051}{0.0049} & \MeanSD{0.040}{0.0019} & \MeanSD{0.024}{0.0031} \\
        $4.00$ & \MeanSD{0.053}{0.0050} & \MeanSD{0.056}{0.0052} & \MeanSD{0.046}{0.0026} & \MeanSD{0.027}{0.0035} \\
        $5.00$ & \MeanSD{0.075}{0.0063} & \MeanSD{0.079}{0.0068} & \MeanSD{0.066}{0.0037} & \MeanSD{0.049}{0.0066} \\

        \bottomrule
    \end{tabular}
    \caption{Location finding ablations. Results are mean $\pm$ one s.e. over rollouts.}
    \label{tab:location_finding_ablations}
\end{table}

%% file: tables/htd_gm_final.tex
\begin{table}[!t]
    \scriptsize
    \centering
    \begin{tabular}{c|rrrrrr}
        \toprule
        $s$
        & \ourmethod
        & \ourmethod ($\beta = 0$)
        & \actionbed
        & Random
        & Sibson MI
        & Gibbs EIG \\
        \midrule
        $0.250$ & \MeanSD{-8.656}{0.0922} & \MeanSD{-8.814}{0.0894} & \MeanSD{-8.462}{0.0934} & \MeanSD{-9.064}{0.0956} & \MeanSD{-8.759}{0.0928} & \MeanSD{-8.418}{0.1991} \\
        $0.500$ & \MeanSD{-9.243}{0.0916} & \MeanSD{-9.663}{0.0874} & \MeanSD{-9.079}{0.0898} & \MeanSD{-9.451}{0.0910} & \MeanSD{-9.237}{0.0867} & \MeanSD{-8.964}{0.1899} \\
        $0.750$ & \MeanSD{-12.120}{0.0689} & \MeanSD{-11.035}{0.0824} & \MeanSD{-10.276}{0.0824} & \MeanSD{-10.229}{0.0822} & \MeanSD{-10.335}{0.0830} & \MeanSD{-10.054}{0.1796} \\
        $0.875$ & \MeanSD{-12.159}{0.0665} & \MeanSD{-12.078}{0.0742} & \MeanSD{-11.389}{0.0736} & \MeanSD{-10.902}{0.0775} & \MeanSD{-11.337}{0.0834} & \MeanSD{-11.020}{0.1722} \\
        $1.000$ & \MeanSD{-12.197}{0.0634} & \MeanSD{-12.277}{0.0590} & \MeanSD{-12.909}{0.0529} & \MeanSD{-11.261}{0.0737} & \MeanSD{-11.829}{0.0814} & \MeanSD{-12.452}{0.1525} \\
        $1.125$ & \MeanSD{-12.204}{0.0633} & \MeanSD{-11.343}{0.0562} & \MeanSD{-11.095}{0.0738} & \MeanSD{-11.063}{0.0758} & \MeanSD{-11.412}{0.0826} & \MeanSD{-11.491}{0.1519} \\
        $1.250$ & \MeanSD{-12.123}{0.0661} & \MeanSD{-10.392}{0.0660} & \MeanSD{-10.082}{0.0815} & \MeanSD{-10.545}{0.0801} & \MeanSD{-10.642}{0.0805} & \MeanSD{-10.324}{0.1644} \\
        $1.500$ & \MeanSD{-10.011}{0.0744} & \MeanSD{-9.263}{0.0762} & \MeanSD{-8.909}{0.0871} & \MeanSD{-9.657}{0.0905} & \MeanSD{-9.478}{0.0784} & \MeanSD{-9.088}{0.1746} \\
        $1.750$ & \MeanSD{-8.844}{0.0806} & \MeanSD{-8.575}{0.0816} & \MeanSD{-8.144}{0.0907} & \MeanSD{-8.948}{0.0934} & \MeanSD{-8.797}{0.0773} & \MeanSD{-8.372}{0.1746} \\

        \bottomrule
    \end{tabular}
    \caption{Temporal discounting results on the Green-Myerson ambiguity set (mean $\pm$ s.e. over rollouts).}
    \label{tab:htd_gm_quant}
\end{table}

%% file: tables/htd_gp_final.tex
\begin{table}[!t]
    \scriptsize
    \centering
    \begin{tabular}{c|rrrrr}
        \toprule
        $\rho_0$
        & \ourmethod
        & \actionbed
        & Random
        & Sibson MI
        & Gibbs EIG \\
        \midrule
        $0.000$ & \MeanSD{-12.225}{0.0160} & \MeanSD{-13.089}{0.0107} & \MeanSD{-11.088}{0.0193} & \MeanSD{-11.741}{0.0210} & \MeanSD{-12.452}{0.1525} \\
        $0.025$ & \MeanSD{-12.024}{0.0176} & \MeanSD{-11.944}{0.0152} & \MeanSD{-10.990}{0.0194} & \MeanSD{-11.580}{0.0211} & \MeanSD{-12.024}{0.1494} \\
        $0.050$ & \MeanSD{-11.614}{0.0190} & \MeanSD{-11.161}{0.0184} & \MeanSD{-10.768}{0.0197} & \MeanSD{-11.149}{0.0211} & \MeanSD{-11.142}{0.1566} \\
        $0.075$ & \MeanSD{-11.177}{0.0169} & \MeanSD{-10.421}{0.0199} & \MeanSD{-10.481}{0.0201} & \MeanSD{-10.598}{0.0209} & \MeanSD{-10.369}{0.1640} \\
        $0.100$ & \MeanSD{-10.582}{0.0180} & \MeanSD{-9.843}{0.0209} & \MeanSD{-10.171}{0.0208} & \MeanSD{-10.103}{0.0207} & \MeanSD{-9.837}{0.1688} \\
        $0.125$ & \MeanSD{-10.058}{0.0188} & \MeanSD{-9.368}{0.0215} & \MeanSD{-9.863}{0.0213} & \MeanSD{-9.659}{0.0206} & \MeanSD{-9.358}{0.1708} \\
        $0.150$ & \MeanSD{-9.598}{0.0194} & \MeanSD{-8.961}{0.0220} & \MeanSD{-9.570}{0.0218} & \MeanSD{-9.298}{0.0204} & \MeanSD{-8.969}{0.1756} \\
        $0.175$ & \MeanSD{-9.193}{0.0200} & \MeanSD{-8.611}{0.0224} & \MeanSD{-9.284}{0.0224} & \MeanSD{-8.991}{0.0202} & \MeanSD{-8.659}{0.1766} \\
        $0.200$ & \MeanSD{-8.849}{0.0204} & \MeanSD{-8.299}{0.0227} & \MeanSD{-9.016}{0.0228} & \MeanSD{-8.731}{0.0201} & \MeanSD{-8.397}{0.1754} \\

        \bottomrule
    \end{tabular}
    \caption{Temporal discounting worst-case results under an RKHS adversary (single seed $\pm$ one s.e. over rollouts).}
    \label{tab:htd_gp_quant}
\end{table}

%% file: refs.bib
@article{rossa2026action,
  title={Action-{BED}: Task-Driven {B}ayesian Experimental Design with Singly Intractable Objectives},
  author={Rossa, Tom and Phillips, Angus and Rainforth, Tom},
  journal={arXiv preprint arXiv:2606.23662},
  year={2026}
}

@inproceedings{foster2021deep,
  title={Deep adaptive design: Amortizing sequential {B}ayesian experimental design},
  author={Foster, Adam and Ivanova, Desi R and Malik, Ilyas and Rainforth, Tom},
  booktitle={International Conference on Machine Learning},
  pages={3384--3395},
  year={2021},
  organization={PMLR}
}

@inproceedings{foster2020unified,
  title={A unified stochastic gradient approach to designing {B}ayesian-optimal experiments},
  author={Foster, Adam and Jankowiak, Martin and O’Meara, Matthew and Teh, Yee Whye and Rainforth, Tom},
  booktitle={International Conference on Artificial Intelligence and Statistics},
  pages={2959--2969},
  year={2020},
  organization={PMLR}
}

@article{abdulsamad2026maximin,
  title={Maximin Robust {B}ayesian Experimental Design},
  author={Abdulsamad, Hany and Iqbal, Sahel and Naesseth, Christian A and Matsubara, Takuo and Corenflos, Adrien},
  journal={arXiv preprint arXiv:2603.14094},
  year={2026}
}

@InProceedings{go2022robust,
  title = 	 {Robust expected information gain for optimal {B}ayesian experimental design using ambiguity sets},
  author =       {Go, Jinwoo and Isaac, Tobin},
  booktitle = 	 {Proceedings of the Thirty-Eighth Conference on Uncertainty in Artificial Intelligence},
  pages = 	 {728--737},
  year = 	 {2022},
  editor = 	 {Cussens, James and Zhang, Kun},
  volume = 	 {180},
  series = 	 {Proceedings of Machine Learning Research},
  publisher =    {PMLR},
}

@inproceedings{
    forster2025improving,
    title={Improving Robustness to Model Misspecification in {B}ayesian Experimental Design},
    author={Alex Forster and Desi R. Ivanova and Tom Rainforth},
    booktitle={7th Symposium on Advances in Approximate Bayesian Inference {\textendash} Workshop Track},
    year={2025},
}

@article{vincent2016hierarchical,
  title={Hierarchical {B}ayesian estimation and hypothesis testing for delay discounting tasks},
  author={Vincent, Benjamin T},
  journal={Behavior Research Methods},
  volume={48},
  number={4},
  pages={1608--1620},
  year={2016},
  publisher={Springer}
}

@incollection{mazur1987adjusting,
  author    = {Mazur, James E.},
  title     = {An Adjusting Procedure for Studying Delayed Reinforcement},
  booktitle = {The Effect of Delay and of Intervening Events on Reinforcement Value},
  editor    = {Commons, Michael L. and Mazur, James E. and Nevin, John A. and Rachlin, Howard},
  pages     = {55--73},
  publisher = {Lawrence Erlbaum Associates},
  year      = {1987}
}

@article{williams1992simple,
  title={Simple statistical gradient-following algorithms for connectionist reinforcement learning},
  author={Williams, Ronald J},
  journal={Machine learning},
  volume={8},
  number={3},
  pages={229--256},
  year={1992},
  publisher={Springer}
}

@article{green2004discounting,
  title={A discounting framework for choice with delayed and probabilistic rewards.},
  author={Green, Leonard and Myerson, Joel},
  journal={Psychological bulletin},
  volume={130},
  number={5},
  pages={769},
  year={2004},
  publisher={American Psychological Association}
}

@article{myerson1995discounting,
  title={Discounting of delayed rewards: Models of individual choice},
  author={Myerson, Joel and Green, Leonard},
  journal={Journal of the Experimental Analysis of Behavior},
  volume={64},
  number={3},
  pages={263--276},
  year={1995},
  publisher={Wiley Online Library}
}

@article{sibson1969information,
  title={Information Radius},
  author={Sibson, Robin},
  journal={Zeitschrift f{\"u}r Wahrscheinlichkeitstheorie und verwandte Gebiete},
  volume={14},
  number={2},
  pages={149--160},
  year={1969},
  publisher={Springer}
}

@inproceedings{esposito2022sibson,
  title={On {S}ibson’s $\alpha$-mutual information},
  author={Esposito, Amedeo Roberto and Vandenbroucque, Adrien and Gastpar, Michael},
  booktitle={2022 IEEE International Symposium on Information Theory (ISIT)},
  pages={2904--2909},
  year={2022},
  organization={IEEE}
}

@article{rainforth2024modern,
  title={Modern {B}ayesian experimental design},
  author={Rainforth, Tom and Foster, Adam and Ivanova, Desi R and Bickford Smith, Freddie},
  journal={Statistical Science},
  volume={39},
  number={1},
  pages={100--114},
  year={2024},
  publisher={Institute of Mathematical Statistics}
}

@article{smith2024rethinking,
  title={Rethinking aleatoric and epistemic uncertainty},
  author={Smith, Freddie Bickford and Kossen, Jannik and Trollope, Eleanor and Van Der Wilk, Mark and Foster, Adam and Rainforth, Tom},
  journal={arXiv preprint arXiv:2412.20892},
  year={2024}
}

@inproceedings{smith2023prediction,
  title={Prediction-oriented {B}ayesian active learning},
  author={Smith, Freddie Bickford and Kirsch, Andreas and Farquhar, Sebastian and Gal, Yarin and Foster, Adam and Rainforth, Tom},
  booktitle={International Conference on Artificial Intelligence and Statistics},
  pages={7331--7348},
  year={2023},
  organization={PMLR}
}

@article{fan1953minimax,
  title={Minimax Theorems},
  author={Fan, Ky},
  journal={Proceedings of the National Academy of Sciences},
  volume={39},
  number={1},
  pages={42--47},
  year={1953}
}

@article{barlas2025robust,
  title={Robust experimental design via generalised {B}ayesian inference},
  author={Barlas, Yasir Zubayr and Sloman, Sabina J and Kaski, Samuel},
  journal={arXiv preprint arXiv:2511.07671},
  year={2025}
}

@article{bissiri2016general,
  title={A general framework for updating belief distributions},
  author={Bissiri, Pier Giovanni and Holmes, Chris C and Walker, Stephen G},
  journal={Journal of the Royal Statistical Society Series B: Statistical Methodology},
  volume={78},
  number={5},
  pages={1103--1130},
  year={2016},
  publisher={Oxford University Press}
}

@article{knoblauch2022optimization,
  title={An optimization-centric view on Bayes' rule: Reviewing and generalizing variational inference},
  author={Knoblauch, Jeremias and Jewson, Jack and Damoulas, Theodoros},
  journal={Journal of Machine Learning Research},
  volume={23},
  number={132},
  pages={1--109},
  year={2022}
}

@inproceedings{blau2022optimizing,
  title={Optimizing sequential experimental design with deep reinforcement learning},
  author={Blau, Tom and Bonilla, Edwin V and Chades, Iadine and Dezfouli, Amir},
  booktitle={International conference on machine learning},
  pages={2107--2128},
  year={2022},
  organization={PMLR}
}

@article{shen2025variational,
  title={Variational sequential optimal experimental design using reinforcement learning},
  author={Shen, Wanggang and Dong, Jiayuan and Huan, Xun},
  journal={Computer Methods in Applied Mechanics and Engineering},
  volume={444},
  pages={118068},
  year={2025},
  publisher={Elsevier}
}

@article{huan2024optimal,
  title={Optimal experimental design: Formulations and computations},
  author={Huan, Xun and Jagalur, Jayanth and Marzouk, Youssef},
  journal={Acta Numerica},
  volume={33},
  pages={715--840},
  year={2024},
  publisher={Cambridge University Press}
}

@article{overstall2026gibbs,
  title={Gibbs optimal design of experiments},
  author={Overstall, Antony M and Holloway-Brown, Jacinta and McGree, James M},
  journal={Statistical Science},
  volume={41},
  number={3},
  pages={582--597},
  year={2026},
  publisher={Institute of Mathematical Statistics}
}

@article{kleijn2012bernstein,
  author  = {Kleijn, B. J. K. and van der Vaart, A. W.},
  title   = {The {Bernstein-von Mises} Theorem under Misspecification},
  journal = {Electronic Journal of Statistics},
  volume  = {6},
  pages   = {354--381},
  year    = {2012},
  doi     = {10.1214/12-EJS675}
}

@article{sheng2005maximum,
  title={Maximum likelihood multiple-source localization using acoustic energy measurements with wireless sensor networks},
  author={Sheng, Xiaohong and Hu, Yu-Hen},
  journal={IEEE transactions on signal processing},
  volume={53},
  number={1},
  pages={44--53},
  year={2005},
  publisher={IEEE}
}

@article{zhou2008derivative,
  title={Derivative reproducing properties for kernel methods in learning theory},
  author={Zhou, Ding-Xuan},
  journal={Journal of computational and Applied Mathematics},
  volume={220},
  number={1-2},
  pages={456--463},
  year={2008},
  publisher={Elsevier}
}

@article{chaloner1995bayesian,
  title={Bayesian experimental design: A review},
  author={Chaloner, Kathryn and Verdinelli, Isabella},
  journal={Statistical Science},
  pages={273--304},
  year={1995},
  publisher={JSTOR}
}

@article{lindley1956measure,
  title={On a measure of the information provided by an experiment},
  author={Lindley, Dennis V},
  journal={The Annals of Mathematical Statistics},
  volume={27},
  number={4},
  pages={986--1005},
  year={1956},
  publisher={Institute of Mathematical Statistics}
}

@article{ryan2016review,
  title={A review of modern computational algorithms for {B}ayesian optimal design},
  author={Ryan, Elizabeth G and Drovandi, Christopher C and McGree, James M and Pettitt, Anthony N},
  journal={International Statistical Review},
  volume={84},
  number={1},
  pages={128--154},
  year={2016},
  publisher={Wiley Online Library}
}

@article{jones2024optimizing,
  title={Optimizing the design of spatial genomic studies},
  author={Jones, Andrew and Cai, Diana and Li, Didong and Engelhardt, Barbara E},
  journal={Nature Communications},
  volume={15},
  number={1},
  pages={4987},
  year={2024},
  publisher={Nature Publishing Group UK London}
}

@inproceedings{lyle2023discobax,
  title={Disco{BAX}: Discovery of optimal intervention sets in genomic experiment design},
  author={Lyle, Clare and Mehrjou, Arash and Notin, Pascal and Jesson, Andrew and Bauer, Stefan and Gal, Yarin and Schwab, Patrick},
  booktitle={International Conference on Machine Learning},
  pages={23170--23189},
  year={2023},
  organization={PMLR}
}

@article{wang2026advanced,
  title={Advanced experiment design strategies for drug development},
  author={Wang, Fanjin and Harker, Anthony and Edirisinghe, Mohan and Parhizkar, Maryam},
  journal={Advanced Intelligent Discovery},
  volume={2},
  number={4},
  pages={e202500087},
  year={2026},
  publisher={Wiley Online Library}
}

@inproceedings{masood2024deep,
  title={Deep {B}ayesian Experimental Design for Drug Discovery},
  author={Masood, Muhammad Arslan and Cui, Tianyu and Kaski, Samuel},
  booktitle={International Workshop on AI in Drug Discovery},
  pages={149--159},
  year={2024},
  organization={Springer}
}

@article{youssry2026bayesian,
  title={{B}ayesian quantum sensing using graybox machine learning},
  author={Youssry, Akram and Todd, Stefan and Murton, Patrick and Arshad, Muhammad Junaid and Werren, Nicholas and Peruzzo, Alberto and Bonato, Cristian},
  journal={arXiv preprint arXiv:2601.17465},
  year={2026}
}

@article{reichelt2026calibration,
  title={Calibration of climate model parameterizations using {B}ayesian experimental design},
  author={Reichelt, Tim and Rainforth, Tom and Watson-Parris, Duncan},
  journal={Machine Learning: Earth},
  volume={2},
  number={1},
  pages={015003},
  year={2026},
  publisher={IOP Publishing}
}

@article{overstall2022bayesian,
  title={{B}ayesian decision-theoretic design of experiments under an alternative model},
  author={Overstall, Antony and McGree, James},
  journal={Bayesian Analysis},
  volume={17},
  number={4},
  pages={1021--1041},
  year={2022},
  publisher={International Society for Bayesian Analysis}
}

@article{bernardo1979expected,
  title={Expected information as expected utility},
  author={Bernardo, Jos{\'e} M},
  journal={The Annals of Statistics},
  pages={686--690},
  year={1979},
}

@article{huang2026loss,
  title={Loss-Driven {B}ayesian Active Learning},
  author={Huang, Zhuoyue and Smith, Freddie Bickford and Rainforth, Tom},
  journal={arXiv preprint arXiv:2604.11995},
  year={2026}
}

@article{ivanova2021implicit,
  title={Implicit deep adaptive design: Policy-based experimental design without likelihoods},
  author={Ivanova, Desi R and Foster, Adam and Kleinegesse, Steven and Gutmann, Michael U and Rainforth, Thomas},
  journal={Advances in Neural Information Processing Systems},
  volume={34},
  pages={25785--25798},
  year={2021}
}

@article{shen2023bayesian,
  title={Bayesian sequential optimal experimental design for nonlinear models using policy gradient reinforcement learning},
  author={Shen, Wanggang and Huan, Xun},
  journal={Computer Methods in Applied Mechanics and Engineering},
  volume={416},
  pages={116304},
  year={2023},
  publisher={Elsevier}
}

@article{doyle2013survey,
  title={Survey of time preference, delay discounting models},
  author={Doyle, John R},
  journal={Judgment and Decision making},
  volume={8},
  number={2},
  pages={116--135},
  year={2013},
  publisher={Cambridge University Press}
}

@article{nystrom1930praktische,
  title={{\"U}ber die praktische Aufl{\"o}sung von Integralgleichungen mit Anwendungen auf Randwertaufgaben},
  author={Nystr{\"o}m, Evert J},
  year={1930},
  journal = {Acta Mathematica},
}

@article{muandet2017kernel,
  title={Kernel mean embedding of distributions: A review and beyond},
  author={Muandet, Krikamol and Fukumizu, Kenji and Sriperumbudur, Bharath and Sch\"olkopf, Bernhard},
  journal={Foundations and Trends in Machine Learning},
  volume={10},
  number={1-2},
  pages={1--141},
  year={2017},
  publisher={Emerald Publishing Limited}
}

@article{mercer1909functions,
  title={Functions of positive and negative type, and their connection with the theory of integral equations},
  author={Mercer, James},
  journal={Philosophical Transactions of the Royal Society of London. Series A.},
  volume={209},
  number={441-458},
  pages={415--446},
  year={1909},
  publisher={The Royal Society London}
}

@book{dupuis1997weak,
  title={A Weak Convergence Approach to the Theory of Large Deviations},
  author={Dupuis, Paul and Ellis, Richard S},
  year={1997},
  publisher={John Wiley \& Sons}
}

@article{donsker1975asymptotic,
  title={Asymptotic evaluation of certain {M}arkov process expectations for large time, I},
  author={Donsker, Monroe D and Varadhan, SR Srinivasa},
  journal={Communications on Pure and Applied Mathematics},
  volume={28},
  number={1},
  pages={1--47},
  year={1975},
  publisher={Wiley Online Library}
}

@article{kuhn2025distributinoally,
  title={Distributionally Robust Optimization},
  author={Kuhn, Daniel and Shafiee, Soroosh and Wiesemann, Wolfram},
  journal={arXiv preprint arXiv:2411.02549},
  year={2026}
}

@article{degroot1962uncertainty,
  title={Uncertainty, information, and sequential experiments},
  author={DeGroot, Morris H},
  journal={The Annals of Mathematical Statistics},
  volume={33},
  number={2},
  pages={404--419},
  year={1962},
  publisher={Institute of Mathematical Statistics}
}

@article{dawid2007geometry,
  title={The geometry of proper scoring rules},
  author={Dawid, A Philip},
  journal={Annals of the Institute of Statistical Mathematics},
  volume={59},
  number={1},
  pages={77--93},
  year={2007},
  publisher={Springer}
}

@article{neiswanger2022generalizing,
  title={Generalizing {B}ayesian optimization with decision-theoretic entropies},
  author={Neiswanger, Willie and Yu, Lantao and Zhao, Shengjia and Meng, Chenlin and Ermon, Stefano},
  journal={Advances in Neural Information Processing Systems},
  volume={35},
  pages={21016--21029},
  year={2022}
}

@inproceedings{rainforth2018nesting,
  title={On nesting {M}onte {C}arlo estimators},
  author={Rainforth, Tom and Cornish, Rob and Yang, Hongseok and Warrington, Andrew and Wood, Frank},
  booktitle={International Conference on Machine Learning},
  pages={4267--4276},
  year={2018},
  organization={PMLR}
}

@article{foster2019variational,
  title={Variational {B}ayesian optimal experimental design},
  author={Foster, Adam and Jankowiak, Martin and Bingham, Elias and Horsfall, Paul and Teh, Yee Whye and Rainforth, Thomas and Goodman, Noah},
  journal={Advances in neural information processing systems},
  volume={32},
  year={2019}
}

@article{barber2003information,
  title={Information maximization in noisy channels: A variational approach},
  author={Barber, David and Agakov, Felix},
  journal={Advances in Neural Information Processing Systems},
  volume={16},
  year={2003}
}

@inproceedings{kleinegesse2020bayesian,
  title={{B}ayesian experimental design for implicit models by mutual information neural estimation},
  author={Kleinegesse, Steven and Gutmann, Michael U},
  booktitle={International Conference on Machine Learning},
  pages={5316--5326},
  year={2020},
  organization={PMLR}
}

@article{hedman2025step,
  title={Step-{DAD}: semi-amortized policy-based {B}ayesian experimental design},
  author={Hedman, Marcel and Ivanova, Desi R and Guan, Cong and Rainforth, Tom},
  journal={arXiv preprint arXiv:2507.14057},
  year={2025}
}

@article{huang2025aline,
  title={{ALINE}: Joint amortization for {B}ayesian inference and active data acquisition},
  author={Huang, Daolang and Wen, Xinyi and Bharti, Ayush and Kaski, Samuel and Acerbi, Luigi},
  journal={Advances in Neural Information Processing Systems},
  volume={38},
  pages={54068--54102},
  year={2026}
}

@article{bracher2025jadai,
  title={{JADAI}: Jointly Amortizing Adaptive Design and {B}ayesian Inference},
  author={Bracher, Niels and K{\"u}hmichel, Lars and Ivanova, Desi R and Intes, Xavier and B{\"u}rkner, Paul-Christian and Radev, Stefan T},
  journal={arXiv preprint arXiv:2512.22999},
  year={2025}
}

@book{lindley1972bayesian,
  title={Bayesian statistics: A review},
  author={Lindley, Dennis Victor},
  year={1972},
  publisher={SIAM}
}

@article{huang2024amortized,
  title={Amortized 
  {B}ayesian experimental design for decision-making},
  author={Huang, Daolang and Guo, Yujia and Acerbi, Luigi and Kaski, Samuel},
  journal={Advances in Neural Information Processing Systems},
  volume={37},
  pages={109460--109486},
  year={2024}
}

@article{dawid1998coherent,
  title={Coherent measures of discrepancy, uncertainty and dependence, with applications to {B}ayesian predictive experimental design},
  author={Dawid, A Philip},
  journal={arXiv preprint arXiv:2607.26077},
  year={1998}
}

@article{gneiting2007strictly,
  title={Strictly proper scoring rules, prediction, and estimation},
  author={Gneiting, Tilmann and Raftery, Adrian E},
  journal={Journal of the American statistical Association},
  volume={102},
  number={477},
  pages={359--378},
  year={2007},
  publisher={Taylor \& Francis}
}

@article{phillips2026bayesian,
  title={{B}ayesian Experimental Design via Score Matching},
  author={Phillips, Angus and Kerrigan, Gavin and Rainforth, Tom},
  journal={arXiv preprint arXiv:2607.08335},
  year={2026}
}

@article{huang2026efficient,
  title={Efficient Adaptive Data Acquisition via Pretrained Belief Representations},
  author={Huang, Daolang and Huang, Zhuoyue and Hassan, Conor and Acerbi, Luigi and Kaski, Samuel and Rainforth, Tom},
  journal={arXiv preprint arXiv:2606.25197},
  year={2026}
}

@inproceedings{verdu2015alpha,
  title={$\alpha$-mutual information},
  author={Verd{\'u}, Sergio},
  booktitle={2015 Information Theory and Applications Workshop (ITA)},
  pages={1--6},
  year={2015},
  organization={IEEE}
}

@article{esposito2025sibson,
  title={Sibson $\alpha$-mutual information and its variational representations},
  author={Esposito, Amedeo Roberto and Gastpar, Michael and Issa, Ibrahim},
  journal={IEEE Transactions on Information Theory},
  volume={72},
  number={7},
  pages={4434--4467},
  year={2025},
  publisher={IEEE}
}

@inproceedings{renyi1961measures,
  title={On measures of entropy and information},
  author={R{\'e}nyi, Alfr{\'e}d},
  booktitle={Proceedings of the Fourth Berkeley Symposium on Mathematical Statistics and Probability, Volume 1: Contributions to the Theory of Statistics},
  volume={4},
  pages={547--562},
  year={1961},
  organization={University of California Press}
}

@article{tang2025representative,
  title={Representative, informative, and de-amplifying: Requirements for robust Bayesian active learning under model misspecification},
  author={Tang, Roubing and Sloman, Sabina J and Kaski, Samuel},
  journal={arXiv preprint arXiv:2506.07805},
  year={2025}
}

@article{ghosh2016robust,
  title={Robust {B}ayes estimation using the density power divergence},
  author={Ghosh, Abhik and Basu, Ayanendranath},
  journal={Annals of the Institute of Statistical Mathematics},
  volume={68},
  number={2},
  pages={413--437},
  year={2016},
  publisher={Springer}
}

@article{jewson2018principles,
  title={Principles of {B}ayesian inference using general divergence criteria},
  author={Jewson, Jack and Smith, Jim Q and Holmes, Chris},
  journal={Entropy},
  volume={20},
  number={6},
  pages={442},
  year={2018},
  publisher={MDPI}
}

@inproceedings{catanach2023metrics,
  title={Metrics for {B}ayesian optimal experiment design under model misspecification},
  author={Catanach, Tommie A and Das, Niladri},
  booktitle={62nd IEEE Conference on Decision and Control (CDC)},
  pages={7707--7714},
  year={2023},
  organization={IEEE}
}

@article{waite2022minimax,
  title={Minimax efficient random experimental design strategies with application to model-robust design for prediction},
  author={Waite, Timothy W and Woods, David C},
  journal={Journal of the American Statistical Association},
  volume={117},
  number={539},
  pages={1452--1465},
  year={2022},
  publisher={Taylor \& Francis}
}

@phdthesis{feng2015optimal,
  title={Optimal {B}ayesian experimental design in the presence of model error},
  author={Feng, Chi and others},
  year={2015},
  school={Massachusetts Institute of Technology}
}

@article{daskalakis2017training,
  title={Training {GAN}s with optimism},
  author={Daskalakis, Constantinos and Ilyas, Andrew and Syrgkanis, Vasilis and Zeng, Haoyang},
  journal={arXiv preprint arXiv:1711.00141},
  year={2017}
}

@article{mazumdar2020gradient,
  title={On gradient-based learning in continuous games},
  author={Mazumdar, Eric and Ratliff, Lillian J and Sastry, S Shankar},
  journal={SIAM Journal on Mathematics of Data Science},
  volume={2},
  number={1},
  pages={103--131},
  year={2020},
  publisher={SIAM}
}

@article{letcher2019differentiable,
  title={Differentiable game mechanics},
  author={Letcher, Alistair and Balduzzi, David and Racaniere, S{\'e}bastien and Martens, James and Foerster, Jakob and Tuyls, Karl and Graepel, Thore},
  journal={Journal of Machine Learning Research},
  volume={20},
  number={84},
  pages={1--40},
  year={2019}
}

@inproceedings{jin2020local,
  title={What is local optimality in nonconvex-nonconcave minimax optimization?},
  author={Jin, Chi and Netrapalli, Praneeth and Jordan, Michael},
  booktitle={International Conference on Machine Learning},
  pages={4880--4889},
  year={2020},
  organization={PMLR}
}

@article{rainforth2018nesting2,
  title={Nesting probabilistic programs},
  author={Rainforth, Tom},
  journal={arXiv preprint arXiv:1803.06328},
  year={2018}
}

@inproceedings{pinot2020randomization,
  title={Randomization matters how to defend against strong adversarial attacks},
  author={Pinot, Rafael and Ettedgui, Raphael and Rizk, Geovani and Chevaleyre, Yann and Atif, Jamal},
  booktitle={International Conference on Machine Learning},
  pages={7717--7727},
  year={2020},
  organization={PMLR}
}

@article{banerjee2020theory,
  title={A theory of experimenters: Robustness, randomization, and balance},
  author={Banerjee, Abhijit V and Chassang, Sylvain and Montero, Sergio and Snowberg, Erik},
  journal={American Economic Review},
  volume={110},
  number={4},
  pages={1206--1230},
  year={2020},
  publisher={American Economic Association 2014 Broadway, Suite 305, Nashville, TN 37203}
}

@article{kasy2016experimenters,
  title={Why experimenters might not always want to randomize, and what they could do instead},
  author={Kasy, Maximilian},
  journal={Political Analysis},
  volume={24},
  number={3},
  pages={324--338},
  year={2016},
  publisher={Cambridge University Press}
}

@article{wiesemann2014distributionally,
  title={Distributionally robust convex optimization},
  author={Wiesemann, Wolfram and Kuhn, Daniel and Sim, Melvyn},
  journal={Operations Research},
  volume={62},
  number={6},
  pages={1358--1376},
  year={2014},
  publisher={INFORMS}
}

@article{rahimian2022frameworks,
  title={Frameworks and Results in Distributionally Robust Optimization},
  author={Rahimian, Hamed and Mehrotra, Sanjay},
  journal={Open Journal of Mathematical Optimization},
  volume={3},
  pages={1--85},
  year={2022}
}

@article{ainslie1975specious,
  title={Specious reward: A behavioral theory of impulsiveness and impulse control},
  author={Ainslie, George},
  journal={Psychological Bulletin},
  volume={82},
  number={4},
  pages={463},
  year={1975},
  publisher={American Psychological Association}
}

@article{laibson1997golden,
  title={Golden eggs and hyperbolic discounting},
  author={Laibson, David},
  journal={The Quarterly Journal of Economics},
  volume={112},
  number={2},
  pages={443--478},
  year={1997},
  publisher={MIT Press}
}

@article{frederick2002time,
  title={Time discounting and time preference: A critical review},
  author={Frederick, Shane and Loewenstein, George and O’donoghue, Ted},
  journal={Journal of Economic Literature},
  volume={40},
  number={2},
  pages={351--401},
  year={2002},
  publisher={American Economic Association}
}

@article{kleijn2006misspecification,
  author  = {Kleijn, B. J. K. and van der Vaart, A. W.},
  title   = {Misspecification in Infinite-Dimensional Bayesian Statistics},
  journal = {The Annals of Statistics},
  volume  = {34},
  number  = {2},
  pages   = {837--877},
  year    = {2006},
  month   = {apr}
}

@article{walker2013bayesian,
  title={{B}ayesian inference with misspecified models},
  author={Walker, Stephen G},
  journal={Journal of Statistical Planning and Inference},
  volume={143},
  number={10},
  pages={1621--1633},
  year={2013},
  publisher={Elsevier}
}

@article{grunwald2017inconsistency,
  author  = {Gr{\"u}nwald, Peter and van Ommen, Thijs},
  title   = {Inconsistency of {B}ayesian Inference for Misspecified Linear Models, and a Proposal for Repairing It},
  journal = {Bayesian Analysis},
  volume  = {12},
  number  = {4},
  pages   = {1069--1103},
  year    = {2017},
  month   = {dec},
  doi     = {10.1214/17-BA1085}
}

@article{ouyang2016practical,
  title={Practical optimal experiment design with probabilistic programs},
  author={Ouyang, Long and Tessler, Michael Henry and Ly, Daniel and Goodman, Noah},
  journal={arXiv preprint arXiv:1608.05046},
  year={2016}
}

@book{kallenberg2002foundations,
  title={Foundations of Modern Probability},
  author={Kallenberg, Olav},
  edition={2nd},
  year={2002},
  publisher={Springer}
}

@book{williams1991probability,
  title={Probability with Martingales},
  author={Williams, David},
  year={1991},
  publisher={Cambridge university press}
}

@book{rudin1987real,
  title={Real and Complex Analysis},
  author={Rudin, Walter},
  edition={3},
  year={1987},
  publisher={McGraw-Hill}
}

@book{bertsekas1978stochastic,
  title={Stochastic Optimal Control: The Discrete Time Case},
  author={Bertsekas, Dimitri P and Shreve, Steven E},
  year={1978},
  publisher={Academic Press}
}

@inproceedings{
    kool2019buy,
    title={Buy 4 {REINFORCE} Samples, Get a Baseline for Free!},
    author={Wouter Kool and Herke van Hoof and Max Welling},
    year={2019},
    url={https://openreview.net/forum?id=r1lgTGL5DE},
    booktitle={ICLR 2019 Workshop on Deep RL Meets Structured Prediction}
}

@inproceedings{foerster2018dice,
  title={{DiCE}: The infinitely differentiable {M}onte {C}arlo estimator},
  author={Foerster, Jakob and Farquhar, Gregory and Al-Shedivat, Maruan and Rockt{\"a}schel, Tim and Xing, Eric and Whiteson, Shimon},
  booktitle={International Conference on Machine Learning},
  pages={1529--1538},
  year={2018},
  organization={PMLR}
}

@article{nguyen2022transformer,
  title={Transformer neural processes: Uncertainty-aware meta learning via sequence modeling},
  author={Nguyen, Tung and Grover, Aditya},
  journal={arXiv preprint arXiv:2207.04179},
  year={2022}
}

@article{chopin2002sequential,
  title={A sequential particle filter method for static models},
  author={Chopin, Nicolas},
  journal={Biometrika},
  volume={89},
  number={3},
  pages={539--552},
  year={2002},
  publisher={Oxford University Press}
}

@article{laplante2025robust,
  title={Robust and conjugate spatio-temporal {G}aussian processes},
  author={Laplante, William and Altamirano, Matias and Duncan, Andrew and Knoblauch, Jeremias and Briol, Fran{\c{c}}ois-Xavier},
  journal={arXiv preprint arXiv:2502.02450},
  year={2025}
}

@article{grunwald2004game,
  author  = {Gr{\"u}nwald, Peter D. and Dawid, A. Philip},
  title   = {Game theory, maximum entropy, minimum discrepancy and robust {B}ayesian decision theory},
  journal = {The Annals of Statistics},
  volume  = {32},
  number  = {4},
  pages   = {1367--1433},
  year    = {2004},
}

@article{borth1975total,
    author = {Borth, David M},
    title = {A Total Entropy Criterion for the Dual Problem of Model Discrimination and Parameter Estimation},
    journal = {Journal of the Royal Statistical Society: Series B (Methodological)},
    volume = {37},
    number = {1},
    pages = {77-87},
    year = {1975},
    month = {09},
}

@article{watson2016approximate,
author = {James Watson and Chris Holmes},
title = {Approximate Models and Robust Decisions},
volume = {31},
journal = {Statistical Science},
number = {4},
publisher = {Institute of Mathematical Statistics},
pages = {465 -- 489},
year = {2016},
}

@inproceedings{callahan2026misinformation,
  title={On the Misinformation in a Statistical Experiment},
  author={Callahan, Jake and Catanach, Tommie},
  booktitle={The 29th International Conference on Artificial Intelligence and Statistics},
  year={2026}
}

@book{brezis2011functional,
  title={Functional Analysis, {S}obolev spaces and Partial Differential Equations},
  author={Brezis, Haim},
  volume={2},
  year={2011},
  publisher={Springer}
}

@book{vonneumann1947theory,
  author    = {von Neumann, John and Morgenstern, Oskar},
  title     = {Theory of Games and Economic Behavior},
  edition   = {2nd},
  year      = {1947},
  publisher = {Princeton University Press},
}

@book{savage1972foundations,
  author    = {Savage, Leonard J.},
  title     = {The Foundations of Statistics},
  edition   = {2},
  publisher = {Dover Publications},
  address   = {New York},
  year      = {1972},
}

@book{berger1985statistical,
  author    = {Berger, James O.},
  title     = {Statistical Decision Theory and Bayesian Analysis},
  edition   = {2},
  year      = {1985},
  publisher = {Springer-Verlag},
  address   = {New York},
}

@incollection{milnor1954games,
  author    = {Milnor, John W.},
  title     = {Games Against Nature},
  booktitle = {Decision Processes},
  publisher = {John Wiley \& Sons},
  year      = {1954}
}
